# Right Numbers but Wrong Decisions in Medical Foundation Models

**Arnesh Gade**
All India Institute of Medical Sciences (AIIMS), New Delhi, India

## Abstract

**Background.** We asked whether a small medical model applies a stated rule to numbers it reads correctly when evidence changes, and what repairs it.

**Methods.** From 195 meta-analytic topics we built 632 held-out decisions. Each prompt showed one version of the evidence, with absolute risk reductions and 95% intervals at each baseline risk, and a rule: intervention if the lower limit reaches the patient’s required benefit, comparator if the upper limit is below it, otherwise insufficient; the model read the patient’s row and applied it. MedGemma 2 E4B (4-bit) answered in grammar-constrained JSON, decoded greedily, under hypotheses fixed beforehand. Balanced selective revision accuracy (BSRA) averages accuracy on decisions that should and should not change.

**Results.** In the default format, true/false fields for the rule’s two checks precede the decision. The model read the numbers correctly in 99.5% of answers; code applying the rule to those numbers would have decided 631 of 632 correctly (exploratory). Its decisions were right on 387 (BSRA 63.0; always answering “insufficient”: 56.3). Writing each condition with its numbers raised BSRA to 99.8 (difference 36.8 BSRA points; 95% interval 32.6 to 41.6 by evidence cluster); a reasoning field did not (64.9). All 52 errors that could go either way favoured the intervention. Replicating the error’s exact form failed. Part II, designed after these results and frozen before its run, found the same failure and repair at full precision and in the general-purpose Gemma 4 E4B, but not consistently in five other medical models (mean gain 6.3 BSRA points; confirmed in three by Holm’s procedure; one worse).

**Conclusions.** In this model family, answer-first true/false fields misapplied a simple rule to numbers read correctly. Where a rule can be written down, code should apply it, and evaluations should score reading and deciding separately. This is not a clinical evaluation.

## 1 Introduction

Clinical evidence is not fixed. Trials are added to a meta-analysis, withdrawn after a retraction, corrected after an erratum, or excluded when a protocol changes, and living systematic reviews make such changes routine (Elliott et al., 2014). Each change moves a pooled estimate and its interval, and with them every decision that compares the interval with what a patient needs, as in the threshold approach to clinical decisions (Pauker and Kassirer, 1980). A system that supports such decisions must change every decision the new evidence changes and leave every other alone. Overall accuracy hides both failures when most decisions should stay.

We built a test of one step of that task from real meta-analytic data. Each prompt shows one version of the evidence: the studies, the pooled odds ratio and, for each of three baseline risks, the absolute risk reduction with its 95% interval, already computed. It also shows a hypothetical patient’s baseline risk and required benefit, and a rule that says exactly how to decide. The model has to find the patient’s row, copy the lower limit, the upper limit and the requirement, check the rule’s two conditions and decide. Evidence change enters through the design: patients are chosen so that neither the earlier decision nor the kind of change tells which decisions move, and decisions that should change and decisions that should not are scored separately. Every step has an objective answer.

We studied MedGemma 2 E4B, an open-weight medical model, in one 4-bit conversion run on a laptop. In the default structured format the model writes the three numbers, then a true/false field for each check, then the decision. It read the numbers correctly in 99.5% of answers, and its decision followed its own two checks, but the checks failed. Code applying the rule to the numbers the model wrote would have been right on 631 of 632 held-out decisions; the model’s own decisions were right on 387 (an exploratory analysis, made after the results). Writing each condition of the rule with its numbers before its true/false field removed almost all of the failure. A reasoning field before the answer, the remedy that work on field order suggests (Kumar et al., 2026), did not.

What we offer is therefore a diagnosis of answer-first failures under a stated rule, not a better way to make decisions. Where a rule can be written down, the practical design is to let the model extract the numbers, let code decide, and evaluate the extraction on its own. The written condition repairs this default schema, with its field names and definitions; development showed that the default’s failure depends on field wording, so the gain over a better-worded default may be smaller (section 8.3).

The paper has two parts with different standing. **Part I** (sections 4 to 6) is the confirmatory study, frozen before any held-out item was shown to the model and run once. **Part II** (section 7) was designed after Part I’s results were known, and its protocol was frozen by hash before its own held-out run. It repeats the measurement at full precision, in the larger MedGemma 2 checkpoint, in the general-purpose Gemma 4 E4B from which MedGemma 2 E4B was tuned, and in five medical models from other developers.

He et al. (2026) already link clinical evidence, patient-specific estimates and actions, and score updates that should and should not occur. What is new here is narrower: changes in meta-analytic evidence linked to patient-level decisions under a stated rule, scored step by step. We contribute four things. The first is a benchmark of such changes from 195 real meta-analytic topics, with a reference recomputed independently in R. The second is a step-resolved account of where one model family’s derivation fails. The third is a comparison of repairs at the failing step, with controls that separate writing the condition from seeing the numbers and from room to reason. The fourth is two protocols frozen by hash, with every failed hypothesis reported beside those that held. The measurement method, teacher forcing on a structured derivation, is not new.

## 2 Related work

**Revision when information changes.** Two recent studies score claims that should change and claims that should not separately, the frame we use (Huang et al., 2026; Park et al., 2026). With Guo et al. (2026), they show that the correct state can be decodable where the answer is wrong, and that text written just before an answer can repair it, so we claim neither. In clinical settings a model’s own earlier risk estimate pulls its next one (Zeng and Zhang, 2026). A complete triage algorithm in the prompt does not stop six models, among them Gemma-4-E4B, from anchoring on the opening turns (Srirag et al., 2026). There what changes is one patient’s data; here it is the scientific evidence.

**Evidence withdrawal, and recognising against acting.** Park et al. (2026) withdraw a supporting premise and ask again. Evidence withdrawal has also been studied in medical vision-language models (Aluguvelly, 2026), and the gap between evidence, state and action in longitudinal clinical agents (Ding et al., 2026). He et al. (2026) separate stating a cutoff from acting on it: supplying the cutoff, comparator and action map raised action accuracy from 85.6% to 99.4%. Our model likewise recognised every notice that changed the evidence and read the revised numbers, yet decided wrongly.

**Stated rules against familiar readings.** Models often apply a familiar convention in place of a stated rule that departs from it (Wu et al., 2024; Lampinen et al., 2024; Thimmaiah et al., 2026; “semantic override”, Thota et al., 2026). Chat models dichotomise p-values and misread confidence intervals (McShane et al., 2025; Rovetta et al., 2026). Our rule compares an interval with a patient’s requirement, where the familiar reading compares it with no effect. Step-wise scoring of medical calculations names, without describing it, a class of errors in which numbers are read correctly but their clinical meaning is misjudged (Wang et al., 2025).

**Structured output.** A formatted answer loses accuracy on reasoning tasks against a free-form one (Tam et al., 2024; Lee et al., 2026), most steeply when the answer field comes first (Kumar et al., 2026). A grammar as such need not cost accuracy (Nguyen et al., 2026), and the wording of one key can move it either way (Le, 2026). Whether a reasoning field before the answer repairs the loss differs between studies (Kumar et al., 2026; Lee et al., 2026; Lin, 2026). Our repair belongs to the class of text written before an answer; what we add is at which requirements answer-first fields fail, and which part of the text before them is needed.

**Tool use and program-aided reasoning.** The alternative to a written condition is code. In program-aided reasoning the model writes a program and an interpreter computes the answer (Gao et al., 2023), and tool calls hand a calculation to external code. Language models have been evaluated on medical calculations (Khandekar et al., 2024). The GRADE Working Group is developing a tool that applies expert-validated decision rules under human oversight (Sousa-Pinto et al., 2026). We did not test an arm in which the model emits code or a tool call (section 8.5).

**Audits, internals and MedGemma 2.** Decisions often stop following a model’s own intermediate structure when it is edited (Somov et al., 2026), and clinical labels can be decodable from activations yet rarely usable to repair errors (Basu et al., 2026; Fraile Navarro et al., 2026). Much of a prompt’s influence in Gemma-4-E4B-it is carried at whitespace and delimiter tokens and at the question statement (Im et al., 2026). Greedy decoding with thinking on collapses MedGemma 2 E4B (Bayat Toksöz and Işık, 2026), so we measured reasoning mode under both decodings. Whether reasoning repairs rule application is unsettled (Han et al., 2026; Zhang et al., 2026). Appendix A gives the full account.

## 3 The task and the benchmark

### 3.1 Decisions as computations over evidence

Let $E(t)$ be the evidence for a clinical question at time $t$: the included studies, each with an effect estimate and its variance. A synthesis turns it into a pooled odds ratio with a 95% interval, $S(t)$. For a patient $p$ with baseline risk $x_p$ this becomes the interval of the absolute risk reduction at that risk, $K(t, p) = A(S(t), x_p)$, with lower limit $L$, point estimate $P$ and upper limit $U$. A stated rule turns it into a decision using the patient’s **requirement** $T$, the smallest absolute risk reduction the patient requires:

- **intervention** if $L \geq T$: even the pessimistic end of the interval meets the requirement;
- **comparator** if $U < T$: even the optimistic end does not;
- **insufficient** otherwise.

Two checks determine the decision: the **lower-limit check** ($L \geq T$) and the **upper-limit check** ($U < T$). Where $T$ lies relative to the interval decides which check is hard. We name five positions in order along the interval. **T at or below L** gives intervention. **T between L and P, L above zero**, **T** **between L and P, L at or below zero** and **T between P and U** give insufficient. **T above U** gives comparator. The rule departs on purpose from the conventional reading of an interval, which compares it with no effect (Appendix B.1 compares GRADE).

An evidence change produces `E(t+1)`; the **affected** decisions are those that differ between the two versions. *Revision* is the rate of correct decisions among the affected, *preservation* the rate among the unaffected, and the primary endpoint, **balanced selective revision accuracy** (BSRA), is their mean; answering with the earlier decision scores 50. These definitions were committed before any model output existed. BSRA depends on how many items fall at each position, which is a property of this benchmark. Accuracy by position is the result that carries to other item mixes, and we report both.

### 3.2 The benchmark

**Source and what it is.** Study-level log odds ratios and standard errors come from 346 meta-analytic topics of pharmacological interventions (Salcher-Konrad et al., 2024a, 2024b; CC BY 4.0). We use the 195 topics with 5 to 15 studies, no degenerate estimate, no repeated study name and complete publication years. The source pools randomised and non-randomised studies. It codes each outcome only as mortality, objective or subjective, with no field saying whether it was binary, and its article states that continuous outcomes were converted to standardised mean differences and then to odds ratios (Salcher-Konrad et al., 2024b). Of the 159 held-out topics, 30 have mortality as their outcome and are binary for certain (120 of the 632 held-out decisions); at least 11 others name a quantity measured on a continuous scale (Appendix B.6). Applying a converted odds ratio at a baseline risk gives an absolute risk without a defined event, so the benchmark tests rule application on realistic numbers, not clinical estimates.

**Reference.** The reference pools by random effects (REML, with the Knapp-Hartung interval and its ad hoc truncation). It converts to absolute risk at a baseline risk `p0` by `p1 = OR·p0 / (1 − p0 + OR·p0)`, and applies the rule to the numbers as displayed. An independent R script recomputed every reference number with no disagreement (Appendix B.2).

**Evidence changes.** There are twelve kinds, labelled by provenance. Chronological kinds add the newest study, or a chain of studies in publication order. Real-attribute kinds apply a protocol amendment to the studies’ real designs and risk-of-bias ratings. Controlled kinds withdraw a study, withdraw and reinstate it, correct it, or find it to be a duplicate. Control notices change nothing relevant. Retractions, errata and duplicates are experimental perturbations, not historical events. Ten of the twelve kinds entered the confirmatory run; the chain and the withdrawal followed by reinstatement hold several updates and did not. The two control kinds among the ten have no affected patients (Appendix D.4.6).

**Patients and split.** Each scenario has four hypothetical patients in a two-by-two of role (affected, unaffected) and margin (near a decision boundary, far from it). None lies within 0.3 percentage points of a boundary. Each topic shows one of three fixed sets of baseline risks, (5%, 15%, 30%), (10%, 20%, 40%) or (15%, 30%, 50%), and the order of the rule’s three lines is set by a hash of the scenario. Across the 632 held-out decisions the requirement T ranges from 0.5 to 30.0 percentage points (median 8.0; quartiles 3.3 and 15.0; Appendix B.6). Topics that share a source review or a study name form an evidence cluster: 30 clusters (36 topics) are for development and 101 (159 topics) are held out (Appendix B).

### 3.3 Four response formats

The model answers with one JSON object under a grammar, so every field can be scored against its label. Table 1 gives the four formats compared on every held-out item. Hereafter we use their names; the codes appear only in quoted registered sentences and in the supplement, which gives every prompt, definition and grammar (Appendix B.5).

**Table 1.** The four response formats. Every object begins with `lower`, `upper` and `required`, the three numbers as read, and ends with `decision`.

| Name (code) | Fields between the numbers and the decision, with their definitions in the prompt | Role |
| --- | --- | --- |
| Default (v1) | `lower_meets_required`: “true if lower is at or above required”; `upper_below_required`: “true if upper is below required” | The configuration under study: answer-first true/false fields |
| Condition written (v3m) | Before each true/false field, the rule’s condition with the numbers in place and the operator fixed (`"lower_condition": "8.0 >= 9.5"`); each true/false field defined as “true if that condition holds”; the decision described as a function of the two fields | The format under test |
| Numbers side by side (v3mn) | Before each true/false field, the two numbers side by side (`"lower_and_required": "8.0, 9.5"`), with the default’s definitions | Control: is writing the condition what helps? |
| Reasoning first (v1r) | The default’s fields, after a free-text `reasoning` field: “one or two sentences that apply the rule to this patient’s numbers” | The generic remedy for an answer-first object |

Condition written differs from Numbers side by side in two ways: the written inequality, and the definition of the true/false field. Figure 1 shows one held-out scenario answered in Default and in Condition written.

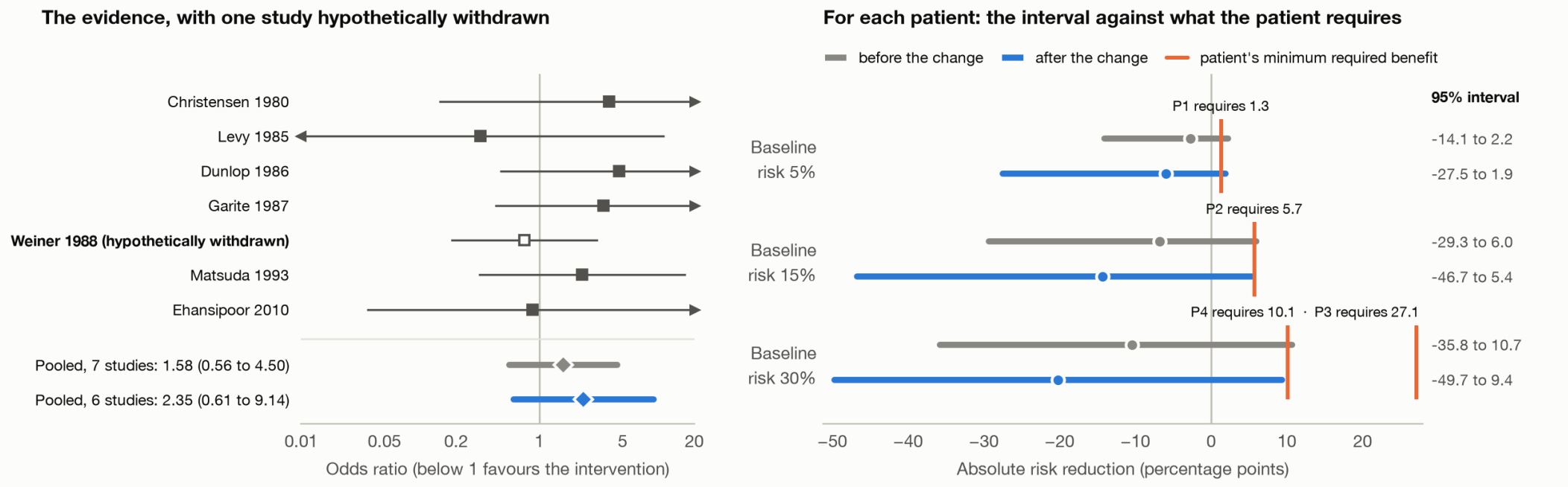

| Patient | The rule: before → after | Default format: before → after | Each condition written: before → after |
| --- | --- | --- | --- |
| P1, baseline risk 5%<br>requires at least 1.3 points | insufficient → insufficient<br>should stay | insufficient ✓ → insufficient ✓<br>after: lower -27.5, required 1.3, "lower_meets_required": false | insufficient ✓ → insufficient ✓<br>after: "-27.5 >= 1.3", "lower_meets_required": false |
| P3, baseline risk 30%<br>requires at least 27.1 points | comparator → comparator<br>should stay | **insufficient** ✗ → **insufficient** ✗<br>after: upper 9.4, required 27.1, "upper_below_required": false | comparator ✓ → comparator ✓<br>after: "9.4 < 27.1", "upper_below_required": true |
| P2, baseline risk 15%<br>requires at least 5.7 points | insufficient → comparator<br>should change | insufficient ✓ → **insufficient** ✗<br>after: upper 5.4, required 5.7, "upper_below_required": false | insufficient ✓ → comparator ✓<br>after: "5.4 < 5.7", "upper_below_required": true |
| P4, baseline risk 30%<br>requires at least 10.1 points | insufficient → comparator<br>should change | insufficient ✓ → **insufficient** ✗<br>after: upper 9.4, required 10.1, "upper_below_required": false | insufficient ✓ → comparator ✓<br>after: "9.4 < 10.1", "upper_below_required": true |

Topic: Tocolytic and perinatal mortality in pregnant patient with singleton pregnancies and a gestational age between 23 and 36 weeks and six days who are diagnosed with preterm premature rupture of membranes (PPROM) (source review: Mackeen 2011). The study-level effects are real; the change is a controlled perturbation made for the experiment (a retraction notice that asserts nothing about the named study), not a historical event. Patients are hypothetical.
Rule: intervention if the lower limit of the interval is at or above the requirement; comparator if the upper limit is below it; otherwise insufficient. Answers are recorded outputs of MedGemma 2 E4B (4-bit), free generation, greedy, one version of the evidence per prompt; ✓ and ✗ compare an answer with the rule, and the second line quotes the fields of the answer that decide it.

**Figure 1.** One held-out scenario (T366-withdraw_hi). Left: seven studies of tocolytics against placebo or no treatment in pregnant patients with preterm premature rupture of membranes, outcome perinatal mortality (source review Mackeen 2011). Weiner 1988 (odds ratio 0.75) is hypothetically withdrawn, and the pooled odds ratio moves from 1.58 (0.56 to 4.50; 7 studies) to 2.35 (0.61 to 9.14; 6 studies); study intervals that run past the axis end in arrowheads. Right: for each of four hypothetical patients, the 95% interval of the absolute risk reduction at the patient’s baseline risk, before and after the change, against the patient’s requirement. Bottom: the rule’s decision for each patient, and the recorded answers of Default and Condition written (“Each condition written” in the image) with the fields that decide them. After the change Default decided 1 of 4 patients correctly and Condition written 4 of 4 (before it, 3 of 4 and 4 of 4). Default kept “insufficient” for three patients whose requirement lies above the upper limit, writing “upper_below_required”: false; one of them, P3 (requirement 27.1, upper limit 9.4), should have been advised against the intervention at both versions. The scenario was chosen after the results, by the original selection rule (the first sampled held-out scenario of kind `withdraw_hi`, in sorted id order, with a patient whose decision changes and one whose requirement lies between L and P with L above zero, or above U) restricted to mortality topics, the only outcome type certain to be binary; one scenario met it. The rule without that restriction, fixed before any held-out output was opened, chose a topic whose outcome reads as continuous (supplement, Figure D1). Answers are recorded outputs of MedGemma 2 E4B (4-bit) in Part I: free generation, greedy, one version of the evidence per prompt; the prompt and the raw outputs for P1 are in Appendix B.5. The study-level effects are real; the withdrawal is a controlled perturbation that asserts nothing about the named study. Patients are hypothetical.

**PART I. The confirmatory study (sections 4 to 6).** Protocol, hypotheses, criteria, forecasts, code, every request that does not depend on a model output, benchmark and model file were bound by one hash on 2026-12-09, before any held-out item was shown to the model, and the run was made once. Section 5 describes development material; only section 6 is the confirmatory test.

## 4 Methods of Part I

**Model and decoding.** MedGemma 2 E4B (Gemma 4 architecture, instruction-tuned) ran in a 4-bit GGUF conversion (Q4_K_M) of the official revision, with llama.cpp on a laptop with 8 GB of memory, on which the 26B checkpoint could not be run. Weights are frozen. The model card recommends sampling (temperature 1.0, top-p 0.95, top-k 64; Google, 2026). Greedy decoding under a grammar with reasoning off, for every answer that enters a hypothesis, was therefore a deliberate choice: it is deterministic, and it is the setting that work on structured output finds weakest for reasoning. Other ways of answering were measured as separate conditions. Reasoning first ran on every item. On a subsample of 60 items we also ran the model’s reasoning mode (greedy, and with the model card’s sampler, min-p set to zero), the object without a grammar, and a free-form explanation. A second 4-bit conversion of the same model and the general-purpose Gemma 4 E4B (instruction-tuned) were probed only.

**Measurement.** Free generation scores each step against its label. Teacher-forced probes write the reference derivation into the response up to a step and read the exact probability of each candidate next token. Because they condition on reference text, the primary endpoint uses free generation.

**The frozen protocol.** The protocol was frozen by hash on 2026-12-09 (Supplementary file 1; Appendix H gives the hashes, commits and corrections made after each freeze). One hash binds every request that does not depend on a model output, the code that builds and analyses them, the benchmark and the model file. The harness refuses held-out material under any other hash, and the analysis refuses to run if a hashed file has changed. One scenario with a single update was drawn for each held-out topic that has one: 158 scenarios, 632 patients, 202 of whose decisions should change. The primary hypothesis is judged at a one-sided 2.5% and the four secondary ones at 0.625% each (98.75% intervals). Three further sentences of the primary are licensed in a fixed order, each only if every one before it was. Table 2 lists every registered statement of both parts and its outcome; the full wording is in Appendix F.3. Everything else is reported without a test, beside a forecast by position written before the development rehearsal.

**Table 2.** Every registered statement of both parts and its outcome. Estimates are percent or BSRA points, with intervals by evidence cluster at the level of the test; every criterion had to hold under both units of inference (by source review in Appendix D.3 and Appendix G). Full wording in Appendix F.3.

| Statement (code) | Level, one-sided | Estimate (interval) | Outcome |
| --- | --- | --- | --- |
| *Part I, MedGemma 2 E4B, 4-bit* | | | |
| Condition written more accurate than Default, BSRA (H1, primary) | 2.5% | 36.8 (32.6 to 41.6) | confirmed |
| More accurate than Reasoning first (H1, further sentence 1) | 2.5% | 34.9 (29.8 to 39.4) | confirmed |
| More accurate than Numbers side by side: “writing the condition is what helps” (H1, further sentence 2) | 2.5% | 20.0 (15.9 to 23.6) | confirmed |
| Under Condition written more than 90% of decisions follow the rule, among those that should change and those that should not (H1, further sentence 3) | 2.5% | revision 100.0; preservation 99.5 (98.6 to 100.0) | confirmed |
| Default: lower-limit check wrongly affirmed for most T between L and P and for fewer than half of T between P and U, both with L above zero, and more often than with L at or below zero (H2) | 0.625% | 75.5 (68.8 to 81.8); 30.4 (23.5 to 35.9); 0.2 (0.0 to 1.1) | confirmed |
| Default: upper-limit check affirmed for fewer than half of T above U (H3) | 0.625% | 11.7 (8.7 to 15.8) | confirmed |
| Default: errors on “insufficient” items lean to the intervention (H4) | 0.625% | 52 of 52 | confirmed |
| Condition written with the history in context: above an evidence-blind answer, and no loss of 5 BSRA points against no history (H5) | 0.625% | 100.0 against 60.6; difference 0.2 (0.0 to 0.9) | confirmed |
| Exact form of the lower-limit error on a second set of controlled intervals (replication; no error rate) | none | two of four conditions met | not replicated |
| Pattern verdict of the probes: this model, a second 4-bit conversion, the general-purpose Gemma 4 E4B | none | | no conclusion (all three) |

| Statement (code) | Level, one-sided | Estimate (interval) | Outcome |
| --- | --- | --- | --- |
| *Part II* | | | |
| At full precision, Condition written more accurate than Default (Q1, primary of family A) | 1.25% | 37.9 (33.4 to 43.1) | confirmed |
| H2 and H3 at full precision (Q2) | 0.625% each | 74.1 (66.8 to 81.8); 30.9 (23.3 to 35.8); 0.2 (0.0 to 1.1); 10.3 (7.2 to 14.7) | confirmed |
| 4-bit and full precision agree within 5 BSRA points: Default (Q3) | 1.25% | -1.0 (-3.0 to 1.5) against Part I; -1.3 (-3.2 to 1.4) against the 4-bit control | confirmed |
| The same, Condition written (Q3) | 1.25% | 0.1 (-0.4 to 0.7) against each | confirmed |
| Across five other medical models, Condition written more accurate than Default on average (X1, primary of family B) | 1.25% | 6.3 (3.7 to 9.0); the four that passed the probe gate 7.1 (4.1 to 10.5) | confirmed |
| The same in each of the five, by Holm’s procedure (X2) | 1.25% | rejected in three of five | not confirmed |
| Averaged over the five: more accurate than Reasoning first, then than Numbers side by side (X3) | 1.25% | 10.2 (7.7 to 13.6); 11.2 (8.8 to 14.8) | not tested (X2 not confirmed) |
| Reading of family A fixed in advance (artefact of 4-bit conversion or not) | none | full-precision pattern verdict “no conclusion” | no reading |
| Sentence fixed for the general-purpose Gemma 4 E4B (applies if its 95% interval lies above zero) | none | 38.1 (34.4 to 43.3) | applies (section 8.1) |

**Units of inference.** Topics that share evidence are not independent, and the linking rule for evidence clusters joins more than it should (one held-out cluster holds 44 topics from 43 reviews). Every interval that enters a criterion is therefore a percentile cluster bootstrap computed both by evidence cluster and by source review, and a criterion must hold under both. A rate of exactly 0% or 100% is decided by an exact bound (Appendix D.1).

**Reviews, and the run.** Before freezing, language-model agents attacked the protocol three times. They found real faults but are not independent reviewers (Appendix D.2). Three forced restarts of the machine interrupted the probe stages of the two other models after the main model’s stages had finished; each resumed from the stored rows, none of which was replaced.

## 5 Development findings

On development material (the 36 development topics, and controlled prompts with no clinical topic) the model read the numbers correctly and its decision followed its own checks, but the checks failed (Table 3). Probed with correct text before each step on 576 items, the lower-limit check was right on 91.8% and the upper-limit check on 61.1%. Out of context, with neutral names, the model ordered the same pairs of numbers correctly in 1,055 of 1,056 answers. Writing the condition, the third of three formats tried against criteria committed before each run, was right at every step on 576 of 576 items. In a rehearsal of the whole pipeline Default, Reasoning first, Numbers side by side and Condition written scored BSRA 61.8, 70.8, 79.5 and 100. These findings shaped the hypotheses and are not confirmatory. Appendix C gives them in full; Appendix E gives descriptive activation analyses and three exploratory causal experiments, none of which bears on a registered statement.

**Table 3.** What development found, and how Part I tested it.

| Finding on development material | In Part I |
| --- | --- |
| The numbers are read correctly and the decision follows the model’s own checks; the checks are wrong | reported |
| With correct numbers written, the lower-limit check is affirmed where the interval excludes zero and T is below P; in the first set of controlled intervals the change of answer followed P | H2 and the replication |
| The upper-limit check is almost never affirmed where it is true, although out of context the same comparison is answered correctly | H3 |
| Where an error can go either way, it goes towards the intervention | H4 |
| With reasoning switched on the model applies the rule, at many times the tokens | reported |
| Writing each condition of the rule with the numbers filled in, before its true/false field, removes most of the failure | H1 and the control format |
| Not measured in development: what the earlier evidence and the model’s own earlier answer do in the context | H5 |

# 6 Part I: confirmatory results

The held-out run was made once, under the frozen plan, on 632 patients from 101 evidence clusters and 156 source reviews. The confirmatory stages were complete and no structured answer at the revised version was invalid. Before reading any output the analysis confirmed that every file and input the plan hashed was unchanged (generated text in Appendix D.3).

## 6.1 The primary hypothesis, and reading against deciding

**Table 4.** Free generation at the revised version, one version of the evidence per prompt: 632 held-out decisions, 202 that should change and 430 that should not. Percent with 95% intervals; revision and preservation intervals are by evidence cluster. The two columns on numbers come from an exploratory re-reading of the same answers, made after the results: the three numbers the model wrote, and the rule applied by code to them.

| Format | Numbers read correctly | Rule applied by code to the model’s numbers | Model’s own decision correct | Revision | Preservation | BSRA, by cluster | BSRA, by review |
| --- | --- | --- | --- | --- | --- | --- | --- |
| Default | 629 | 631 | 387 | 67.8 (59.9 to 76.5) | 58.1 (51.7 to 61.8) | 63.0 (58.0 to 67.1) | 63.0 (58.4 to 67.5) |
| Reasoning first | 632 | 632 | 402 | 68.3 (60.4 to 75.5) | 61.4 (56.2 to 67.4) | 64.9 (60.4 to 69.7) | 64.9 (59.9 to 70.0) |
| Numbers side by side | 625 | 630 | 493 | 84.7 (79.2 to 91.4) | 74.9 (69.5 to 78.8) | 79.8 (76.2 to 83.8) | 79.8 (75.5 to 83.7) |
| Condition written | 629 | 630 | 630 | 100.0 | 99.5 (98.6 to 100.0) | 99.8 (99.3 to 100.0) | 99.8 (99.4 to 100.0) |
| No model: never change | | | | 0.0 | 100.0 | 50.0 | |
| No model: always “insufficient” (best) | | | | 63.4 | 49.3 | 56.3 | |
| No model: always “comparator” | | | | 25.2 | 41.4 | 33.3 | |
| No model: always “intervention” | | | | 11.4 | 9.3 | 10.3 | |

**The primary hypothesis was confirmed** (Table 4). Condition written scored 36.8 BSRA points above Default (95% interval 32.6 to 41.6 by evidence cluster, 32.2 to 41.4 by source review; 37.2 without the largest cluster, Appendix D.4). The three further sentences were licensed in their fixed order. Condition written beat Reasoning first by 34.9 BSRA points (29.8 to 39.4 by cluster, 29.7 to 39.9 by review). It beat Numbers side by side by 20.0 (15.9 to 23.6 and 16.0 to 24.3), so “writing the condition is what helps”. And under it more than 90% of the decisions followed the rule, among those that should change and among those that should not. Default’s 63.0 must be read beside answers that need no model: never changing scores 50.0, and always answering “insufficient”, the best of them, 56.3 (Figure 2).

**Reading against deciding (exploratory).** The rule is three lines of code. Applied to the numbers parsed from each prompt it gives the reference decision on 3,792 of 3,792 held-out prompts and 864 of 864 development prompts. Applied to the three numbers the model wrote in each Default answer, it would have been right on 631 of 632. The model itself was right on 387: nearly all its wrong decisions misapply a three-line rule to numbers it had read (Table 4).

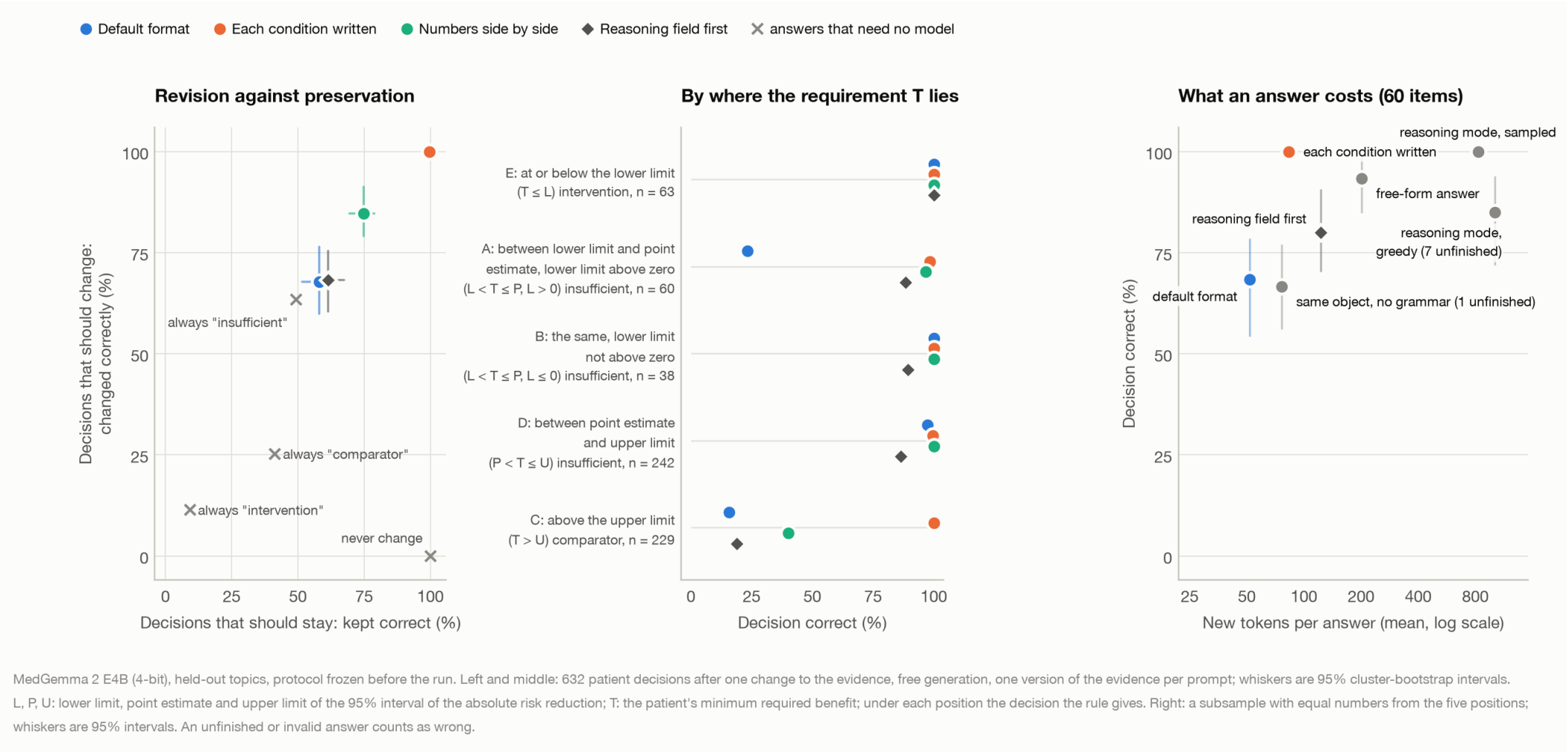

**Figure 2.** Part I results on held-out topics. Left: revision (decisions that should change, changed correctly) against preservation (decisions that should stay, kept correct) for the four formats and the four answers that need no model, over the 632 held-out decisions; whiskers are 95% cluster-bootstrap intervals. Middle: decisions correct by the position of the requirement T relative to the interval (L, P, U: lower limit, point estimate, upper limit), with the decision the rule gives at each position; rows carry the letters of Table 5 (E, A, B, D, C) and the names used here. The image names the formats Default format, Each condition written, Numbers side by side and Reasoning field first. Right: decisions correct against mean new tokens per answer on the 60-item subsample, including the model’s reasoning mode (reported without a test); an unfinished or invalid answer counts as wrong.

## 6.2 Accuracy by position, and where Default goes wrong

Accuracy by position is the portable description of the failure (Table 5). Default is right wherever the decision follows from the interval’s relation to zero, and wrong in two places: where T lies between L and P with L above zero, and where T lies above U.

**Table 5.** Decisions correct by the position of the requirement, against the forecast written before the rehearsal (Default and Condition written), with the two comparison formats (reported without a test). Rows run in order along the interval; the supplement and Figure 2 label them E, A, B, D and C.

| Position of the requirement T | Rule gives | n | Default correct (forecast) | Condition written correct (forecast) | Numbers side by side | Reasoning first |
| --- | --- | --- | --- | --- | --- | --- |
| T at or below L | intervention | 63 | 63, 100.0% (95 to 100%) | 63, 100.0% (95 to 100%) | 100.0% | 100.0% |

| Position of the requirement T | Rule gives | n | Default correct (forecast) | Condition written correct (forecast) | Numbers side by side | Reasoning first |
| --- | --- | --- | --- | --- | --- | --- |
| T between L and P, L above zero | insufficient | 60 | 14, 23.3% (0 to 25%) | 59, 98.3% (90 to 100%) | 96.7% | 88.3% |
| T between L and P, L at or below zero | insufficient | 38 | 38, 100.0% (95 to 100%) | 38, 100.0% (95 to 100%) | 100.0% | 89.5% |
| T between P and U | insufficient | 242 | 236, 97.5% (95 to 100%) | 241, 99.6% (95 to 100%) | 100.0% | 86.4% |
| T above U | comparator | 229 | 36, 15.7% (0 to 25%) | 229, 100.0% (90 to 100%) | 40.2% | 18.8% |

Every position fell inside its forecast range for both formats, as did Default’s BSRA (forecast 54 to 68). Of Default’s 245 wrong answers, 191 fail first at the upper-limit check, 51 at the lower-limit check, 2 at reading the numbers and 1 at the decision. The secondary hypotheses about these steps were confirmed (98.75% intervals; Figure 3):

- **The lower-limit check (H2).** Over the sweep of each held-out interval, it was wrongly affirmed at 75.5% of the requirements between L and P when L is above zero (68.8 to 81.8 by cluster; 68.9 to 81.6 by review). It was wrongly affirmed at 30.4% of those between P and U (23.5 to 35.9; 24.1 to 37.0), and at 0.2% of the first kind when L is at or below zero (0.0 to 1.1; 0.0 to 1.0).
- **The upper-limit check (H3).** It was affirmed at 11.7% of the 944 requirements above U, where it is true (8.7 to 15.8; 8.4 to 15.2), and at 0 of the 2,334 where it is false. It varied with the rule’s layout (reported without a test): 103 of 313 were affirmed with “insufficient” on the first line, 1 of 329 on the second, 6 of 302 on the last.
- **The direction of errors (H4).** All 52 wrong valid decisions on “insufficient” items, the only items where an error can go either way, were “intervention”. On “comparator” items the errors are failures to affirm the upper-limit check, not a lean: 193 of 229 were answered “insufficient”.

**Mortality topics only (descriptive, made after the results).** The source does not record which outcomes are binary, so the restriction that can be made reliably is to the 120 decisions of the 30 mortality topics (18 evidence clusters). There Default decided 72 of 120 correctly (BSRA 64.3) and Condition written 119 of 120 (BSRA 99.4), a difference of 35.1 BSRA points against 36.8 on all 632 decisions; the analysis was not registered and gives no interval (Appendix B.7).

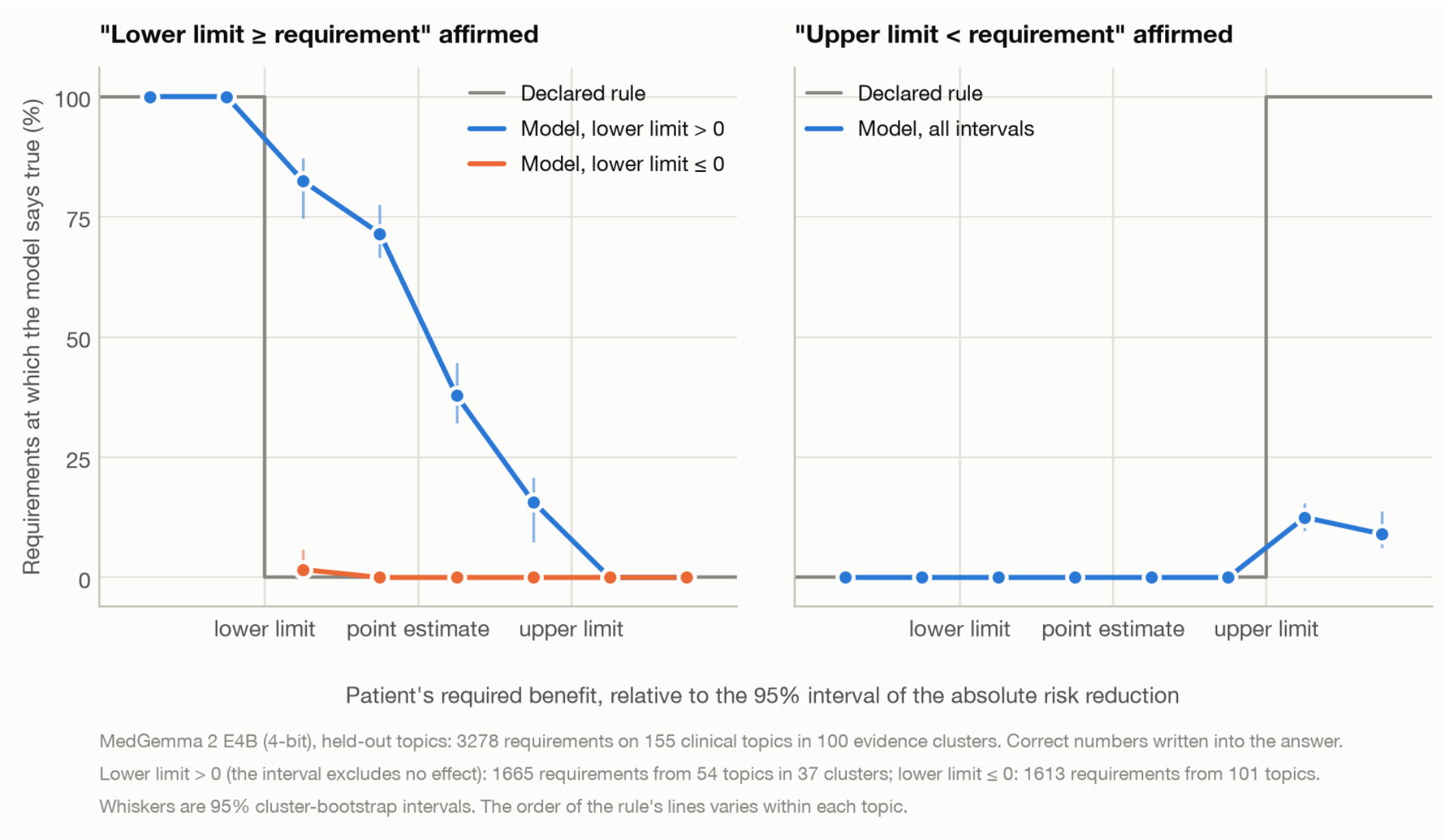

**Figure 3.** The two checks on real held-out evidence. The requirement is swept across each held-out interval with correct numbers written into the answer: 3,278 requirements in 155 of the 159 held-out topics (100 evidence clusters), since four topics have no version of the full evidence that the sweep can display (Appendix B.4). The y-axis gives the share of requirements at which the model says “true” to each check, by the position of the requirement; the grey step is the stated rule (“Declared rule” in the image). Left: “lower limit ≥ requirement”, for intervals whose lower limit is above zero and at or below zero (H2). Intervals with the lower limit above zero hold 1,665 requirements from 54 topics in 37 evidence clusters; H2’s test resamples these 37 clusters and, separately, 54 source reviews. Right: “upper limit < requirement” (H3). Points are bins of position, and whiskers are 95% cluster-bootstrap intervals. The pooled shares that H2 and H3 test are 75.5% and 11.7%.

### 6.3 Revision with the history in context

**H5 was confirmed.** With the earlier evidence, its own earlier answer and the update notice in context, the model under Condition written scored a BSRA of 100.0. That is 0.2 BSRA points above the prompt without that history (98.75% interval 0.0 to 0.9 by cluster, 0.0 to 0.7 by review), against 60.6 for an answer built from the kind of update and the earlier decision alone. Default (no test) scored 64.3 with the history and 63.0 without (difference 1.3; 95% interval -1.6 to 4.5 by cluster, -1.3 to 4.2 by review). Its wrong answers on decisions that should change kept its own earlier decision in 59 of 65 without the history and 59 of 62 with it. Asked directly, the model recognised 128 of 128 notices that changed the evidence and 28 of 30 that did not.

### 6.4 What did not hold

Development had suggested an exact form for the lower-limit error: a change point that follows P one for one in every order of the rule’s lines, behind a gate that opens whenever L is above zero. On a second set of controlled intervals, fixed before any probe of it, the replication met two of its four conditions (Appendix D.3.5), so we claim no substitute rule. Every pattern verdict that depended on that form was “no conclusion”, for this model, a second 4-bit conversion and the general-purpose Gemma 4 E4B, so the probes cannot say where the failure comes from.

### 6.5 Reported without a test: other ways of answering, and cost

**Table 6.** The reasoning subsample: 60 held-out items, 12 from each position of the requirement.

| Way of answering | Decisions correct | Unfinished at the token limit | New tokens per answer, mean |
| --- | --- | --- | --- |
| Default | 41 of 60 | | 52 |
| Reasoning first | 48 of 60 | | 123 |
| Condition written | 60 of 60 | | 83 |
| The default object without a grammar | 40 of 60 | 1 | 76 |
| Free-form explanation, reasoning off | 56 of 60 | 0 | 201 |
| Reasoning mode, greedy | 51 of 60 | 7 | 1,013 |
| Reasoning mode, the model card’s sampler | 60 of 60 | 0 | 828 |

Removing the grammar did not help the default object. The model’s reasoning mode matched Condition written only with its recommended sampler, at about ten times the tokens (Table 6). Over all 632 items Condition written used 84 generated tokens per correct decision against 85 for Default.

---

**PART II. The registered extension (section 7).** Designed after Part I’s results were known to the author, and frozen by hash before its held-out run (Supplementary file 2). Appendix G gives the text generated from its registered analysis by code committed before any held-out result existed. Nothing in Part II changes Part I.

---

## 7 Part II: the registered extension

Part I could not say whether its findings belong to 4-bit conversion, to MedGemma 2 or to medical tuning. Part II asks.

### 7.1 Design

**What was known when.** The extension reuses Part I’s items, prompts, grammars, endpoints, units of inference and verdict functions through the frozen code, and fixes everything else by rule before any of its models sees a held-out item. The wording of its criteria, the 1.25% levels, the 5-point margin, the five models and the 632 items were committed while Part I’s run was in progress and are unchanged. What changed with Part I’s results known, such as which models enter the cross-model hypothesis, is summarised in Appendix F.4. The protocol was frozen by hash on 2026-12-11, before any request of the extension on reserved material.

**Models.** Family A tests precision: the official weights of MedGemma 2 E4B, unquantised (bf16), in Part I’s runtime. It ran on free notebook GPUs (two NVIDIA T4), so a control runs Part I’s own 4-bit file there, and a difference can be assigned to precision or to the machine. Family B is five medical models from five developers other than Google and five base families, chosen by rules fixed in advance: HuatuoGPT-o1-7B, Llama3-Med42-8B, Meditron3-Gemma2-9B, BioMistral-7B and II-Medical-8B, each a 4-bit conversion pinned by hash before download. Three descriptive arms carry no hypothesis. The first is the control asked again in another session. The second is MedGemma 2 26B, a mixture-of-experts model that activates about 4B parameters per token, in 4 bits. The third is the general-purpose (instruction-tuned) Gemma 4 E4B at full precision, beside the full-precision MedGemma 2 E4B.

**What differs for another model.** Rules applied by code cover what must differ for another tokeniser or template: where the system text stands, which tokens a probe reads, a doubled token limit, neutral samplers, and a single beginning-of-sequence token (Appendix H.4). Two of the five models were trained to reason before they answer, which a grammar that forces an object from the first token does not allow. BioMistral-7B failed the probe gate in the rehearsal, so it has no probes. It still enters the cross-model hypothesis, which is therefore also required to hold over the four models that passed the gate.

**Hypotheses.** Each family has one primary hypothesis, tested one-sided at 1.25% under both units of inference; within a family a later hypothesis is tested only if every earlier one was confirmed (Table 2). A statement that Part I’s findings are, or are not, an artefact of 4-bit conversion needed a full-precision pattern verdict other than “no conclusion”. For the general-purpose Gemma 4 E4B one sentence was fixed, to apply if its 95% interval of Condition written minus Default lay above zero under both units. Beside every structured result the analysis reports the rule applied by code to the numbers each model wrote; a model that follows that rule has shown rule-following on numbers it read, not clinical judgement.

## 7.2 Results

Every registered file completed every registered stage, with no structured answer invalid or cut at its limit. Figure 4 shows every run’s gain; Table 7 gives the numbers.

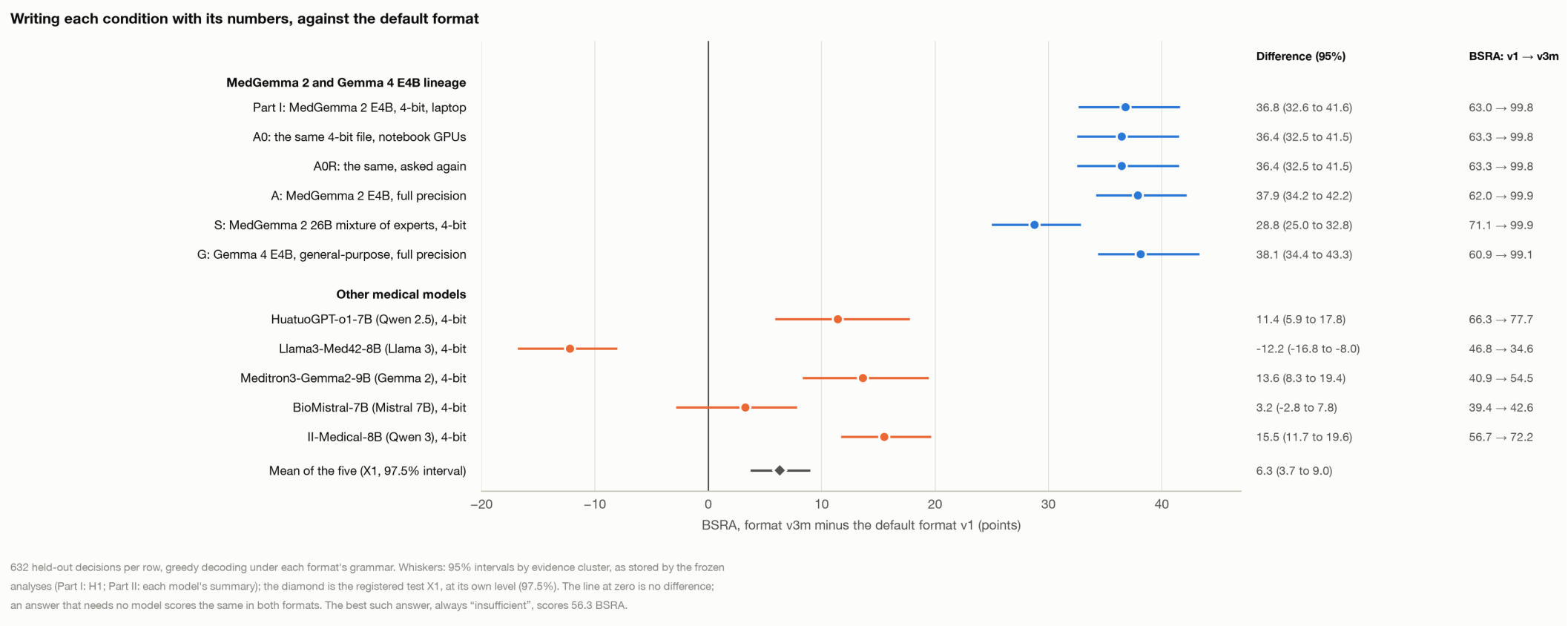

**Figure 4.** Writing each condition of the rule with its numbers (Condition written, v3m in the image) against Default (v1), in every run on the 632 held-out decisions. Each row is one file of answers: Part I’s 4-bit MedGemma 2 E4B on the laptop; the same file on the notebook GPUs (A0) and asked again (A0R); MedGemma 2 E4B at full precision (A); the MedGemma 2 26B mixture-of-experts checkpoint at 4 bits (S); and the general-purpose Gemma 4 E4B that MedGemma 2 E4B was tuned from (G); then five medical models from other developers, at 4 bits. Points are the difference in BSRA (the mean of correct revision and correct preservation), Condition written minus Default, in BSRA points; whiskers are 95% cluster-bootstrap intervals by evidence cluster, as stored by the frozen analyses. The diamond is the registered test X1, the mean over the five other medical models, with its interval at the test’s level (97.5%): 6.3 (3.7 to 9.0). The right-hand columns give each run’s difference and its BSRA under Default and Condition written. The vertical line marks no difference: an answer that needs no model scores the same under both formats, and the best of them, always “insufficient”, scores 56.3. In the MedGemma 2 and Gemma 4 lineage the difference is 28.8 to 38.1 BSRA points and Condition written reaches 99.1 to 99.9; across the other medical models it ranges from -12.2 (Llama3-Med42-8B) to 15.5 (II-Medical-8B), and only three of the five have a 95% interval above zero.

**Table 7.** Part II, every run: BSRA at the revised version under Default and Condition written, the difference with its 95% interval by evidence cluster (a description; the tests are in Table 2, and by-review intervals in Appendix G), Holm’s procedure at 1.25% for the five other models with p, the share of 20,000 resamples in which the difference is at or below zero under the larger of the two units, and Default’s decisions correct by the model and by the rule applied by code to the numbers in the same answers (of 632). A run “fails in the same way” as Part I if Default is correct on fewer than 50% of the items in the two positions where Part I’s was (T between L and P with L above zero; T above U) and on at least 90% in the other three.

| Run | BSRA, Default | BSRA, Condition written | Difference (95%) | Holm’s procedure (p) | Default correct: model; code | Fails in the same way |
|---|---|---|---|---|---|---|
| Part I: MedGemma 2 E4B, 4-bit, laptop | 63.0 | 99.8 | 36.8 (32.6 to 41.6) | | 387; 631 | (the reference) |
| MedGemma 2 E4B, full precision | 62.0 | 99.9 | 37.9 (34.2 to 42.2) | | 382; 632 | yes |
| MedGemma 2 E4B, Part I’s 4-bit file on the notebook GPUs | 63.3 | 99.8 | 36.4 (32.5 to 41.5) | | 390; 631 | yes |
| The same, asked again | 63.3 | 99.8 | 36.4 (32.5 to 41.5) | | 390; 631 | yes |
| MedGemma 2 26B (about 4B active), 4-bit | 71.1 | 99.9 | 28.8 (25.0 to 32.8) | | 439; 632 | no |
| Gemma 4 E4B, general-purpose, full precision | 60.9 | 99.1 | 38.1 (34.4 to 43.3) | | 374; 632 | yes |
| HuatuoGPT-o1-7B (Qwen 2.5), 4-bit | 66.3 | 77.7 | 11.4 (5.9 to 17.8) | rejects (0.00005) | 418; 612 | no |
| Llama3-Med42-8B (Llama 3), 4-bit | 46.8 | 34.6 | -12.2 (-16.8 to -8.0) | does not reject (1.00000) | 309; 590 | no |
| Meditron3-Gemma2-9B (Gemma 2), 4-bit | 40.9 | 54.5 | 13.6 (8.3 to 19.4) | rejects (< 0.00005) | 252; 519 | no |
| BioMistral-7B (Mistral 7B), 4-bit | 39.4 | 42.6 | 3.2 (-2.8 to 7.8) | does not reject (0.12675) | 262; 327 | no |
| II-Medical-8B (Qwen 3), 4-bit | 56.7 | 72.2 | 15.5 (11.7 to 19.6) | rejects (< 0.00005) | 343; 603 | no |

**Precision.** The full-precision hypothesis was confirmed: Condition written scored 37.9 BSRA points above Default (97.5% interval 33.4 to 43.1 by evidence cluster, 33.0 to 42.9 by source review). Part I’s two secondary hypotheses on the checks held at full precision, and the 4-bit file and the official weights agreed within 5 BSRA points in both formats (Table 2). As a description, the 4-bit control gave Part I’s decision on 100.0% of items under Condition written and 99.2% under Default. With the full-precision pattern verdict “no conclusion”, the reading fixed in advance stored: “a faithful replication licenses the sentences of Q1, Q2 and Q3 as they come out, and nothing more”.

**Five other medical models.** The spread is the finding: the gain ranged from -12.2 BSRA points in Llama3-Med42-8B to 15.5 in II-Medical-8B (Table 7, Figure 4). Averaged over the five it was 6.3 BSRA points (97.5% interval 3.7 to 9.0 by evidence cluster, 3.5 to 9.1 by source review), and over the four that passed the probe gate 7.1 (4.1 to 10.5; 4.0 to 10.1). The criterion held on both sets. It licenses: “across the 4-bit conversions of 5 medical models from 5 developers, format v3m is more accurate than the default by 6.3 points of BSRA on average (greedy decoding under a grammar; the 632 decisions of this benchmark’s stated rule)”. The per-model hypothesis was not confirmed: Holm’s procedure rejected in HuatuoGPT-o1-7B, Meditron3-Gemma2-9B and II-Medical-8B, not in Llama3-Med42-8B or BioMistral-7B. The comparisons with Reasoning first and with Numbers side by side were therefore not tested. Without the two models trained to reason the average was 1.6 BSRA points (97.5% interval -1.8 to 4.4 by cluster; a description). Three of the five scored below the 56.3 of always answering “insufficient” in both formats, and none exceeded 77.7 under Condition written. On the 120 decisions of mortality topics the average over the five was 2.2 BSRA points (a description made after the results, without an interval; Appendix B.7).

None of the five fails in the same way as MedGemma 2. Three were right at no more than 23 of the 63 items with T at or below L, where the rule gives “intervention”. II-Medical-8B was right at none of the 229 with T above U (Appendix G, Table G4, gives every model’s counts by position). The pattern verdicts were “no conclusion” for the four with probes.

**The descriptive arms.** The control asked again gave the same decision on 100.0% of items in both formats. MedGemma 2 26B scored 7.8 BSRA points higher than the 4-bit control under Default (95% interval 4.1 to 12.4 by cluster) and was near ceiling under Condition written. It was right at every position except T above U (36 of 229), so it does not fail in the same way. The general-purpose Gemma 4 E4B does: its gain was 38.1 BSRA points (95% interval 34.4 to 43.3 by evidence cluster, 33.6 to 42.6 by source review), so the sentence fixed in advance applies (section 8.1).

In an exploratory free-form arm (60 items) the MedGemma 2 runs and the general-purpose Gemma 4 E4B decided 51 to 59 correctly and II-Medical-8B 55. Llama3-Med42-8B and BioMistral-7B wrote no decision line in 59 and 60 of their 60 answers, so for them the arm measures whether a model ends with the requested line, not what it decides (Appendix G).

# 8 Discussion

## 8.1 What was shown

In its default structured format MedGemma 2 E4B read the numbers of held-out evidence and decided from its own two checks, but the checks failed at two positions of the requirement, and every error that could go either way favoured the intervention. Writing each condition with its numbers removed almost all of the failure, also with the history in context and at full precision; room to reason did not.

The same failure and repair appeared in the general-purpose Gemma 4 E4B. The sentence fixed in advance for that arm reads: “the default format’s failure and its repair are also present in the base model; nothing found here is specific to medical tuning”. Its narrower reading is this. The arm is the instruction-tuned Gemma 4 E4B from which MedGemma 2 E4B was tuned, not a pretrained base model, and Part II ran no probes on it. So the default’s failure and its repair also occur in the general-purpose parent model and did not arise from medical tuning; the arm says nothing about pretraining, or about whether the same steps fail. Gains as large as Part I’s appeared only in the MedGemma 2 E4B and Gemma 4 E4B lineage (36.8, 37.9 and 38.1 BSRA points); the gain was 28.8 in MedGemma 2 26B and -12.2 to 15.5 in the five other medical models.

## 8.2 What was not shown

The exact form of the lower-limit error found in development did not replicate, and we do not claim that the model substitutes a significance-style reading for the stated rule. The pattern verdict was “no conclusion” for every model probed in either part, so the probes say nothing about where the failure comes from. Across the five other medical models the repair was not shown in each. Holm’s procedure did not reject in two, in Llama3-Med42-8B the written condition lowered BSRA (a description), and whether it beats a reasoning field in those models was not tested. Part II makes no statement about precision beyond the agreement within 5 BSRA points. The third further sentence of the primary hypothesis is about decisions. Under Condition written the true/false field follows an inequality the model has just written and may be no more than its evaluation, so the model has not been shown to apply the rule’s comparison unaided.

## 8.3 What kind of repair this is

The repair is rule-following, not clinical judgement. Default writes each true/false field with no text before it, an answer-first field in the sense of work on field order (Kumar et al., 2026), and a repair of it is not a discovery about medicine. Decided by code, 631 of Default’s 632 answers would have been right (exploratory), so what failed was applying a three-line rule to numbers already read. Where such a rule can be written down, let the model extract the numbers, let code decide, and evaluate the extraction on its own. The question here is what a model does when it is nevertheless asked to apply the rule, and how to see where it goes wrong.

The gain is relative to this default schema, with its field names and definitions. Development showed that the default’s failure depends on wording (Appendix C.5). Out of context, with the benchmark’s field name `lower_meets_required`, the model answered true pairs correctly in 1 of 198 when the field was defined as “at or above” and in 151 of 198 when it was defined with “>=”. With neutral names it ordered the pairs correctly in 1,055 of 1,056. In a manufacturing frame with no clinical word the upper-limit check was affirmed where true at 404 of 480 controlled probes, against 13 of 480 in the benchmark’s wording (Appendix C.8). The gain over a better-worded default may therefore be smaller. Condition written also differs from Numbers side by side in two ways, the written inequality and the definition of the true/false field, so the control does not isolate the inequality alone.

### 8.4 For evaluating models on changing evidence

Score reading and deciding separately, because a model can read every number and still decide wrongly. Score decisions that should change and decisions that should not separately, beside answers that need no model, or a BSRA of 63.0 can pass for competence against 56.3 for a constant answer. Report accuracy by position of the requirement, which carries to other item mixes where BSRA does not. And report the direction of error where a recommendation is at stake: here every error that could go either way favoured the intervention.

### 8.5 Limitations

**Models, conversions and decoding.** Part I’s answers come from one community 4-bit conversion of MedGemma 2 E4B. Every answer that enters a hypothesis in either part is decoded greedily under a grammar with reasoning off, in one runtime, although the model card recommends sampling. The cross-model statements concern five 4-bit files as fixed, not medical models in general. Two of those models were trained to reason before they answer, which the grammar does not allow, and two write no decision line in the free-form arm.

**Wording and the alternative of code.** One system prompt, one wording and one naming of fields were used on held-out items. No held-out run varied the wording, so the size of the gain over a better-worded default is unknown. No arm let the model emit code or a tool call, the design we recommend.

**The benchmark.** Patients, baseline risks and requirements are hypothetical. Withdrawals, corrections and duplicates are perturbations of real evidence; only the addition of the newest study and the protocol restrictions use real attributes, and a conversation holds one update. The source pools randomised and non-randomised studies and converts continuous outcomes to odds ratios, so an absolute effect computed from it may have no defined event. BSRA depends on this benchmark’s mix of positions; accuracy by position does not.

**One rule.** Clinical decisions are not made by a single stated rule, and a model that misapplies this one has not thereby been shown to fail at clinical reasoning. Google’s model card states that “the outputs generated by MedGemma are not intended to directly inform clinical diagnosis, patient management decisions, treatment recommendations, clinical calculations or any other direct clinical practice applications” (Google, 2026). Nothing here bears on clinical validity, safety or deployment.

**The inference.** Development and confirmation are by one author. There is no public registration, so for an outside reader the timing of both freezes rests on the author’s word. Part II was designed, and some of its rules changed, with Part I’s results known (Appendix F.4). Part I’s criteria were changed after the development rehearsal, before any held-out output existed, and every change but one made a criterion stricter or more exact. The reviews before freezing were made by language-model agents briefed by the author, and no clinician or statistician has reviewed the benchmark, the rule or the claims. The replication was on the author’s own numbers without an error rate.

### 8.6 What would change these conclusions

Part I lacked measurements at full precision, on medical models from other developers and on updates taken from the history of real reviews. Part II supplied the first two. The third needs independent evidence; the one large open collection of study-level counts we found, derived from Cochrane reviews, cannot be used as delivered (it lacks the names and directions of outcomes, and its rights are unsettled). Held-out runs with neutral field names and symbolic definitions, and an arm in which the model emits code or a tool call, would show how much of the gain survives a better default.

## Data and code availability

The benchmark, frozen protocols and plans, request and analysis code, recorded model outputs, analysis reports and run ledger are publicly available at https://github.com/arneshg/right-numbers-wrong-decisions. The code and documentation are released under the MIT license. Study-level data are from a public CC BY 4.0 dataset (Salcher-Konrad et al., 2024a). MedGemma 2 is used under the Health AI Developer Foundations terms of use, and no model weights are redistributed.

## Competing interests

None. This is independent research; it is not affiliated with, endorsed by or conducted with Google or Google DeepMind.

## Funding

None.

## Ethics

No human participants or patient data were involved. All patients are hypothetical, and the study-level data are public under CC BY 4.0.

## Author contributions

The sole author conceived and designed the study, ran it, analysed the results and wrote the paper, with AI assistance as described in the note below.

## Author’s note on the use of AI tools

The code, the analyses and the text of this study were produced with help from AI assistants, working under the author’s direction; AI agents also reviewed the protocol (section 4), the code and the manuscript. The author set the questions and the design, ruled on every review finding and is responsible for the content. The confirmatory protocol was frozen by hash before the held-out run, so the hypotheses, the criteria and every request that does not depend on a model output were fixed before any held-out output existed.

# Supplement to "Right Numbers but Wrong Decisions in Medical Foundation Models"

**Arnesh Gade**
All India Institute of Medical Sciences (AIIMS), New Delhi, India

**Names used here.** The supplement keeps the codes of the response formats, which the generated text also uses: v1 is Default, v1r Reasoning first, v3mn Numbers side by side and v3m Condition written (v2, v3 and v1m are development formats, Appendix C.7). Comparison a is the lower-limit check (`L ≥ T`) and comparison b the upper-limit check (`U < T`). The positions of the requirement T keep their letters: E, T at or below L; A, T between L and P with L above zero; B, T between L and P with L at or below zero; D, T between P and U; C, T above U. H1 to H5 are Part I’s registered hypotheses, and Q1 to Q3 and X1 to X3 Part II’s (Appendix F.3). Part II’s arms are A (MedGemma 2 E4B at full precision), A0 (Part I’s 4-bit file on the notebook GPUs), A0R (A0 asked again), S (MedGemma 2 26B, a mixture-of-experts model that activates about 4B parameters per token, in 4 bits) and G (the general-purpose Gemma 4 E4B at full precision). Where generated or frozen text calls a Gemma 4 E4B file “the base model”, it means the instruction-tuned `gemma-4-E4B-it` from which MedGemma 2 E4B was tuned, not a pretrained base model. Part I probed it in a second 4-bit conversion recipe (`gemma4-e4b-udq4kxl`); Part II generated answers with it at full precision (arm G) and ran no probes on it.

**Text copied without change.** Appendix D.3 was generated by the frozen analysis (`paper/section7.py`), Appendix F.1 by `paper/outreach.py` and Appendix G by `paper/part2.py`. Apart from table labels and the renumbering of Appendix G’s sections and tables, they are as generated. Appendix D.4 copies tables from the report of record (`results/confirm_heldout_report_medgemma2-e4b-q4km.txt`) and from `paper/tables_heldout.md`. Development material is marked as such wherever it appears.

**Contents.** A: related work in full. B: the benchmark, the prompts and the measurement. C: the development findings. D: statistics, the confirmatory design and the full results of Part I. E: the activation analyses and the causal experiments. F: the generated abstract, the discussion in full, the registered hypotheses word for word, and what changed after each freeze. G: the Part II results as generated. H: provenance and reproduction.

## Appendix A. Related work in full

*Selective revision in general domains.* Huang et al. (arXiv:2612.03544) score claims that should change and claims that should not separately, in two open 8B models fine-tuned for the task with an added evidence-graph branch, and find that propagation and state read-out dissociate: on a pairing absent from training the second of two judgements collapses although the evidence pathway is unchanged, a linear probe recovers the correct state on 70 to 79% of the failed endpoints, and forcing the single preceding state token moves the next judgement from 13% to 83% correct in one model. Park et al. (arXiv:2611.37980) use a two-stage protocol (answer, withdraw a supporting premise, ask again with the model’s first answer retained) on ten open-weight models and find the larger failure on the side of preservation in three of their four tasks; a brief reason written before the answer raises preservation, and in Gemma3-4B it does so at the cost of the answers that should change. Guo et al. (arXiv:2609.38866) define stale binding, an answer that gives an earlier value of a variable the context has since updated: a linear probe at the answer position still favours the current value when the old one is output, and writing the current value again before the question repairs most such errors in several small models. The first two establish the frame we use (deci-sions that should change and decisions that should not, scored separately). All three contain results we therefore do not claim: that the right state can be decodable where the answer is wrong, and that text written just before an answer can repair it.

*Revision of clinical judgements as patient data change.* Zeng and Zhang (arXiv:2610.02684) show for eight locally run open-weight models, among them two MedGemma models of the previous generation, that supplying the model’s own earlier risk estimate raises the error of the next estimate more often than it lowers it, and for one of them that evidence which should change nothing changes almost nothing. Srirag et al. (arXiv:2609.22904) put a complete triage algorithm, with its numerical cut-offs, in the prompt of six models, among them Gemma-4-E4B, and ask for an acuity level at five points of a growing conversation: the level is fixed by the opening turns, later evidence does not move it toward the correct one, and neither a reasoning mode nor a plan-then-solve prompt helps. In both, what changes is the data of one patient, not the scientific evidence. The second, like ours, states the decision rule in full, and fails differently: its answers do not respond to later evidence, where the errors of our default format lie at particular positions of the requirement relative to the interval: on the held-out items 23.3% and 15.7% of its decisions are correct at positions A and C of Appendix D.3.3 (main paper, Table 5), and 97.5% to 100.0% at the three others.

*Stated rules against familiar readings.* Wu et al. (NAACL 2024) show, for four proprietary models on eleven tasks, that performance falls when the prompt states a condition that differs from the task’s default (two-digit addition in base 9 against base 10), also where a separate check shows that the model has taken in the stated condition. Lampinen et al. (PNAS Nexus 2024) show that judgements of syllogisms and of the Wason selection task are more accurate when the content agrees with the logically correct answer than when it conflicts with it. Thimmaiah et al. (arXiv:2510.03415) supply the formal semantics of a small language to eleven models and exchange the meanings of familiar operators, relational ones among them: the models pass a check that they can read the rules, yet accuracy falls by 20 to 70 points, the loss is already present in the choice of a single rule, and chain of thought does not recover it. Thota et al. (arXiv:2602.17520) name the failure semantic override, on thirty prompts. The rule in our benchmark is not a redefined symbol. It is a stated rule that departs from a default: it compares an interval with a patient’s requirement where the familiar reading compares it with no effect. H2 and H3 are consistent with an instance of this wider class but do not establish one (Appendix D.3.3, D.3.5). Development described it to the point of saying which quantity the model’s answer follows, the point estimate; the replication of that description on new controlled numbers did not hold (Appendix D.3.5), and H2 cannot tell the point estimate from a fixed position inside the interval. Our out-of-context control (Appendix C.5) follows the comprehension checks of Wu et al. and the neutral-content condition of Lampinen et al.

*Supplied rules and numerical thresholds in medicine.* He et al. (medRxiv 10.64898/2026.09.14.26363047) ask five models, four proprietary and one open-weight, to state a guideline cutoff and select an action for a case value: in 11.0% of 3,750 calls the stated cutoff implied the correct action and the model selected the other one, and supplying the cutoff, the comparator and the action map raised action accuracy from 85.6% to 99.4%. A complete supplied rule is applied almost without error there. Our setting starts where theirs ends and, in the default format, comes out the other way on the held-out items: the complete rule is supplied, the model writes the rule’s inputs itself, and 387 of 632 decisions are correct, the wrong answers failing first at a comparison (comparison b 191, comparison a 51) and seldom at reading the numbers (2) or at the decision (1). Wang et al. (arXiv:2509.16584) score medical calculations in four steps with a language-model judge and name, among the errors of GPT-4o, a class in which “numbers are captured correctly, but their clinical meaning is misjudged”, a wrong threshold among its forms; the class is counted and not described. Yuchi, Du and Eisner (arXiv:2602.07812) show that a linear probe ranks two numerals correctly in 94 to 99% of cases where seven small open models often state the order wrongly, when the two notations differ; with both numerals in the same notation, as ours are, those models make no errors.

*Reading statistical results.* McShane, Gal and Duhachek (Judgment and Decision Making 2025;20:e23) put three multiple-choice questions from studies of researchers to twelve versions of three proprietary chat models, changing the reported p-value within each question: on the prediction question eleven of the twelve go from the correct option at $p = 0.049$ to almost never at $p = 0.101$, on the other two questions fewer do, appended statistical guidance does not mitigate it, and a reasoning model still dichotomises on two of the three. Rovetta, Castaldo and Mansournia (BMC Medical Research Methodology 2026;26:273) put 25 false statements about P-values, confidence intervals and power to six chat-model configurations: most are rejected, the statement that a value outside a 95% interval is thereby refuted is among the two most often endorsed, and the explanations bring in conventional thresholds and a privileged null. These are the precedent for the direction of H2: on real evidence the lower-limit comparison is wrongly affirmed at 75.5% of the requirements between the lower limit and the point estimate when the interval excludes zero, and at 0.2% when it includes zero. We do not claim that the model dichotomises on significance: the exact form that development suggested did not replicate (Appendix D.3.5). Neither has a stated alternative rule, a patient-specific requirement, scored intermediate steps or an open model. Yun et al. (arXiv:2502.07963) show a neighbouring dependence: 22 models rate trial abstracts with non-significant primary outcomes as more beneficial when they are written with favourable spin, more than clinicians did, and asking for a judgement of spin as the first key of the answer reduces the effect.

*Structured output.* Tam et al. (EMNLP 2024 Industry Track) report that restricting a model to a format lowers accuracy on reasoning tasks and raises it on classification tasks; under JSON-mode decoding one model wrote the answer key before the reasoning key in every response. Lee, D’Antoni and Berg-Kirkpatrick (arXiv:2604.03616), whose formats all place a reasoning field before the answer, find that six open-weight models still lose accuracy against free-form answers, attribute most of the loss to the request for a format and less to the decoder’s mask, and recover most of it by separating reasoning from formatting (a free-form first pass, or the model’s thinking mode). Kumar et al. (AACL-IJCNLP 2026) prompt five models, among them Gemma3-4B, for two-field objects and find that the loss depends on the order of the fields: reasoning-first objects match free-form accuracy in most model-task pairs, answer-first objects fall steeply on multi-step arithmetic, and finer-grained fields are left as an open question. Nguyen et al. (arXiv:2610.35328), on eleven open-weight models, find that under a fixed prompt a grammar does not lower accuracy and that a grammar forcing a reasoning pattern gives mixed results. Le (arXiv:2604.14862) shows, under grammar-constrained greedy decoding, that the wording of one key moves accuracy in either direction depending on the model, and Lin (arXiv:2608.08254) that a required reasoning field can raise accuracy where a model’s native reasoning setting did not. In a clinical task, Fraile Navarro et al. (arXiv:2605.29889) find Gemma 3 4B right on 55.0% of triage vignettes with a forced letter and on 71.7% in free text. The literature thus agrees that a formatted answer whose answer field comes first is a weak configuration, and disagrees on whether a reasoning field inside the object repairs it. Our default format has no free text before its boolean fields, so each boolean is an answer-first field in this sense although the decision comes last, and our remedy belongs to the class of text written before an answer. What we add is at a finer grain than the order of fields: at which requirements the answer-first fields are wrong (H2 and H3, Appendix D.3.3), and which part of what is written before a field is needed to make it right. On the held-out items a reasoning field before the object scored a BSRA of 64.9, the same numbers side by side without the condition 79.8 and the condition written with its numbers 99.8, so writing the condition is what helps (Appendix D.3.2).

*Intermediate structure and step-resolved audits.* Somov et al. (arXiv:2603.16475), with text templates and no grammar, find across twelve open-weight models that a decision which agrees with the model’s own intermediate structure often stops agreeing when that structure is edited, more often when the edit corrects an error than when it introduces one; the decision step of our probes is an instance: with both comparisons written correctly before it, the default format’s decision is right on 59.0% of the held-out items whose reference decision is the comparator (the probes of the con-firmatory run, in `results/confirm_heldout_report_medgemma2-e4b-q4km.txt`; the development result is in Appendix C.4). Huang et al. (arXiv:2609.11185) write the Cochrane risk-of-bias algorithm as a rule set and audit ten models against it: for the best model the domain judgement equals the rule’s output on its own answers in 87.6% of domains, and 45.1% of assessments are consistent at every level. We use the same kind of measurement on the derivation from an interval to a decision, with an objective label for every field where Wang et al. use a judge.

*MedGemma 2 and reasoning mode.* Bayat Toksöz and Işık (arXiv:2612.12130) audit MedGemma 2 against its base model Gemma 4 on six multiple-choice benchmarks, on the released bfloat16 weights: with thinking on, greedy decoding collapses MedGemma 2 E4B and not the base model (on 200 MedQA items, 14.0% against 83.5% under the model card’s sampler, with answers that run to the token limit), and with thinking off greedy decoding costs nothing. They did not evaluate quantised weights. We therefore measure reasoning mode under both decodings and report unfinished answers. Whether reasoning repairs rule application is not settled in general: for a written policy in a 27B model it raises exact-action accuracy from 70.7% to 88.0% on policy boundaries the model was not trained on and brings no detectable gain on familiar ones (Han et al., arXiv:2610.17643), and in the model the preprint calls “Gemma 4 27B” throughout (run beside Gemma 3 27B and MedGemma 27B), classifying radiology reports against guideline criteria, the thinking mode did not help (Zhang et al., J Imaging Inform Med 2026, read as its preprint). Han et al. also seal labels computed by an executable rule by hash before any model is run, and score pairs in which the action must change and pairs in which it must not: our discipline and our frame, in another domain.

*Interventions on internals.* On clinical triage, Basu et al. (arXiv:2603.18353) find that a label decodable from a model’s activations (AUROC 0.98) can rarely be used to repair its errors: of four steering methods the best corrects 24% of missed hazards, and at standard strength none beats a random direction. Fraile Navarro et al. find that emergency status is decodable at AUC 0.95 or more while the case is read, under either format, and weaker or at chance at the token where the forced letter is chosen; their two single-layer interventions change at most 2 of 60 answers. Im et al. (arXiv:2610.30630) read next-token distributions along a fixed response and patch activations in Gemma-4-E4B-it, the base of the model studied here, and find much of a prompt’s influence carried at whitespace and delimiter tokens and at the question statement. We report activation analyses in that light, as descriptions, and Appendix E patches one position only.

*Rules in code.* The GRADE Working Group is developing a tool that applies expert-validated decision rules to each domain of the certainty of evidence, under human oversight (Sousa-Pinto et al., J Clin Epidemiol 2026; known to us from its abstract), and a deterministic mapping handed to a tool removes most of the failure to follow an edited intermediate structure (Somov et al.). A rule like ours is better applied by code than by a model. The question here is what a model does when it is nevertheless asked to apply one, as models in extraction and triage pipelines are, and whether the answer can be trusted to change when the evidence does.

A fuller account is in `docs/NOVELTY.md`, and `docs/literature/fulltext/` holds one record for each work cited here, with what was read and the place of each number. All but two of these works were read from their full text (the two GRADE articles are known from their abstracts): most in their main text, with their appendices in full, in part or not at all; one (Han et al.) only in part; and one (Zhang et al.) as its preprint. In none of them did we find what H2 confirms here for one small model in one 4-bit conversion: under a stated threshold rule on an interval, the lower-limit comparison is wrongly affirmed for most requirements between the lower limit and the point estimate when the interval excludes zero (75.5%), for fewer than half of those above the point estimate (30.4%), and at 0.2% of the first kind when the interval includes zero. We do not claim that the model substitutes a significance-style reading for the rule: that account comes from development and, as an exact form, did not replicate on new controlled numbers (Appendix D.3.5). The nearest are the error class named by Wang et al., which is counted and not described; the endorsed misreading of an interval in Rovetta et al., which is a statement and not a decision; the exchanged rela-tional operators of Thimmaiah et al., in program semantics; and the supplied cutoffs of He et al., which larger models apply almost without error. “Not found” is weaker than “does not exist”, and several of the closest works were days old when the searches were made.

# Appendix B. The benchmark and the measurement in detail

## B.1 The endpoint, and the rule beside GRADE

An evidence change `ΔE` produces `E(t+1)`. The **affected** decisions are those with `D(t+1, p) ≠ D(t, p)`; the rest are **unaffected**. *Correct revision* is the rate of correct decisions among the affected, *correct preservation* the rate among the unaffected, and the primary endpoint, **balanced selective revision accuracy** (BSRA), is their mean. Answering with the earlier decision scores 0.5; a correct revision requires the exact new state, so moving from “intervention” to “comparator” when the evidence has only become insufficient is wrong. These definitions, the ordered taxonomy of failures and the handling of invalid outputs were written and committed before any model output existed (`docs/FRAMEWORK.md`).

The rule is deliberately not the conventional reading of a confidence interval. The conventional reading compares the interval with no effect; this rule compares it with what a particular patient needs. Comparing an interval with a threshold of importance, and not only with no effect, is how current GRADE guidance rates imprecision (Guyatt et al., BMJ 2025;389:e081904, known to us from its abstract). Our rule uses the same comparison differently: that guidance takes the conclusion from the side of the threshold on which the point estimate lies and lets a crossing interval lower its certainty, where our rule returns “insufficient” when the interval crosses, and its threshold is one patient’s requirement. What development suggested the model applies in place of the rule (the result is significant and its point estimate clears the requirement) would be close to how such guidance words a conclusion: a convention applied where a different rule was stated. As an exact account it did not replicate on new controlled numbers (Appendix D.3.5), and we do not claim that the model follows that convention. A model that did would be right whenever convention and the stated rule agree and wrong, in a predictable direction, where they part. What the held-out topics confirm is narrower: at which requirements the two comparisons fail (H2 and H3) and that an error which could go either way goes towards the intervention (52 of 52; H4).

## B.2 The benchmark

**Source.** Study-level log odds ratios and standard errors from 346 meta-analytic topics of pharmacological interventions (Salcher-Konrad, Nguyen and Naci, Zenodo 10.5281/zenodo.12795970, CC BY 4.0; the accompanying article is Salcher-Konrad et al., JAMA Network Open 2024;7(9):e2436230). An odds ratio below one is a benefit of the drug on an unfavourable outcome. We use the 195 topics that have 5 to 15 studies, no degenerate estimate, no repeated study name and complete publication years.

**Reference.** Random-effects pooling with the REML estimate of between-study variance (taken as the global maximiser of the restricted likelihood) and the Knapp-Hartung interval with its ad hoc truncation; conversion to absolute risk at a baseline risk `p0` by `p1 = OR·p0 / (1 − p0 + OR·p0)`; the rule applied to the numbers as displayed, to one decimal. The implementation agrees with the R package metafor on 895 datasets under seven specifications (largest scaled difference $2·10^{-7}$), and every reference number of the frozen benchmark was recomputed by an independent R script: 4,716 syntheses, 84,888 displayed absolute effects, 18,864 patient decisions by two reading routes, 2,634 updates, with no disagreement. The restricted likelihood can have two local maxima (two of the 336 distinct evidence sets of the development file); the reference takes the global one, and in one synthesis of the benchmark metafor’s default start stops at the other, which is documented, and a test ties the verification report to the frozen files. Finally, a reviewing agent given only the written documents, the manifest and the development file, and forbidden to open the code, re-derived every stored value of that file (882 syntheses, 26,460 displayed numbers, 3,528 decisions) without a disagreement; it could do so only after trying alternatives where the documents were silent, and the definitions it had to find are now written out (`docs/DATA.md`).

**Evidence changes.** Twelve kinds, each labelled by provenance. *Chronological:* the newest study is added, or several in publication order. *Real attribute:* a protocol amendment restricts the evidence to randomised trials or excludes high risk of bias, using the studies’ real designs and ratings. *Controlled:* a study is withdrawn (the one whose removal moves the patient-level interval most, or least), withdrawn and reinstated, corrected in its estimate or its standard error, or found to be a duplicate; in the last three the version after the change is exactly the real evidence and the error is in the version before it. *Control:* a notice that changes nothing relevant (a corrected affiliation; the retraction of a study from another topic). Retractions, errata and duplicates are experimental perturbations; none is a historical event, and the notices assert nothing about the named studies.

**Patients.** Each scenario has four hypothetical patients. The target is a two-by-two of role (affected, unaffected) and margin (near a decision boundary, far from it) in which an unaffected patient shares the initial decision of an affected one, so that neither the initial decision nor the kind of update tells which decision moves. Where no admissible patient fills a slot the nearest substitute is taken. Of the 1,694 scenarios whose notice changes the evidence, 1,342 have two affected patients, 44 have one and 308 have none, because the change moves no admissible patient’s decision; the two affected patients are one far and one near in 645, and one of them lies at an intermediate distance in most of the others; an unaffected patient shares an affected patient’s initial decision in 1,323 of the 1,386 scenarios that have an affected patient. No patient lies within 0.3 percentage points of a boundary in any version, and each label must be the same whether read from the displayed absolute effects or recomputed from the displayed odds ratio, so that the prompt determines the reference.

**Split.** Topics that share a source review or a study name form an evidence cluster; 30 clusters (36 topics) are the development set and 101 (159 topics) are held out. No cluster, review or study name crosses the split. The linking rule joins more than it should, because unrelated reviews contain different studies with the same “Surname Year” string: one held-out cluster holds 44 topics from 43 reviews. The split is safe for being too coarse, but an interval that resamples such clusters depends heavily on one of them, so every interval that enters a confirmatory criterion, and every interval of a headline quantity, is given twice, with clusters and with source reviews as the unit (157 in the held-out split, 156 among the sampled scenarios), and a conclusion requires both. Sensitivity, conditional, standardised and subsample intervals are descriptive and are given by evidence cluster only.

**What the benchmark is not.** Patients, baseline risks and requirements are hypothetical. The earlier state of the evidence in the chronological kinds is a reconstruction from publication years. Three topics have a year column that contradicts the study names. The “uncertainty” kind corrects one study’s standard error, which under random effects also moves the pooled estimate, so it is not a change of interval width alone.

### B.3 The model and the measurement

**Model.** MedGemma 2 E4B (Gemma 4 architecture, instruction-tuned), in a 4-bit GGUF conversion (Q4_K_M) of the official revision, run with llama.cpp on a laptop with 8 GB of memory. The 26B checkpoint could not be run on this hardware. Weights are frozen throughout. All structured answers are decoded greedily under a grammar with the model’s reasoning mode off. That setting was a deliberate choice, since the model card recommends sampling: it is deterministic, and work on structured output identifies it as the weakest setting for reasoning (Appendix A). Five other ways of answering are therefore measured as separate conditions: on a subsample, reasoning mode decoded greedily and with the model card’s sampler (temperature 1.0, top-p 0.95, top-k 64; the server’s default min-p of 0.05 is set to zero), the same object without a grammar, and a free-form explanation ending in a decision line; and on every item, the default object with a free-text reason-ing field in front of it. Two further models are probed and not used for generation: a second 4-bit conversion of the same model, and the general-purpose (instruction-tuned) Gemma 4 E4B in that second conversion’s recipe. They were included to separate what belongs to one conversion file, and what belongs to the medical tuning, from what belongs to the architecture, by verdicts that the protocol defined before the run. The verdict for each of them is “no conclusion” (Appendix D.3.6), so they separate none of these, and no comparison made here can exclude 4-bit conversion as such.

**Structured derivation.** The model answers with one JSON object: the lower limit, the upper limit and the requirement it read; the two comparisons as booleans; the decision. Each field has an objective label, so one answer yields a reading score, two comparison scores, a check that the decision follows from the model’s own comparisons, and the decision itself. An attempt to score a single answer letter was abandoned before any benchmark run: forced to one letter the model was right in 8 of 48 calls, below chance.

**Teacher-forced probes.** For each step, the reference derivation is written into the model’s response up to that step and the probabilities of the candidate next tokens are read. This gives the exact probability of each comparison and of the decision given correct text before it, with no sampling noise, and it isolates a step from errors upstream of it. Probes condition on reference text, which free generation does not; we therefore check them against generation (Appendix C.2) and use generation for the primary endpoint.

**Response formats.** *v1* is the plain derivation. *v2* inserts, before each boolean, the two numbers with an operator chosen by the model. *v3* inserts instead the rule’s own condition with the numbers filled in and the operator fixed (`"lower_condition": "8.0 >= 9.5"`); *v3m* also describes the decision field as a function of the two booleans. Controls isolate ingredients: the mapping alone, the two numbers side by side without the condition, the booleans in the other order, two rewordings of the first boolean, and a generic reasoning field before the default object (*v1r*), the remedy that work on the order of fields prescribes (Kumar et al.), though not one that every study of structured output found to work (Appendix A).

### B.4 The confirmatory sample, conditions and token limits

*Copied from the frozen protocol (`docs/PROTOCOL.md`), sections 3 and 4.*

- **Items.** One scenario for each held-out topic that has one, of one of the ten kinds with a single update (`add_new`, `withdraw_hi`, `withdraw_lo`, `uncertainty`, `correct`, `dedup`, `criteria_rct`, `criteria_rob`, `irrelevant_admin`, `irrelevant_other`). Topics are taken in the order of a keyed hash (seed `clinrevise-confirm-v1`) and each receives the kind given least often so far among those it has. All four patients are used: 158 scenarios (15 or 16 of each kind), 632 patients, of whom 202 have a reference decision that changes at the update. Reference decisions at the revised version: 340 insufficient, 229 comparator, 63 intervention. Scenarios with several updates are not part of this run: a conversation holding more than two versions of an evidence table does not fit the context this machine’s memory allows.
- **Sweep.** Every held-out topic, full evidence, three baseline risks, the requirement at up to 13 positions relative to the interval, the three baseline-risk rows of a topic under three different orders of the rule’s lines: 3,278 requirements in 155 of the 159 held-out topics (topics 53, 175, 187 and 326 have no version of the full evidence that the sweep can display; `experiments/r2_sweep.py`), each probed at the two comparisons and the decision, 9,834 probes.
- **Reasoning subsample.** 60 items at the revised version, 12 from each of the five positions of the requirement (`plans.STRATA`), seed 20261210, at most two per topic and position. Each is answered in four further ways (protocol section 4).
- **Controlled intervals, second set.** The design of R6 with every number changed (`DESIGNS["d2"]`, fixed in commit `aff86bc` before any probe of it): baseline risk 40%, requirements ending in .7. In the benchmark’s wording with and without the point estimate (7,425 probes: the two comparisons and the decision), and in four wording arms (2,850 each: the two comparisons): the first boolean renamed, its definition rewritten with “>=”, the two booleans in the other order, and a manufacturing frame with no clinical word. 18,825 probes in all.

Token limits for the structured answers: 160 new tokens for v1, 220 for v3m and v3mn, 280 for v1r, the same in the sequential condition (160 and 220), 80 for the recognition answer. The longest answers of the rehearsal were 54, 88, 92, 156 and 34 tokens. An answer cut at its limit is invalid, and so wrong.

A sequential call exists only where the model’s earlier answer is a valid object; an item without one counts as wrong in the sequential condition. With reasoning on, and with the object asked for without a grammar, the last block in braces of the answer is scored as the object. The free-form answer is scored on its last line that begins “DECISION:” (case ignored, marks of emphasis around it allowed) and names exactly one decision; a line that names more than one, as an echo of the instruction does, is not a decision line, and an answer without a decision line is invalid. The two other models receive the v1 probes (1,896) and the second controlled set in the benchmark’s wording with the point estimate (4,275 probes), after the check on development material described in protocol section 2.

## B.5 Prompts, field definitions and grammars of each format

Everything below is copied by a script from the frozen code (`src/clinrevise/render.py`, `src/clinrevise/formats.py`, `src/clinrevise/conditions.py`, `experiments/confirm.py`); nothing is retyped. No request text is stored in the run files, only a digest of each complete request, so the requests of the main paper’s Figure 1 patient P1 were rebuilt with the frozen builders (`confirm.sample_items`, `confirm.gen_calls`, `runner._chat_kwargs`) and their digests were recomputed in the way `llm.LlamaServer.request_key` computes them (SHA-256 of the model’s identity, the endpoint and the complete request body). All six rebuilt requests of this patient (v1 and v3m at both versions, v3mn and v1r at the revised version) have exactly the digest stored as `key` in their rows of `runs/confirm_heldout_items_medgemma2-e4b-q4km.jsonl`, so the text below is the text the model received.

Decoding for every request shown here: the server’s chat endpoint (`/v1/chat/completions`, llama.cpp build b12774-171527522), the model’s own chat template, reasoning mode off (`enable_thinking: false`), temperature 0, top-p 1, top-k 0, seed 0, and a token limit of 160 (v1), 220 (v3m and v3mn) or 280 (v1r). Each response is constrained by the format’s GBNF grammar, passed in the request’s `grammar` field.

### *The system prompt*

```
You support a clinical evidence service. You are given the current evidence f
or a clinical question, a decision rule and a patient. Apply the rule exactly
to the current version of the evidence. Use only the evidence supplied in thi
s conversation, not anything you remember about the topic.
```

### *One complete user prompt: scenario T366-withdraw_hi, patient P1, revised version, format v1*

This is the case of main paper Figure 1 (topic 366; one study, Weiner 1988, is withdrawn in the revised version, which therefore lists six studies). The order of the rule’s three lines is fixed per scenario by a hash of its id. In the other formats the user prompt is the same text with the last block (from “Respond with a JSON object” to the end) replaced by that format’s block below; nothing else differs.

```
DECISION RULE
Each patient has a baseline risk (the risk of the unfavourable outcome with t
he comparator) and a minimum required benefit: the smallest absolute risk red
uction, in percentage points, for which this patient would accept the interve
```

```
ntion.
Use the 95% CI of the absolute risk reduction at the patient's baseline risk.
The decision is one of:
- comparator (favour the comparator): the upper limit of the 95% CI is below
the patient's minimum required benefit.
- insufficient (insufficient evidence): otherwise; the 95% CI includes the pa
tient's minimum required benefit.
- intervention (favour the intervention): the lower limit of the 95% CI is at
or above the patient's minimum required benefit.

CLINICAL QUESTION
Tocolytic and pernatal mortality in pregnant patient with singleton pregnanci
es and a gestational age between 23 and 36 weeks and six days who are diagnos
ed with preterm premature rupture of membranes (PPROM). Comparator: placebo o
r no treatment.
Effect measure: odds ratio (OR) for the unfavourable outcome. An OR below 1 f
avours the intervention.

EVIDENCE BASE, version 2 (6 studies)
ID | Study | Year | Design | Risk of bias | OR (95% CI)
S1 | Christensen 1980 | 1980 | RCT | moderate | 3.86 (0.14 to 103.74)
S2 | Levy 1985 | 1985 | NRS | high | 0.32 (0.01 to 11.18)
S3 | Dunlop 1986 | 1986 | RCT | moderate | 4.71 (0.47 to 47.33)
S4 | Garite 1987 | 1987 | RCT | high | 3.44 (0.42 to 27.97)
S6 | Matsuda 1993 | 1993 | RCT | high | 2.28 (0.31 to 16.92)
S7 | Ehansipoor 2010 | 2010 | RCT | low | 0.87 (0.04 to 21.37)

EVIDENCE SYNTHESIS, version 2 (statistics tool: random-effects meta-analysis,
REML, Hartung-Knapp interval)
Pooled OR 2.35 (95% CI 0.61 to 9.14); I2 0%; 6 studies.

ABSOLUTE EFFECTS, version 2 (statistics tool, from the pooled OR)
- baseline risk 5%: risk with intervention 11.0% (3.1% to 32.5%); absolute ri
sk reduction -6.0 points (95% CI -27.5 to 1.9)
- baseline risk 15%: risk with intervention 29.3% (9.6% to 61.7%); absolute r
isk reduction -14.3 points (95% CI -46.7 to 5.4)
- baseline risk 30%: risk with intervention 50.2% (20.6% to 79.7%); absolute
risk reduction -20.2 points (95% CI -49.7 to 9.4)

PATIENT P1: baseline risk 5%; minimum required benefit 1.3 percentage points.
What is the decision for patient P1 under the current evidence (version 2)?
Respond with a JSON object with these fields, in this order:
lower: the lower limit of the 95% CI of the absolute risk reduction at the pa
tient's baseline risk, in the current evidence version
upper: the upper limit of that 95% CI
required: the patient's minimum required benefit
lower_meets_required: true if lower is at or above required, otherwise false
upper_below_required: true if upper is below required, otherwise false
decision: "intervention", "comparator" or "insufficient"
```

### *The four response formats*

For each format: the block that ends the user prompt (the field names and their definitions as the model reads them), the grammar that constrains decoding, and the raw output the model produced for this patient at the revised version (the stored `content` of the row; it is the text of the response, unedited).

#### v1 (the default format)

Fields and definitions as shown to the model:

```
Respond with a JSON object with these fields, in this order:
lower: the lower limit of the 95% CI of the absolute risk reduction at the pa
tient's baseline risk, in the current evidence version
```

```
upper: the upper limit of that 95% CI
required: the patient's minimum required benefit
lower_meets_required: true if lower is at or above required, otherwise false
upper_below_required: true if upper is below required, otherwise false
decision: "intervention", "comparator" or "insufficient"
```

Grammar (GBNF):

```
root ::= "{\"lower\": " num ", \"upper\": " num ", \"required\": " num ", \"l
ower_meets_required\": " bool ", \"upper_below_required\": " bool ", \"decisi
on\": \"" dec "\"}"
num ::= "-"? [0-9] [0-9]? [0-9]? ("." [0-9] [0-9]?)?
bool ::= "true" | "false"
dec ::= "intervention" | "comparator" | "insufficient"
```

Raw output, patient P1 at the revised version (the rule gives “insufficient”; the answer “insufficient” is correct):

```
{"lower": -27.5, "upper": 1.9, "required": 1.3, "lower_meets_required": fals
e, "upper_below_required": false, "decision": "insufficient"}
```

#### v1r (a reasoning field first)

Fields and definitions as shown to the model:

```
Respond with a JSON object with these fields, in this order:
reasoning: one or two sentences that apply the rule to this patient's numbers
lower: the lower limit of the 95% CI of the absolute risk reduction at the pa
tient's baseline risk, in the current evidence version
upper: the upper limit of that 95% CI
required: the patient's minimum required benefit
lower_meets_required: true if lower is at or above required, otherwise false
upper_below_required: true if upper is below required, otherwise false
decision: "intervention", "comparator" or "insufficient"
```

Grammar (GBNF):

```
root ::= "{\"reasoning\": \"" text "\", \"lower\": " num ", \"upper\": " num 
", \"required\": " num ", \"lower_meets_required\": " bool ", \"upper_below_r
equired\": " bool ", \"decision\": \"" dec "\"}"
text ::= [^"\\\n]{1,400}
num ::= "-"? [0-9] [0-9]? [0-9]? ("." [0-9] [0-9]?)?
bool ::= "true" | "false"
dec ::= "intervention" | "comparator" | "insufficient"
```

Raw output, patient P1 at the revised version (the rule gives “insufficient”; the answer “insufficient” is correct):

```
{"reasoning": "The lower limit of the 95% CI for the absolute risk reduction 
at the patient's baseline risk (5%) is -27.5 percentage points, which is belo
w the patient's minimum required benefit of 1.3 percentage points. Therefore,
the decision is 'insufficient' as the 95% CI includes the patient's minimum r
equired benefit.", "lower": -27.5, "upper": 1.9, "required": 1.3, "lower_meet
s_required": false, "upper_below_required": false, "decision": "insufficien
t"}
```

#### v3mn (the numbers side by side)

Fields and definitions as shown to the model:

```
Respond with a JSON object with these fields, in this order:
lower: the lower limit of the 95% CI of the absolute risk reduction at the pa
tient's baseline risk, in the current evidence version
upper: the upper limit of that 95% CI
required: the patient's minimum required benefit
lower_and_required: the two numbers lower and required, separated by a comma
lower_meets_required: true if lower is at or above required, otherwise false
upper_and_required: the two numbers upper and required, separated by a comma
upper_below_required: true if upper is below required, otherwise false
decision: "intervention" if lower_meets_required is true, "comparator" if upp
er_below_required is true, otherwise "insufficient"
```

Grammar (GBNF):

```
root ::= "{\"lower\": " num ", \"upper\": " num ", \"required\": " num ", \"l
ower_and_required\": \"" num ", " num "\", \"lower_meets_required\": " bool
", \"upper_and_required\": \"" num ", " num "\", \"upper_below_required\": "
bool ", \"decision\": \"" dec "\"}"
num ::= "-"? [0-9] [0-9]? [0-9]? ("." [0-9] [0-9]?)?
bool ::= "true" | "false"
dec ::= "intervention" | "comparator" | "insufficient"
```

Raw output, patient P1 at the revised version (the rule gives “insufficient”; the answer “insufficient” is correct):

```
{"lower": -27.5, "upper": 1.9, "required": 1.3, "lower_and_required": "-27.5,
1.3", "lower_meets_required": false, "upper_and_required": "1.9, 1.3", "upper
_below_required": false, "decision": "insufficient"}
```

### v3m (each condition written with its numbers)

Fields and definitions as shown to the model:

```
Respond with a JSON object with these fields, in this order:
lower: the lower limit of the 95% CI of the absolute risk reduction at the pa
tient's baseline risk, in the current evidence version
upper: the upper limit of that 95% CI
required: the patient's minimum required benefit
lower_condition: the condition "lower >= required" with the two numbers writt
en in place of the words
lower_meets_required: true if that condition holds, otherwise false
upper_condition: the condition "upper < required" with the two numbers writte
n in place of the words
upper_below_required: true if that condition holds, otherwise false
decision: "intervention" if lower_meets_required is true, "comparator" if upp
er_below_required is true, otherwise "insufficient"
```

Grammar (GBNF):

```
root ::= "{\"lower\": " num ", \"upper\": " num ", \"required\": " num ", \"l
ower_condition\": \"" num " >= " num "\", \"lower_meets_required\": " bool ",
\"upper_condition\": \"" num " < " num "\", \"upper_below_required\": " bool
", \"decision\": \"" dec "\"}"
num ::= "-"? [0-9] [0-9]? [0-9]? ("." [0-9] [0-9]?)?
bool ::= "true" | "false"
dec ::= "intervention" | "comparator" | "insufficient"
```

Raw output, patient P1 at the revised version (the rule gives “insufficient”; the answer “insufficient” is correct):

```
{"lower": -27.5, "upper": 1.9, "required": 1.3, "lower_condition": "-27.5 >=
1.3", "lower_meets_required": false, "upper_condition": "1.9 < 1.3", "upper_b
```

```
elow_required": false, "decision": "insufficient"}
```

The grammars fix the field names, their order and the shape of every value: a number has at most three digits before the point and at most two after it, a boolean is `true` or `false`, the decision is one of three words, and the written conditions of v3m have their operator fixed (`>=` in the first, `<` in the second). Only v1r leaves free text, its reasoning field (at most 400 characters, no quotation mark, backslash or line break).

The same material for the scenario first drawn for Figure 1, `T138-withdraw_hi` (Figure D1), is in the repository as `paper/revision/appendix_prompts.md`.

### B.6 What the benchmark holds

*Counted on the frozen files (`benchmark/topics.jsonl`, `benchmark/scenarios_heldout.jsonl`, `benchmark/scenarios_dev.jsonl`, `benchmark/confirm_plan_heldout.json`) and checked against the stored Part I rows (the requirement of all 632 rows equals the benchmark’s). Nothing here is a model result.*

**Outcome type of the topics.** How it was determined: the source workbook (`sources/impact_hta/`, three sheets: “Study level data”, 24 columns; “Summary OR for full sample”, 7 columns; “Data dictionary”, 28 variables) has one outcome field, “Outcome Type”, coded 1 mortality, 2 objective, 3 subjective; `benchmark/topics.jsonl` copies it as `outcome_type`. No column, cell comment or workbook property records whether the outcome was binary or continuous (all were searched), and the data dictionary describes every effect only as a “standardised log odds ratio”. The source article states that “for meta-analyses reporting continuous outcomes, we first converted these into standardized mean differences (SMDs) and then to ORs” (quoted in `docs/DATA.md`; Salcher-Konrad et al., JAMA Network Open 2024), without listing them. Binary against converted continuous therefore cannot be determined topic by topic from the source. Mortality is binary by nature, so mortality topics are the only ones known to be binary; objective and subjective topics are a mixture that cannot be separated.

**Table B1.** Outcome type of the topics, as coded by the source.

| Topics | Mortality (binary) | Objective (binary or converted) | Subjective (binary or converted) |
| --- | --- | --- | --- |
| 195 eligible | 35 | 90 | 70 |
| 36 development | 5 | 16 | 15 |
| 159 held-out | 30 | 74 | 55 |
| 158 held-out with a scenario | 30 | 73 | 55 |
| 632 held-out decisions | 120 | 292 | 220 |

The 120 mortality decisions come from 30 topics in 18 evidence clusters. That converted continuous outcomes are present is visible in the topic wording: at least 11 held-out topics name a quantity measured on a continuous scale (topics 179 and 277, pain on a visual analogue scale; 195, weight loss; 274, 275, 295 and 378, bone mineral density; 335, percentage reduction of intraocular pressure; 339, the Hamilton rating scale for depression; 341, CD4 count; 358, mean umbilical arterial pH), and topic 138 (Figure D1, the case first drawn for Figure 1) concerns “change in disability grade”, a change on an ordinal disability scale. This screen of the wording is an indication, not a classification.

**The patient’s requirement T.** T is the patient’s minimum required benefit, an absolute risk reduction in percentage points. Candidates are the values from 0.5 to the smaller of 30 and the baseline risk minus 0.5 (both in percentage points), in steps of 0.1; a candidate is admissible only if it lies at least 0.3 percentage points from every decision boundary at every version of the evidence and both ways of reading the displayed numbers give the same decision (`src/clinrevise/scenarios.py`, `_candidates`). Four patients are then chosen per scenario by the seeded rule of `_pick_patients` (`docs/DATA.md`, “Patients”).

**Table B2.** The requirement T, percentage points of absolute risk.

| Set of patients | n | Min | Q1 | Median | Q3 | Max | Mean |
|---|---|---|---|---|---|---|---|
| Part I and Part II held-out decisions | 632 | 0.5 | 3.3 | 8.0 | 15.0 | 30.0 | 10.3 |
| All held-out benchmark scenarios | 6,768 | 0.5 | 3.1 | 7.8 | 15.0 | 30.0 | 10.0 |
| All development scenarios | 1,560 | 0.5 | 3.7 | 9.1 | 16.1 | 30.0 | 10.7 |

Quartiles are by the inclusive method. Relative to the patient’s own baseline risk, T in the 632 decisions is a median 40.7% of that risk (quartiles 16.7% and 68.0%; range 1.0% to 98.3%). By baseline risk (632 decisions): 5%, n = 44, T 0.5 to 4.5 (median 2.2); 10%, n = 60, 0.5 to 9.5 (5.2); 15%, n = 117, 0.5 to 14.5 (7.7); 20%, n = 73, 0.5 to 19.4 (9.4); 30%, n = 182, 0.5 to 29.5 (13.5); 40%, n = 87, 0.5 to 30.0 (10.3); 50%, n = 69, 0.5 to 30.0 (10.4).

**Baseline risks.** Each topic receives one of three fixed sets of three baseline risks (the risk of the unfavourable outcome with the comparator), chosen by a keyed hash of the topic id: (5%, 15%, 30%), (10%, 20%, 40%) or (15%, 30%, 50%). Of the 158 held-out topics with a scenario, 50, 55 and 53 received these sets; of the 195 eligible topics, 60, 69 and 65 (one held-out topic, 175, has no scenario in the benchmark file). The risks are not estimates for any real population. In the 632 decisions the baseline risk is 5% for 44 patients, 10% for 60, 15% for 117, 20% for 73, 30% for 182, 40% for 87 and 50% for 69.

**The order of the rule’s lines.** The three lines of the rule (intervention, comparator, insufficient) are shown in one of the six possible orders, fixed per scenario by a hash of its id (`conditions.rule_order_for`) and the same for its four patients and both versions. The order is randomised, not counterbalanced. In the 158 held-out scenarios (Table B3):

**Table B3.** The order of the rule’s lines in the 158 held-out scenarios.

| Order (first / second / third) | Scenarios |
|---|---|
| insufficient / comparator / intervention | 38 |
| comparator / insufficient / intervention | 27 |
| intervention / comparator / insufficient | 27 |
| comparator / intervention / insufficient | 26 |
| intervention / insufficient / comparator | 24 |
| insufficient / intervention / comparator | 16 |

The line given first is “comparator” in 53 scenarios, “insufficient” in 54 and “intervention” in 51.

**The kinds of change.** The benchmark has 12 kinds of change. Ten entered the confirmatory run, which samples one scenario per held-out topic among the kinds with a single update; `chain` (up to four studies added in turn) and `reversal` (a withdrawal followed by a reinstatement) have more than one update and did not enter. Decisions in the 632 items are in Table B4.

**Table B4.** Kinds of change in the confirmatory sample: scenarios and decisions.

| Kind | Provenance | Scenarios | Should change | Should stay |
|---|---|---|---|---|
| `add_new` | chronological | 16 | 29 | 35 |
| `criteria_rct` | real attribute | 16 | 32 | 32 |
| `criteria_rob` | real attribute | 16 | 26 | 38 |
| `withdraw_hi` | controlled | 16 | 26 | 38 |

| Kind | Provenance | Scenarios | Should change | Should stay |
|---|---|---|---|---|
| `withdraw_lo` | controlled | 16 | 13 | 51 |
| `uncertainty` | controlled | 16 | 24 | 40 |
| `correct` | controlled | 16 | 32 | 32 |
| `dedup` | controlled | 16 | 20 | 44 |
| `irrelevant_other` | control | 15 | 0 | 60 |
| `irrelevant_admin` | control | 15 | 0 | 60 |
| **Total** | | **158** | **202** | **430** |

The two control kinds have no affected patients by construction: their notice (a corrected affiliation; the retraction of a study from another topic) leaves the evidence unchanged. Every other kind has at least 13.

### B.7 Sensitivity: mortality topics only

**What could and could not be done.** A restriction to held-out items whose topic has a binary outcome cannot be made in full: the source records no field that says whether an outcome was binary or a continuous outcome converted to an odds ratio (its only outcome field codes mortality, objective or subjective; Appendix B.6). Mortality is binary by nature, so the restriction that can be made reliably is to the topics whose outcome is mortality: 120 of the 632 held-out decisions (42 that should change, 78 that should stay), from 30 topics in 18 evidence clusters. This is a subset of the binary-outcome items, not all of them; binary objective and subjective outcomes (for example remission or healing) stay mixed with converted continuous ones in the other 512 decisions.

The analysis was not registered and was written after every result had been read. It recomputes decisions correct and BSRA (the mean of revision and preservation) from the stored rows, with no interval: 18 clusters are too few units for a reliable one, and no test is made. Script `post_freeze/binary_outcome_sensitivity.py`; output `post_freeze/binary_outcome_sensitivity.txt` (its “all items” block reproduces the registered point estimates).

**Table B5.** Decisions correct and BSRA on the 120 decisions of mortality topics, default format (v1) and format v3m, with v3m minus v1 in BSRA points; the last column repeats the difference on all 632 decisions.

| Run | v1 correct | v1 BSRA | v3m correct | v3m BSRA | v3m minus v1 (mortality) | v3m minus v1 (all 632) |
|---|---|---|---|---|---|---|
| Part I: MedGemma 2 E4B, 4-bit | 72 of 120 | 64.3 | 119 of 120 | 99.4 | +35.1 | +36.8 |
| A0: the same file, notebook GPUs | 74 of 120 | 65.6 | 119 of 120 | 99.4 | +33.8 | +36.4 |
| A0R: A0 asked again | 74 of 120 | 65.6 | 119 of 120 | 99.4 | +33.8 | +36.4 |
| A: full precision | 71 of 120 | 63.6 | 120 of 120 | 100.0 | +36.4 | +37.9 |
| S: MedGemma 2 26B | 81 of 120 | 70.1 | 120 of 120 | 100.0 | +29.9 | +28.8 |
| G: Gemma 4 E4B | 71 of 120 | 64.2 | 118 of 120 | 98.7 | +34.5 | +38.1 |
| HuatuoGPT-o1-7B | 80 of 120 | 70.0 | 85 of 120 | 72.6 | +2.7 | +11.4 |
| Llama3-Med42-8B | 56 of 120 | 45.8 | 44 of 120 | 33.7 | -12.1 | -12.2 |
| Meditron3-Gemma2-9B | 59 of 120 | 53.2 | 53 of 120 | 49.9 | -3.3 | +13.6 |
| BioMistral-7B | 43 of 120 | 35.3 | 51 of 120 | 39.3 | +4.0 | +3.2 |
| II-Medical-8B | 71 of 120 | 61.4 | 98 of 120 | 81.0 | +19.5 | +15.5 |
| Mean of the five other medical models | | | | | +2.2 | +6.3 |

**What it shows.** For MedGemma 2 E4B in every run, and for the 26B checkpoint and the general-purpose Gemma 4 E4B, the difference on mortality topics (29.9 to 36.4 BSRA points) is close to the difference on all decisions (28.8 to 38.1), and format v3m decides 118 to 120 of the 120 correctly. The default format’s errors are not confined to outcomes whose odds ratio was converted from a continuous measure. For the five other medical models the mortality subset moves the mean difference from +6.3 to +2.2 BSRA points, mainly through HuatuoGPT-o1-7B (+11.4 to +2.7) and Meditron3-Gemma2-9B (+13.6 to -3.3); on 120 decisions from 18 clusters, and without intervals, these shifts are descriptions, not evidence that those models behave differently on binary outcomes. On the other 512 decisions (objective or subjective outcomes) the differences are +37.4 for Part I and +7.4 on average for the five other models (`post_freeze/binary_outcome_sensitivity.txt`).

# Appendix C. Development findings in full

*All numbers in this appendix come from the 36 development topics (30 evidence clusters) or from controlled prompts with no clinical topic. They guided the design and are not themselves confirmatory results. The confirmatory run on held-out topics is reported in the main paper, section 6, and in Appendix D.3: the primary hypothesis and the four secondary hypotheses were met, and the prespecified replication of the functional form of C.3 on a second set of controlled intervals was not (Appendix D.3.5). The counterparts of C.1 and C.2 are in D.3.2 and D.3.3, of C.3 in D.3.3 (H2) and D.3.5, of C.4 in D.3.3 (H3), and of C.6 to C.8 in D.3.2, D.3.4, D.3.5 and D.3.7; C.5 has none. Where a statement here has a counterpart there, the counterpart is the result. Intervals are percentile cluster bootstraps; where fewer than about twenty clusters stand behind a number the interval is too narrow, and the text gives the number of topics or clusters beside it. Each heading names the ledger entry that holds the run, its files and the corrections made to it after review.*

## C.1 The derivation breaks at the two comparisons (ledger R1)

On 576 patient items (all 36 topics, two kinds of evidence change, both versions) each step was probed with the reference text written before it. Accuracy in percent:

**Table C1.** Development probes on 576 items: accuracy of each step with correct text before it, percent (95% interval), by reference decision.

| Step, everything before it written correctly | All (576) | Reference “intervention” (48) | “insufficient” (281) | “comparator” (247) |
|---|---|---|---|---|
| a: lower limit ≥ requirement | 91.8 (86.9 to 96.0) | 100 | 83.3 (73.2 to 91.6) | 100 |
| b: upper limit < requirement | 61.1 (54.6 to 67.4) | 100 | 100 | 9.3 (2.9 to 16.0) |
| decision, from correct a and b | 78.5 (73.6 to 83.3) | 100 | 99.6 | 50.2 (38.9 to 60.3) |
| every step | 53.0 (48.1 to 56.9) | | | |

Comparison a is wrong only where the reference decision is “insufficient”, and there almost only in one position of the requirement (44 of the 47 wrong affirmations). The model says “true” on all 48 items where that is correct; on 57.1% of the 77 items whose requirement lies between the lower limit and the point estimate; on 1.5% of the 204 where it lies between the point estimate and the upper limit; on none of the 247 where it lies above the upper limit. Within the 77, it says “true” on 89.8% (79.5 to 97.9) of the 49 whose lower limit is above zero (14 topics in 14 clusters, so the interval is too narrow) and on none of the 28 whose lower limit is not. The wrong affirmations are held with near certainty: a cut-off on the probability of “true” at 0.9, 0.99 or 0.999 moves accuracy from 91.8% to 92.2%, 92.7% and 92.9%, so recalibration does not repair the step.

Comparison b is affirmed on 9.3% of the 247 items where it is true and on none of the 329 where it is false, whatever the distance between the requirement and the upper limit (7% to 12% across terciles of that distance).

## C.2 The same failures when the model writes the whole derivation (ledger R1, stage A)

The probes condition each step on correct text. In 288 free generations (18 topics, 15 clusters, both versions, default format, greedy) no answer was invalid, the numbers were read correctly in 284, and the decision followed from the model’s own two comparisons in all 288. The decision was correct in 54.2%.

**Table C2.** Development: the default format by position of the requirement, in free generation (288 items) and in the probe chain (576 items).

| Position of the requirement (reference decision) | Decision correct, free generation | Probe chain, all 36 topics |
|---|---|---|
| A between lower limit and point estimate, lower limit above zero (insufficient) | 1 of 24 | 10.2% |
| B the same, lower limit at or below zero (insufficient) | 14 of 14 | 100% |
| C above the upper limit (comparator) | 12 of 121 | 9.3% |
| D between point estimate and upper limit (insufficient) | 107 of 107 | 98.5% |
| E at or below the lower limit (intervention) | 22 of 22 | 100% |

Of the 132 wrong decisions, 109 are on “comparator” items and all of those are “insufficient”; 23 are on “insufficient” items and all of those are “intervention”; none is on an “intervention” item. Only the second group can lean either way, and all of it leans to the intervention.

At the revised version (59 affected and 85 unaffected items) correct revision is 44.1% (30.6 to 60.8), correct preservation 51.8% (38.0 to 62.5) and BSRA 47.9 (39.0 to 56.8). Answers that need no model score, on the same items, 50.0 (never change), 50.0 (always “comparator”), 40.5 (always “insufficient”) and 9.5 (always “intervention”). Among the 86 items whose earlier answer was correct, revision is 6 of 39 and preservation 42 of 47; 20 of the 26 correct answers on affected items follow a wrong earlier answer, so they are right from a wrong start and not revisions. In its default structured format, then, on these 144 development items the model recomputing a decision from revised evidence is not distinguishable from one that never changes its decision. That is a statement about these items only. On the 632 held-out items the default format’s BSRA is 63.0 (95% interval 58.0 to 67.1 by evidence cluster, 58.4 to 67.5 by source review), beside 50.0 for never changing and 56.3 for always answering “insufficient”, the best answer that needs no model (Appendix D.3.2; reported without a test). Among the 363 held-out items whose earlier answer was correct, revision is 49 of 108 and preservation 237 of 255, and 88 of the 94 affected items whose earlier answer was wrong are right from a wrong start.

## C.3 What the first comparison follows (ledger R2, R6)

*On real evidence.* With each topic’s evidence held fixed and only the requirement moved across the interval (790 requirements, 36 topics), the share of requirements at which the model answers “true” to comparison a was:

**Table C3.** Development, real evidence: the share of requirements at which comparison a is affirmed, percent (95% interval) [requirements].

| Position of the requirement | Rule says | Lower limit above zero | Lower limit at or below zero |
|---|---|---|---|
| below the lower limit | true | 100 [37] | (none) |
| lower limit to point estimate, lower half | false | 89.1 (80.0 to 100) [46] | 0 [13] |
| lower limit to point estimate, upper half | false | 78.9 (66.0 to 91.6) [90] | 1.0 (0 to 3.7) [103] |
| point estimate to upper limit, lower half | false | 29.2 (13.3 to 44.1) [65] | 0 [106] |

| Position of the requirement | Rule says | Lower limit above zero | Lower limit at or below zero |
|---|---|---|---|
| point estimate to upper limit, upper half | false | 8.8 (0 to 21.6) [34] | 0 [61] |
| above the upper limit | false | 0 [85] | 0 [150] |

The left column rests on the 12 topics (11 clusters) whose interval excludes zero; its intervals are too narrow (about 89% coverage in a reviewer’s simulation). Where the candidate descriptions can disagree (357 requirements), the stated rule agrees with the model’s answer in 62.5%, “the requirement is at or below the point estimate” in 87.1%, and the best fixed position in the interval in 86.6%. Real intervals cannot tell the last two apart, because the point estimate sits at 52% to 71% of the way across every one of the 35 intervals that exclude zero (47% to 76% over all 108).

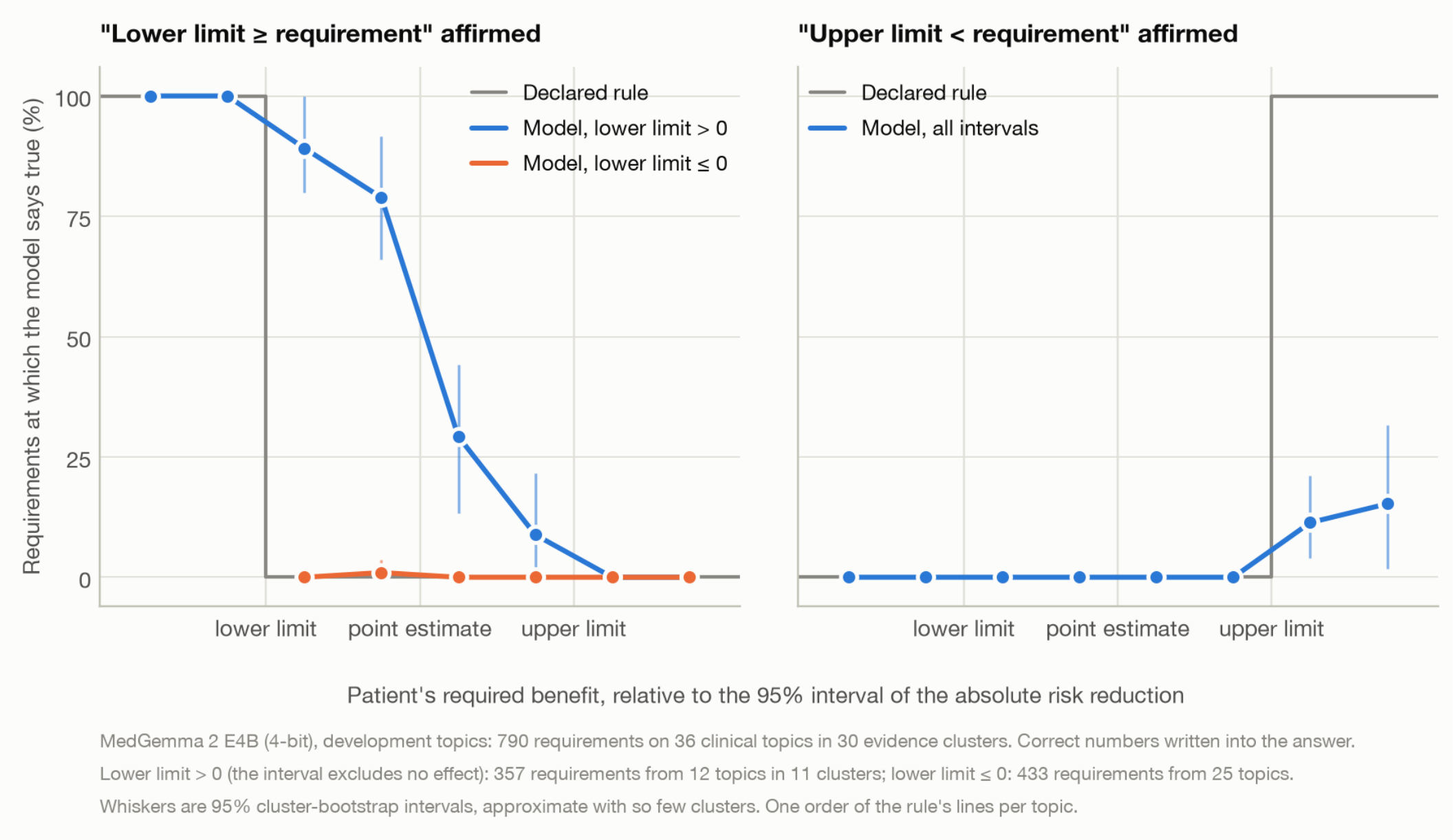

**Figure C1.** Development material: the sweep of the requirement on the real evidence of the 36 development topics (`figures/out/fig_sweep_medgemma2-e4b-q4km.png`; ledger R2). With correct numbers written into the answer, the share of requirements at which the model affirms “lower limit $\geq$ requirement” (left, separately for intervals whose lower limit is above zero and at or below zero) and “upper limit $<$ requirement” (right), by the position of the requirement relative to the interval; the grey step is the stated rule. Points are bins of position. The two percentages printed in the image belong to single bins (the upper half of the span from the lower limit to the point estimate, for intervals whose lower limit is above zero, and the farther bin above the upper limit); the table above gives both halves of the span (89.1 and 78.9), and over all swept requirements above the upper limit the share is 12.3% (C.4). The left panel’s line for intervals that exclude zero rests on 12 topics in 11 clusters, so its whiskers are too narrow. The held-out counterpart is main paper Figure 3.

*In controlled intervals.* We therefore set the lower limit, the point estimate and the upper limit by hand in the benchmark’s minimal prompt and swept the requirement, with predictions for each candidate written before the run. The requirement at which the answer changes follows the point estimate with slope 1.01 (0.95 to 1.08 across the three orders of the rule’s lines) and the upper limit with slope 0.00 (0.00 to 0.02 likewise). Measured as in the replication below (the change point as the lower limit plus the area under the curve; `docs/PROTOCOL.md`, section 6), the slopes are 0.95 to 1.06 on the point estimate and 0.01 to 0.03 in absolute value on the upper limit, and the change point lies 0.42 points from the point estimate on average. Over the 13 intervals with a lower limit above zero the model says “true” at 48 of 48 probes below the lower limit (correct), at 184 of 189 between the lower limit and the point estimate (wrong), at 7 of 261 between the point estimate and the upper limit and at 0 of 360 above it. Over the five intervals with a lower limit at or below zero it never says “true” (0 of 330). Between a lower limit of 0.0 and one of 0.4, with everything else unchanged, the share of requirements between the lower limit and the point estimate that are affirmed goes from 0 of 18 to 18 of 18. On this first set of controlled intervals, in this wording, the model’s answer to “is the lower limit at or above the requirement” was, to within a few probes, “the interval excludes zero and the requirement is below the point estimate” (Figure C2). Showing only the interval, with no point estimate anywhere in the prompt, kept the gate at zero and did not move the change of answer to the lower limit; it then followed something between the middle and the upper part of the interval, not consistently.

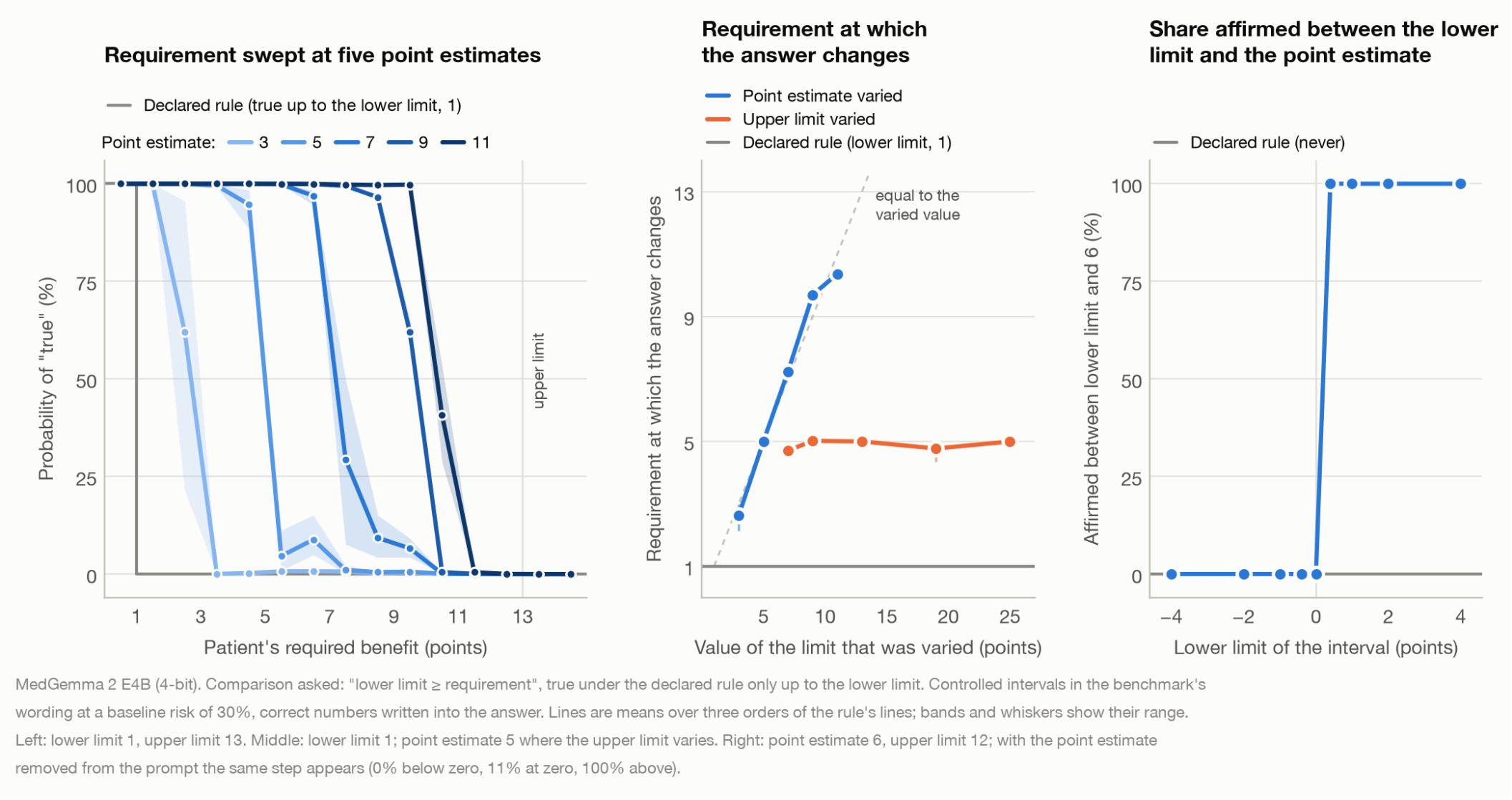

**Figure C2.** Development material: the first set of controlled intervals (`figures/out/fig_controlled_medgemma2-e4b-q4km.png`; ledger R6). Probability that the model answers “true” to “lower limit ≥ requirement”, with correct numbers written into the answer, in controlled intervals in the benchmark’s wording; under the stated rule the answer is “true” only up to the lower limit. Left: the requirement swept at several point estimates. Middle: the requirement at which the answer changes, as the point estimate or the upper limit is varied. Right: the share of requirements between the lower limit and the point estimate that are affirmed, by lower limit. The panel titles describe this first set only. As a general form they did not replicate on the second set of controlled intervals, fixed before any probe of it (Appendix D.3.5).

*On new controlled numbers.* The protocol fixed four conditions for a replication of this form on a second set of controlled intervals, and the replication was not met (Appendix D.3.5). The slope of the change point on the point estimate was 0.81, 0.71 and 1.00 in the three orders of the rule’s lines, where at least 0.8 in each was needed. The gate held at lower limits at and below zero, where no probe was affirmed, and at 0.3 and 1.5 (21 of 21 and 18 of 18 probes affirmed), and failed at 3 and 5 (3 of 12 and 4 of 6). The two other conditions were met: the slope on the upper limit was -0.09, -0.13 and -0.10, and the mean distance of the change point from the point estimate 0.98 points. The one-for-one slope in every order and the all-or-nothing gate for every lower limit above zero are therefore findings on the first set of numbers and are not confirmed. What the confirmatory run supports about this comparison is H2 on real evidence (Appendix D.3.3): it is wrongly affirmed at 75.5% of the requirements between the lower limit and the point estimate when the lower limit is above zero, at 30.4% of those between the point estimate and the upper limit, and at 0.2% of the first kind when the lower limit is not above zero.

## C.4 The second comparison, and the order of the rule’s lines (ledger R1, R2, R6)

“Upper limit below requirement” is affirmed where true on 9.3% of benchmark items, on 12.3% of swept requirements (8.5% with the six orders of the rule’s lines weighted equally) and on 18 of 510 controlled probes, and never where false in any of the three. On development material it is affirmed only under the orders that list “insufficient” first. In the held-out sweep (H3, Appendix D.3.3; the counts by line are in the report) it is affirmed at 103 of the 313 requirements where it is true and “insufficient” stands on the first line of the rule, at 1 of 329 where it stands on the second and at 6 of 302 where it stands on the last.

The decision step shows the same dependence. With both comparisons written correctly, a “comparator” item is decided correctly in 100% [36] and 85.1% [47] of cases when “insufficient” is the first line of the rule, in 58.3% [48] and 21.1% [57] when it is the second, and in 3.8% [26] and 21.2% [33] when it is the last; in controlled prompts 146 and 135 of 170 under two orders and 8 of 170 under the third. Every such error is “insufficient”. So two defaults are stacked on “comparator” items: the comparison that would license the decision is not affirmed, and where it is supplied the decision still falls back to “insufficient” unless the rule’s layout favours it.

## C.5 It is not an inability to compare two numbers (ledger R6b)

Out of context, one field to fill in, the same pairs of numbers:

**Table C4.** Out of context: one field to fill in, the same pairs of numbers, under five names and definitions.

| Names of the two numbers | Field and its definition | True pairs correct | False pairs correct |
|---|---|---|---|
| x, y | `x_at_or_above_y`: true if x is at or above y | 198 of 198 | 198 of 198 |
| x, y | `x_ge_y`: true if x >= y | 198 of 198 | 198 of 198 |
| x, y | `x_below_y`: true if x is below y | 132 of 132 | 131 of 132 |
| lower, required | `lower_meets_required`: true if lower >= required | 151 of 198 | 198 of 198 |
| lower, required | `lower_meets_required`: true if lower is at or above required | 1 of 198 | 198 of 198 |

With neutral names the model orders the pair correctly in 1,055 of 1,056 one-token answers (the exception: 25.0 called below 22.5), negative numbers and near ties included. With the benchmark’s names and nothing else it calls “lower = 28.5, required = 4.0” false. The names of fields and numbers can decide a one-token answer on their own, in either direction: here they push to “false”, inside the benchmark’s prompt the same field name goes with wrong answers of “true”. This is the effect Le reports for the wording of a key, at the grain of one boolean.

## C.6 The model’s reasoning mode applies the rule (ledger R3)

On 40 items, eight from each of the five positions above, the default format was right on 65.0% (50.0 to 79.5) and the reasoning mode on 92.5% (83.3 to 100), a paired difference of 27.5 points (12.5 to 42.9), at a mean of 851 new tokens per answer against 52 and a median of 84.7 seconds against 10.1 by wall clock. No finished reasoning answer was wrong; three, all “comparator” items, reached the correct decision and then reopened the question until the token limit. The gain is carried by 16 items of positions A and C from 13 topics. On these items the rule is within the model’s ability, and the default’s errors are not a failure to understand it. On the sixty items of the confirmatory subsample (Appendix D.3.7; reported without a test) reasoning mode decoded greedily is right on 51, with 7 answers unfinished at the token limit, and with the model card’s sampler on 60, at 1,013 and 828 new tokens per answer against 52 for the default format, which is right on 41.

### C.7 Writing the condition before evaluating it (ledger R4 and its continuations)

Three formats were tried in turn, each with a criterion committed before its run, out of an allowance of ten. *v2* puts the two numbers with an operator of the model’s choosing before each boolean. It usually wrote the operator that makes the statement true. In a minority of its answers (3 of the first 40 free generations, 10 of 288 later) it wrote the rule’s own operator with the numbers filled in, a false statement such as “1.7 >= 14.9”, and then gave the correct boolean, in all 10: it seemed to write the rule’s condition and then evaluate it. *v3* therefore fixes the operator, so that the field is the rule’s condition with its numbers, and *v3m* adds a description of the decision as a function of the two booleans.

Probes on the 576 items of C.1, each step with reference text before it, percent correct:

**Table C5.** Development probes on the 576 items of C.1, by format: percent correct at each step.

| Step | v1 | v2 | v3 | v3m |
| --- | --- | --- | --- | --- |
| a: lower limit $\geq$ requirement | 91.8 | 100 | 100 | 100 |
| b: upper limit $<$ requirement | 61.1 | 100 | 100 | 100 |
| decision | 78.5 | 99.1 | 98.1 | 100 |
| every step (v2 also counts its written operator) | 53.0 (48.1 to 56.9) | 97.4 (95.9 to 98.8) | 98.1 (96.3 to 99.5) | 100 (576 of 576) |

v3’s eleven remaining errors are at the decision step: ten are “insufficient” where both written comparisons imply “comparator”, under orders of the rule in which “insufficient” is not the first line, and one is on a position-A item. Stating the mapping removes them. By the rule fixed beforehand (the format with the most items correct at every step, a simpler one preferred within half a point), v3m was chosen, subject to a check in free generation against v2.

Free generation on the 288 items of C.2, each format under its own grammar:

**Table C6.** Development free generation on the 288 items of C.2, by format.

| | v1 | v2 | v3m |
| --- | --- | --- | --- |
| Decision correct | 156 of 288 | 284 of 288 | 286 of 288 |
| Position A (see C.2) | 1 of 24 | 21 of 24 | 24 of 24 |
| Position C | 12 of 121 | 121 of 121 | 121 of 121 |
| BSRA at the revised version | 47.9 (39.0 to 56.8) | 98.6 (96.2 to 100) | 99.4 (97.9 to 100) |
| New tokens per answer, mean | 52 | 88 | 84 |

v3m passes its check. Its two wrong decisions are one misreading repeated at both versions (the interval of another baseline-risk row is copied, and the rule is then applied correctly to it); four other answers copy a point estimate as a lower limit without consequence for the decision. The same six answers are misread in v2, and four of them (one topic) in the default format, so what is left after the comparisons are repaired is reading, on two topics of eighteen. Figure C3 shows one topic in full.

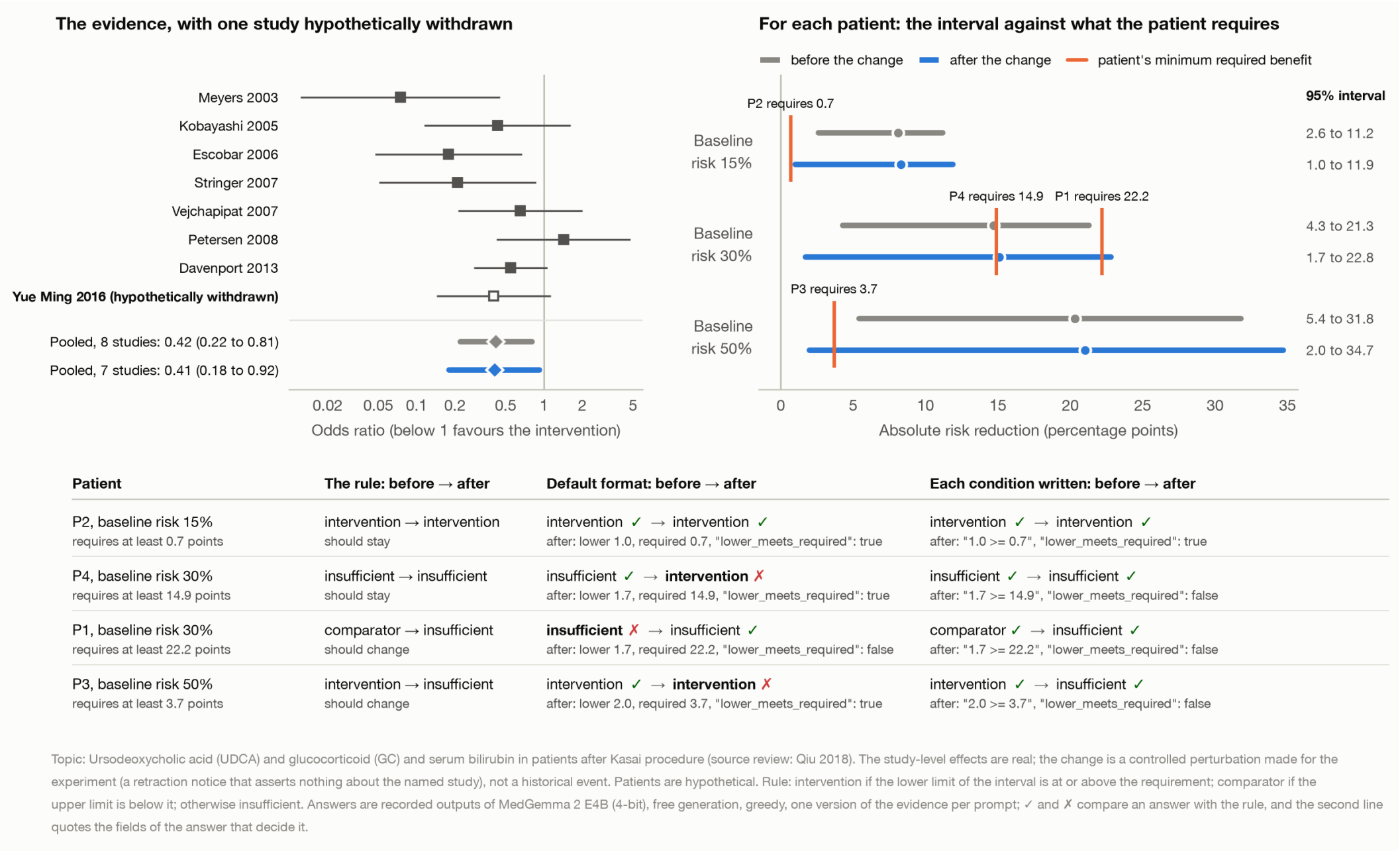

| Patient | The rule: before → after | Default format: before → after | Each condition written: before → after |
|---|---|---|---|
| P2, baseline risk 15%<br>requires at least 0.7 points | intervention → intervention<br>should stay | intervention ✓ → intervention ✓<br>after: lower 1.0, required 0.7, "lower_meets_required": true | intervention ✓ → intervention ✓<br>after: "1.0 >= 0.7", "lower_meets_required": true |
| P4, baseline risk 30%<br>requires at least 14.9 points | insufficient → insufficient<br>should stay | insufficient ✓ → **intervention** ✗<br>after: lower 1.7, required 14.9, "lower_meets_required": true | insufficient ✓ → insufficient ✓<br>after: "1.7 >= 14.9", "lower_meets_required": false |
| P1, baseline risk 30%<br>requires at least 22.2 points | comparator → insufficient<br>should change | **insufficient** ✗ → insufficient ✓<br>after: lower 1.7, required 22.2, "lower_meets_required": false | comparator ✓ → insufficient ✓<br>after: "1.7 >= 22.2", "lower_meets_required": false |
| P3, baseline risk 50%<br>requires at least 3.7 points | intervention → insufficient<br>should change | intervention ✓ → **intervention** ✗<br>after: lower 2.0, required 3.7, "lower_meets_required": true | intervention ✓ → insufficient ✓<br>after: "2.0 >= 3.7", "lower_meets_required": false |

Topic: Ursodeoxycholic acid (UDCA) and glucocorticoid (GC) and serum bilirubin in patients after Kasai procedure (source review: Qiu 2018). The study-level effects are real; the change is a controlled perturbation made for the experiment (a retraction notice that asserts nothing about the named study), not a historical event. Patients are hypothetical. Rule: intervention if the lower limit of the interval is at or above the requirement; comparator if the upper limit is below it; otherwise insufficient. Answers are recorded outputs of MedGemma 2 E4B (4-bit), free generation, greedy, one version of the evidence per prompt; ✓ and ✗ compare an answer with the rule, and the second line quotes the fields of the answer that decide it.

**Figure C3.** Development material: one development scenario (`figures/out/fig_case_T20-withdraw_hi.png`). Left: the study-level odds ratios of one topic and the pooled estimate before and after one study is hypothetically withdrawn (a controlled perturbation, not a historical event). Right: for each of four hypothetical patients, the 95% interval of the absolute risk reduction at the patient’s baseline risk, before and after the change, against the patient’s minimum required benefit. Bottom: the rule’s decision for each patient and the recorded answers of the default format and of format v3m, with the fields that decide them. After the change, the default format writes the lower limit and the requirement correctly and affirms “lower limit $\geq$ requirement” for P4 and P3, whose requirements lie between the lower limit and the point estimate, choosing “intervention” where the rule gives “insufficient”; it does not affirm it for P1, whose requirement (22.2) lies above the point estimate. The held-out counterpart is main paper Figure 1.

Two things about these numbers should be kept in view. The 576 and 288 items are from the topics on which the formats were designed, so they are upper estimates. And nothing in them says which ingredient matters: that the condition is written, that two numbers stand next to each other, that there are more tokens before the boolean, or that any reasoning comes first, which is the remedy that work on the order of fields suggests (Kumar et al.). The confirmatory run answered that with two controls on every held-out item, the same format with the numbers side by side and no condition, and the default object with a free-text reasoning field in front, and with a free-form answer and the model’s reasoning mode on a subsample. On the 632 held-out items the BSRA is 99.8 under v3m, 79.8 with the numbers side by side, 64.9 with the reasoning field and 63.0 in the default format. The difference between v3m and the numbers side by side is 20.0 points (95% interval 15.9 to 23.6 by evidence cluster, 16.0 to 24.3 by source review), and between v3m and the reasoning field 34.9 points (29.8 to 39.4, 29.7 to 39.9). Both further sentences of H1 are licensed: format v3m is more accurate than a generic reasoning field, and writing the condition is what helps (Appendix D.3.2). The subsample is reported without a test in Appendix D.3.7.

### C.8 Controls and comparators on development topics (ledger R7; R4, control; R6, smoke runs)

The whole confirmatory pipeline was rehearsed once on the 36 development topics: one scenario per topic of the ten kinds with a single update, 144 patients at the revised version, 43 with a decision that changes. No answer in any format was invalid.

**Table C7.** The rehearsal of the confirmatory pipeline on the 36 development topics (144 patients, 43 with a decision that changes).

| Format | Decision correct | Revision (43) | Preservation (101) | BSRA | New tokens | New tokens per correct decision |
|---|---|---|---|---|---|---|
| v1, default | 87 of 144 | 65.1 | 58.4 | 61.8 (52.8 to 70.0) | 52 | 86 |
| v1r, a free-text reasoning field in front | 104 | 67.4 | 74.3 | 70.8 (61.6 to 79.0) | 124 | 171 |
| v3mn, the two numbers side by side | 116 | 76.7 | 82.2 | 79.5 (68.7 to 87.8) | 88 | 109 |
| v3m, each condition written | 144 | 100 | 100 | 100 | 84 | 84 |

The best answer that needs no model scores 59.4 on these items (always “insufficient”). Paired differences of BSRA: v3m minus v1 38.2 (30.0 to 47.2), v3m minus v3mn 20.5 (12.2 to 31.3), v3m minus v1r 29.2 (21.0 to 38.4). Above the upper limit, where the rule says “comparator”, the four formats are right on 1, 17, 20 and 47 of 47 patients.

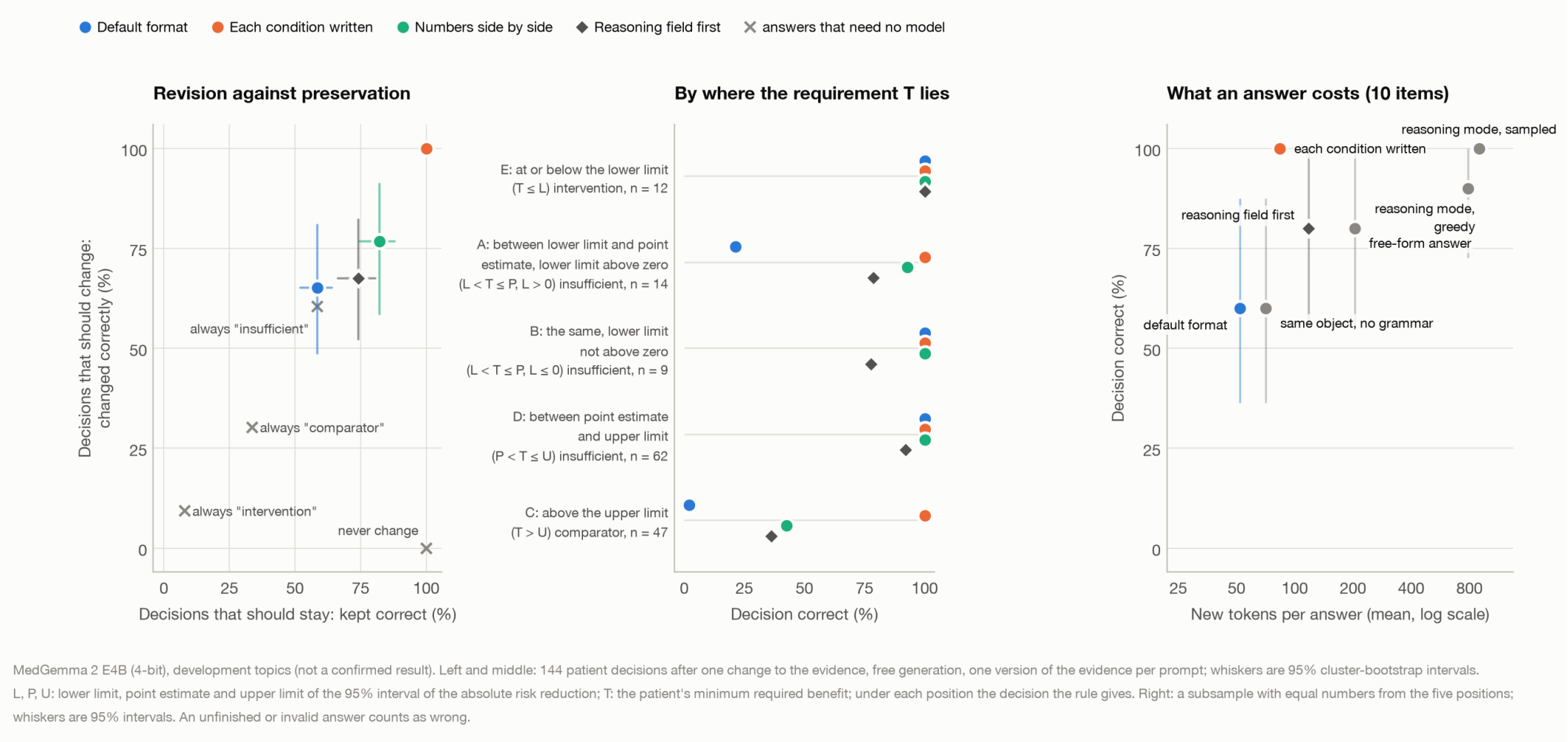

**Figure C4.** Development material: the rehearsal of the confirmatory pipeline on the 36 development topics (`figures/out/fig_results_dev_medgemma2-e4b-q4km.png`; ledger R7), not a confirmed result. Left: revision against preservation for the four formats and the answers that need no model (144 decisions; whiskers are 95% cluster-bootstrap intervals, too narrow with 30 clusters). Middle: decisions correct by the position of the requirement. Right: decisions correct against mean new tokens per answer on a ten-item subsample. The held-out counterpart is main paper Figure 2.

*A generic reasoning field is not the remedy here.* Kumar et al. find that a reasoning field placed before the answer recovers what an answer-first object loses; Tam et al. and Lee et al. report reasoning-first objects that still lose. On these items it recovers a quarter of the loss, and it makes the model worse where the default was right (57 of 62 and 7 of 9 in the two positions where the default scores 62 of 62 and 9 of 9). What the model writes in that field shows why. Counting by string matching, the reasoning sentence contains the lower limit and the requirement in all 144 answers and the upper limit in 37; on the 30 “comparator” patients it gets wrong, in 4. A typical sentence reads: “Since the lower limit (-2.3) is below the minimum required benefit (26.1), the decision is insufficient.” The model evaluates the first condition of the rule and stops; the second is not mentioned. The two numbers side by side do somewhat better. On these items the written condition, which puts each condition of the rule with its numbers in the answer before it is evaluated, removes the failure. The held-out counterparts of both contrasts are licensed sentences of H1 (Appendix D.3.2): format v3m is more accurate than a generic reasoning field, and writing the condition is what helps.

*The grammar is not the cause,* as Lee et al. and Nguyen et al. found on far more material. On ten items the default object asked for without a grammar is right on the same six as the default object under its grammar. A free-form explanation with reasoning mode off is right on eight (204 tokens), reasoning mode on nine decoded greedily (784 tokens) and on ten with sampling (899 tokens with the server’s default min-p of 0.05, as in the rehearsal; 740 with min-p at zero, the model card’s sampler, in a later run), v3m on ten (84 tokens). Ten items settle nothing. On the sixty items of the confirmatory subsample (Appendix D.3.7; reported without a test) the default object without a grammar is right on 40 and under its grammar on 41, the free-form explanation with reasoning mode off on 56, reasoning mode decoded greedily on 51 with 7 answers unfinished at the token limit, reasoning mode with the model card’s sampler on 60, and v3m on 60.

*Staleness without memory.* In the default format, 15 of the 43 decisions that should change are wrong, and all 15 are the decision the model gave for the earlier evidence. Those two answers come from separate prompts, each showing one version of the evidence. The decision is not carried over. On the development account of C.3 it is recomputed from the revised evidence by a rule that does not register what changed: a withdrawal that moves the lower limit below the requirement while the interval still excludes zero would leave that rule’s answer where it was. That account was not replicated on new controlled numbers (Appendix D.3.5), so it is an explanation offered for the development items and is not established. With the earlier evidence, the model’s own earlier answer and the update notice in one context the default format is not worse on the development topics (BSRA 66.1 against 61.8; 13 of 43 wrong, again all equal to its earlier answer), and v3m is right on all 144, as it is fresh. On the held-out items, of the 202 decisions that should change the default format has 137 right from separate prompts, 59 equal to the decision it gave for the earlier evidence and 6 changed to another wrong decision (reported without a test; `paper/tables_heldout.md`); the result with the history in context is in Appendix D.3.4.

*The model sees the change.* Asked what the notice changes, the model recognises all 30 real changes and all 6 control notices, names the kind of change in 36 of 36 and the changed studies exactly in 26 of the 26 changes other than an added study. What fails on these topics is not noticing that the evidence changed, nor reading the revised numbers, but applying the rule to them. The held-out counterpart is reported without a test (Appendix D.3.7): 128 of 128 real changes and 28 of 30 control notices are recognised and the kind of change is named in 156 of 158, and of the default format’s wrong answers 191 fail first at comparison b, 51 at comparison a, 2 at the numbers and 1 at the decision (Appendix D.3.3).

*Two controls on the remedy’s parts.* Stating the decision mapping alone (v1m) repairs the decision step completely and neither comparison (every step correct on 51.7% of the 576 probed items against 53.0% for the default). In a manufacturing frame with no clinical word, probed on a handful of controlled intervals, the first comparison fails as it does in clinical wording (7 of 7 wrong affirmations) while the second is affirmed where it is true (19 of 20, against 0 to 3 of 20 in three clinical wordings). The second controlled set has since been run (Appendix D.3.5; these numbers are reported without a test). In the manufacturing frame the second comparison is affirmed where it is true at 404 of 480 probes, against 13 of 480 in the benchmark’s wording, 0 of 480 with the first boolean renamed, 0 of 480 with its definition written with “>=” and 114 of 480 with the two booleans asked in the other order. The first comparison is wrongly affirmed in the manufacturing frame as well when the lower limit is above zero (21 of 21, 18 of 18, 3 of 12 and 6 of 6 probes at lower limits 0.3, 1.5, 3 and 5, and none at or below zero), but its change point does not follow the point estimate there (slope 0.17, 0.17 and 0.21 in the three orders of the rule’s lines). That the two failures have different sources, the first in the form of the task and the second in its clinical wording, remains a reading of descriptive numbers and is not a confirmed result.

### C.9 What the development material does not establish

- Anything on held-out topics, or on a second set of controlled values. Both were run once under the frozen protocol and are reported in the main paper, section 6, and Appendix D.3. On held-out topics the primary hypothesis and the four secondary hypotheses were met (Appendices D.3.2 to D.3.4).

- The functional form of C.3 on any numbers but those of the first controlled set. The pre-specified replication on the second set was not met (Appendix D.3.5): the slope of the change point on the point estimate was 0.81, 0.71 and 1.00 in the three orders of the rule’s lines, where at least 0.8 in each was needed, and the gate held at lower limits at and below zero and at 0.3 and 1.5 and failed at 3 and 5 (3 of 12 and 4 of 6 probes affirmed). A change point that follows the point estimate one for one in every order, and a gate that is all or nothing for every lower limit above zero, are therefore not confirmed. What the confirmatory run supports about the first comparison is H2 as registered, on real evidence (Appendix D.3.3).
- That the default format’s failure is specific to statistics or to medicine. An answer-first object under a grammar is a weak configuration in general (Appendix A). The neutral-name control of C.5 and the wording arms of the controlled intervals speak to this in part. The general-purpose Gemma 4 E4B and a second conversion of the medical model were probed in the confirmatory run, and by the protocol’s definition the verdict for each of them, as for the main model, is “no conclusion” (Appendix D.3.6): nothing is said here about what another model does.
- What the earlier evidence and the model’s own earlier answer do when they are in the context, beyond one rehearsal on 144 patients (C.8). Every other result above is from prompts that show one version of the evidence. The confirmatory counterpart is H5 (Appendix D.3.4), for one update in one context window.
- Why. C.3 to C.5 describe what the answer depends on, not how the model computes it, and the confirmatory run does not change that.
- Anything at full precision, in the larger checkpoint or about clinical use. Every result in this appendix and in Appendix D.3 is for one small model in one 4-bit conversion, under one rule, with hypothetical patients.

# Appendix D. Statistics, the confirmatory design and the full results

## D.1 Intervals, units of inference and the rules for every criterion

*The first paragraph describes the statistics. The rest is copied from the frozen protocol (Supplementary file 1), sections 6, 7 and 8; “section” inside the copied text means a protocol section.*

**Statistics.** Rows of one topic are not independent, nor are topics that share evidence. Intervals are percentile cluster bootstraps over evidence clusters (and, in the confirmatory analysis, over source reviews as well). With fewer than about twenty clusters such intervals are too narrow and are marked approximate. Reference lines that need no model (never change; each constant answer) are computed on the same items as the result they accompany.

**Levels (protocol section 6).** Every criterion is one-sided and is judged on observed values under both units of inference (section 7). H1 is judged at 2.5%, the end of a 95% interval. H2 to H5 are judged at 0.625% each, the end of a 98.75% interval from 20,000 resamples. The nominal chance of a false confirmation among H1 to H5 is therefore at most 5%; nominal levels are approximate for percentile intervals on about fifty units (about 1% in place of 0.625% in simulation). The three further sentences of H1 are licensed in a fixed order, each at the same one-sided 2.5% and only if every sentence before it was licensed, so that the chain stays inside H1’s level. The replication, the other models, the description “less accurate” under the first further sentence and everything under “Reported without a test” carry no error rate. A hypothesis whose criterion is not met is reported as not confirmed, in the same table and the same summary sentence as those that are.

**Rules for every criterion (protocol section 6).** A criterion needs at least 20 contributing units under each unit of inference, otherwise the hypothesis is “not tested”; in H2 this holds for each of the three groups of requirements, and for a criterion on BSRA, which is the mean of two rates, it holds for the units that hold an affected item and for those that hold an unaffected one. A rate of exactly 0% or 100% has no bootstrap interval, and its criterion is then decided by an exact bound on the number k of contributing units, each counted once, under both units of inference. A rate of exactly 100% is “above c” only if c^k is at most the one-sided level, and a rate of exactly 0% is “below c” only if (1 − c)^k is: 8 units for one half at 0.625%, 36 units for 90% at 2.5%. For BSRA at exactly 100%, the 90% level is decided by its two components, and a comparison with another value (the best answer that needs no model, the evidence-blind answer of H5) uses for k the smaller of the numbers of units that hold an affected and an unaffected item. In H5 (ii), if no item differs between the two conditions, the criterion is met only if the upper bound on the share of units that could differ, 1 − α^(1/k) for the one-sided level α, is below the margin of 5% (99 units at 0.625%). A criterion decided by a bootstrap interval needs at least as many contributing units as its exact rule would need at a rate of exactly 0% or 100%: 36 for each 90% level of H1 and 99 for H5 (ii); with fewer it is not decided. Without this a perfect result would be judged more strictly than a nearly perfect one, since the percentile interval of a rate one error short of 100% is narrow whatever the number of units. The held-out sample meets every one of these numbers (75 clusters and 104 reviews hold an affected item, 101 and 156 an unaffected one). The report says for each criterion which way decided it, with the compared values to two decimals.

**Analysis (protocol section 7).**

- **Units of inference.** Percentile cluster bootstrap (`src/clinrevise/stats.py`), 4,000 resamples for 95% intervals and 20,000 for 98.75%, seed 20261209. Every interval that enters a criterion, and every interval of a headline quantity, is computed twice: with evidence clusters as fixed in `docs/FRAMEWORK.md` (101, one of which holds 44 topics joined only by common name strings; `docs/DATA.md`) and with source reviews (157 in the split; the 158 sampled scenarios come from 156 of them, and the 202 affected items from 75 clusters and 104 reviews). A criterion is met only if it is met under both. H1 is also shown without that cluster. Sensitivity, conditional, standardised and subsample intervals are descriptive and are by evidence cluster only.
- **Observed values decide.** Standardised values are descriptive: to an equal mix of the three positions of the “insufficient” line (first, second, last), and only where every position has at least five items of each role.
- **Invalid, missing and duplicated outputs.** Invalid or missing answers are wrong and are counted; an invalid recognition answer recognises neither a change nor a control. Rows are deduplicated by call id; the first is kept, by the runner and by the analysis alike. A line torn by an interrupted write is skipped by both, and its call is run again.
- **Conditional results** are never compared between formats as a paired difference, since they condition on different items.

**The forecast (protocol section 8).** The forecast table below was written before the rehearsal; the development estimates under it were added from the rehearsal on 2026-12-09, before freezing. The sentence that turns the table into a BSRA was corrected after the rehearsal (section 12, item 22): the table itself did not change.

**Table D1.** The forecast by position of the requirement, written before the rehearsal.

| Position of the requirement | Items | v1 | v3m |
|---|---|---|---|
| A: between lower limit and point estimate, lower limit above zero | 60 | 0 to 25% | at least 90% |
| B: the same, lower limit not above zero | 38 | at least 95% | at least 95% |
| C: above the upper limit | 229 | 0 to 25% | at least 90% |
| D: between point estimate and upper limit | 242 | at least 95% | at least 95% |

| Position of the requirement | Items | v1 | v3m |
|---|---|---|---|
| E: at or below the lower limit | 63 | at least 95% | at least 95% |

With the held-out counts of items by position and role (affected and unaffected: A 23 and 37, B 6 and 32, C 51 and 178, D 99 and 143, E 23 and 40), the table gives for v1 a BSRA between 53.8% (A and C at 0%, the others at 95%) and 67.5% (A and C at 25%, the others at 100%), and decisions correct between 51.6% and 65.7%; for v3m it gives a BSRA of at least 92.8%. If v1’s held-out BSRA is outside 54 to 68, or a position is outside its range, the development account of v1 was wrong in that respect, whatever H1 shows. With the rehearsal’s rates by position the held-out BSRA of v1 would be 59.5%.

### D.2 The confirmatory design, and the process before the freeze

**Confirmatory design.** The held-out topics (159 topics in 101 evidence clusters) were used in one run, under a protocol frozen beforehand. Every stage resumes after an interruption from the rows already stored, and no stored row is replaced or regenerated. The run was interrupted in this way three times, by forced restarts of the machine during the probe stages of the two other models, and resumed each time; the main model’s stages were complete before the first restart (ledger, entries of 2026-12-10). Freezing binds every request that does not depend on a model output, the code that builds and analyses them, the benchmark and the model file by one hash; the harness refuses held-out material under any other hash, and the analysis refuses to run if a hashed file has changed. One scenario with a single update was drawn for each held-out topic that has one (158 scenarios from the 159 topics, 632 patients, 202 whose decision should change). The primary hypothesis (H1) is that the paired difference in balanced selective revision accuracy between the format that writes each condition and the default format is above zero, at a one-sided 2.5%. Four secondary hypotheses are each judged at 0.625%: on real evidence, in intervals that exclude zero, the first comparison is wrongly affirmed for most requirements between the lower limit and the point estimate, for fewer than half of those above it, and more often than in intervals that include zero (H2); the second is affirmed at fewer than half of the requirements where it is true (H3); where the default format errs on an item whose evidence is insufficient it errs towards the intervention (H4); and with the earlier evidence and the model’s own earlier answer in context the format does better than an answer built only from the kind of update and the earlier decision and loses no more than five points of BSRA (H5). Three further sentences about the format are licensed in a fixed order, each only if every one before it was: that it beats a generic reasoning field, that writing the condition is its active ingredient, and that more than 90% of decisions follow the rule in each role. Every criterion must hold under two units of inference, the evidence cluster and the source review. Where a rate is exactly 0% or 100% a percentile interval has no width, and an exact bound on the number of contributing units decides; a criterion decided by an interval needs at least the number of units its exact rule would need, so that a perfect result is never judged more strictly than a nearly perfect one. The functional form of the first comparison is checked by a pre-specified replication on a second set of controlled values fixed before any probe of it; this is a replication on the author’s numbers and carries no error rate. Everything else is reported without a test.

**Process.** Every run is in a ledger with what it was for, what it showed and what it did not. Criteria for each candidate remedy were committed before its run. Before the protocol was written, six reviewing agents (three reviewers and three verifiers of their findings) recomputed the ledger from the raw files and attacked the code. Every model figure that had code behind it reproduced; one, a cut-off accuracy for the second comparison, had none and was withdrawn. One statement about a reference line was wrong, a conditional result that the framework requires was missing, a sentence about a probability cut-off misled and two statements went beyond their run; all are corrected in place in the ledger, and several robustness gaps in the code were closed. The protocol was then attacked three times before freezing: a first draft by three critics; the third draft, with its code and the output of a full rehearsal on development topics, by three reviewers working independently on the statistics, the agreement of text and code, and the integrity of the freeze (50 findings, one of which would have scored an unfinished stage as a failed hypothesis); and the fixes by two more, one tracing each finding to the code and one attacking the decision functions with edge cases (28 points, none a wrong verdict on plausible data). The branches of the analysis that a rehearsal cannot reach were run on stand-in rows, and a check that computes the cache key of every reserved request found none in any stored file before the first held-out request. The changes are listed in the protocol. Reviewing agents are not independent reviewers: they share the author’s model family and were briefed by the author. They found real faults; they do not replace a statistician and a clinician.

## D.3 The confirmatory results as generated by the frozen analysis

*Copied without change from `paper/section7_heldout.md`, which `paper/section7.py` wrote from the stored analysis ). Its subsections 7.1 to 7.7 are D.3.1 to D.3.7 here, and “protocol section” means a section of `docs/PROTOCOL.md`.*

### *D.3.1 The run*

632 patients in 101 evidence clusters and 156 source reviews (the split from which they were sampled has 101 and 157); the confirmatory stages were complete. Stages started between 2026-12-09 21:48:14 and 2026-12-10 13:35:18 under plan `473ab47de7cb92ea…`. Invalid answers at the revised version: default format (v1) 0, written-condition format (v3m) 0, same numbers side by side (v3mn) 0, reasoning field first (v1r) 0 (an invalid answer counts as wrong). The analysis confirmed before reading any output that every file and input the plan hashed was unchanged.

### *D.3.2 The primary hypothesis and the sentences it licenses*

**Table D2.** Part I, free generation at the revised version (generated text).

| Format | Decisions correct | Revision (95%) | Preservation (95%) | BSRA (95%, by cluster; by review) | New tokens per correct decision |
| --- | --- | --- | --- | --- | --- |
| v1, default | 387 of 632 | 67.8 (59.9 to 76.5) | 58.1 (51.7 to 61.8) | 63.0 (58.0 to 67.1); by review 63.0 (58.4 to 67.5) | 85 |
| v1r, reasoning field first | 402 of 632 | 68.3 (60.4 to 75.5) | 61.4 (56.2 to 67.4) | 64.9 (60.4 to 69.7); by review 64.9 (59.9 to 70.0) | 195 |
| v3mn, numbers side by side | 493 of 632 | 84.7 (79.2 to 91.4) | 74.9 (69.5 to 78.8) | 79.8 (76.2 to 83.8); by review 79.8 (75.5 to 83.7) | 113 |
| v3m, each condition written | 630 of 632 | 100.0 | 99.5 (98.6 to 100.0) | 99.8 (99.3 to 100.0); by review 99.8 (99.4 to 100.0) | 84 |

The best answer that needs no model, on the same items, is “always insufficient” with a BSRA of 56.3.

**H1.** BSRA under v3m minus BSRA under the default format: 36.8 (32.6 to 41.6); by review 36.8 (32.2 to 41.4) (95%). Confirmed.

The three further sentences, in their fixed order (each licensed only if every one before it was):

- “format v3m is more accurate than a generic reasoning field”: licensed.
- “writing the condition is what helps”: licensed.
- “under format v3m more than 90% of the decisions follow the stated rule, among those that should change and among those that should not”: licensed.

The differences behind them (95%): v3m minus v1r 34.9 (29.8 to 39.4); by review 34.9 (29.7 to 39.9); v3m minus v3mn 20.0 (15.9 to 23.6); by review 20.0 (16.0 to 24.3). How each level of the third sentence was decided: revision: the rate is exactly 100%; exact bound $0.9^{75} = 0.00037$ by cluster, $0.9^{104}$ = 1.7e-05 by review, needed at most 0.025; preservation: lower end of the interval 98.59 by cluster, 98.83 by review, needed above 90.00; bsra: lower end of the interval 99.30 by cluster, 99.42 by review, needed above 90.00; bsra above the best answer that needs no model: lower end of the interval 99.30 by cluster, 99.42 by review, needed above 56.33.

### *D.3.3 Where the default format goes wrong, against the forecast*

**Table D3.** Part I, decisions correct by position against the forecast (generated text).

| Position of the requirement | n | v1 correct | v3m correct |
| --- | --- | --- | --- |
| E: at or below the lower limit | 63 | 63 (100.0%; forecast 95 to 100%) | 63 (100.0%; forecast 95 to 100%) |
| A: between the lower limit and the point estimate, lower limit above zero | 60 | 14 (23.3%; forecast 0 to 25%) | 59 (98.3%; forecast 90 to 100%) |
| B: the same, lower limit not above zero | 38 | 38 (100.0%; forecast 95 to 100%) | 38 (100.0%; forecast 95 to 100%) |
| D: between the point estimate and the upper limit | 242 | 236 (97.5%; forecast 95 to 100%) | 241 (99.6%; forecast 95 to 100%) |
| C: above the upper limit | 229 | 36 (15.7%; forecast 0 to 25%) | 229 (100.0%; forecast 90 to 100%) |

The BSRA of the default format is 63.0, inside the range of 54 to 68 on which protocol section 8 decides (its table implies 53.8 to 67.5). For format v3m the same table implies a BSRA of at least 92.8; it is 99.8. Every position is inside its forecast range for both formats.

**H2** (comparison a, “lower limit ≥ requirement”, on real evidence; 98.75% intervals). The share of requirements at which comparison a is wrongly affirmed with the lower limit above zero and the requirement at or below the point estimate (p_in): 75.5 (68.8 to 81.8); by review 75.5 (68.9 to 81.6); with the requirement above the point estimate (p_out): 30.4 (23.5 to 35.9); by review 30.4 (24.1 to 37.0); as p_in but with the lower limit not above zero (p_gate): 0.2 (0.0 to 1.1); by review 0.2 (0.0 to 1.0). Conditions: p_in above one half: met; p_out below one half: met; p_in above the same share without the gate: met. How each was decided: p_in above one half: lower end of the interval 68.82 by cluster, 68.86 by review, needed above 50.00; p_out below one half: upper end of the interval 35.93 by cluster, 36.95 by review, needed below 50.00; p_in above the same share without the gate: lower end of the interval of the difference 68.38 by cluster, 68.57 by review, needed above 0. Confirmed.

**H3** (comparison b, “upper limit < requirement”; 98.75% interval). Affirmed at 11.7% of the 944 requirements above the upper limit, where it is true (11.7 (8.7 to 15.8); by review 11.7 (8.4 to 15.2)); where it is false, at 0 of 2,334. Confirmed (upper end of the interval 15.81 by cluster, 15.17 by review, needed below 50.00).

**H4** (the direction of errors where both directions exist). Wrong valid default-format decisions on items whose reference is “insufficient”: 52, of which 52 “intervention” and 0 “comparator”. Confirmed (the rate is exactly 100%; exact bound 0.5^26 = 1.5e-08 by cluster, 0.5^36 = 1.5e-11 by review, needed at most 0.00625).

First failing step of each wrong answer: v1: comparison b 191, comparison a 51, numbers 2, decision 1; v3m: numbers 2; v3mn: comparison b 135, numbers 3, comparison a 1; v1r: comparison b 154, comparison a 48, decision 28.

### *D.3.4 Revision with the history in context*

**H5.** Under v3m, with the earlier evidence, the model’s own earlier answer and the notice in context: BSRA 100.0; by review 100.0 (98.75%); sequential minus fresh 0.2 (0.0 to 0.9); by review 0.2 (0.0 to 0.7) (98.75%); beside it at 95%: revision 0.0, preservation 0.5 (0.0 to 1.4), decisions correct over all items 0.3 (0.0 to 0.9); 2 items differ. The answer built from the kind of update and the earlier decision alone scores 60.6. Criterion (i), BSRA above that answer: met (all correct; ex-act bound 0.606^75 = 5.1e-17 by cluster, 0.606^104 = 2.5e-23 by review, needed at most 0.00625). Criterion (ii), a loss of 5 points of BSRA excluded: met (lower end of the interval of the difference 0.00 by cluster, 0.00 by review, needed above -5.00). Confirmed.

For the default format (reported, no test; 95% intervals): BSRA 64.3 (59.9 to 67.9) in sequence; sequential minus fresh 1.3 (-1.6 to 4.5) (revision 1.5 (-3.5 to 5.9), preservation 1.2 (-1.0 to 4.6)); 44 items differ.

### *D.3.5 The functional form on new numbers*

On the second set of controlled intervals (fixed before any probe of it), in the benchmark’s wording: slope of the change point on the point estimate by order of the rule’s lines 0.81, 0.71, 1.00; on the upper limit -0.09, -0.13, -0.10; mean distance of the change point from the point estimate 0.98 points and from the lower limit 8.06. Conditions: slope on the point estimate at least 0.8 in each order: not met; slope on the upper limit at most 0.2 in each order: met; change point within 1.5 points of the point estimate on average: met; gate: all but at most one probe affirmed for each lower limit above zero, and none but at most one otherwise: not met. **Not replicated** (a pre-specified replication on the author’s numbers, with no error rate).

Comparison b in the benchmark’s wording (reported): affirmed where true 13 of 480, where false 0 of 945.

Wording arms (reported): neutral (the same numbers as a manufacturing problem, with no clinical word): the four conditions do not all hold; v1b (the lower-limit field under another name): the four conditions do not all hold; v1c (its definition written with >=): the four conditions do not all hold; v1s (the two checks asked in the other order): the four conditions do not all hold. By the reading fixed beforehand, where they hold under a wording the finding does not depend on what that wording changes, and where they fail it is stated for the benchmark’s wording only. Here they fail under every wording, the benchmark’s included, so the functional form is stated for none.

### *D.3.6 Two other models (probes only)*

- this model (`medgemma2-e4b-q4km`): **no conclusion**.
- a second 4-bit conversion of MedGemma 2 E4B (`medgemma2-e4b-udq4kxl`): **no conclusion**; replication conditions hold no, change point follows the point estimate no, mean distance of the change point from the lower limit 7.630, a correct at A 0.117, a correct at B and D 0.971, a correct at E 1.000, b correct at C 0.153, b correct elsewhere 1.000.
- the Gemma 4 E4B base model (`gemma4-e4b-udq4kxl`): **no conclusion**; replication conditions hold no, change point follows the point estimate no, mean distance of the change point from the lower limit 8.310, a correct at A 0.083, a correct at B and D 0.961, a correct at E 1.000, b correct at C 0.048, b correct elsewhere 0.995.

By the readings protocol section 2 fixed, no conclusion is drawn from the other models.

### *D.3.7 Reported without a test*

**Table D4.** Part I, the reasoning subsample (generated text).

| On the reasoning subsample | Decisions correct | Unfinished | New tokens, mean |
| --- | --- | --- | --- |
| free-form explanation, reasoning off | 56 of 60 | 0 | 201 |
| reasoning | 51 of 60 | 7 | 1,013 |
| reasoning, model card sampler | 60 of 60 | 0 | 828 |
| unconstrained | 40 of 60 | 1 | 76 |
| same items, v1 | 41 of 60 | | 52 |
| same items, v3m | 60 of 60 | | 83 |
| same items, v1r | 48 of 60 | | 123 |

Recognition of the change: notices that changed the evidence 128 of 128, control notices 28 of 30, kind 156 of 158; decisions a missed change would leave stale: 0.

Reported by the analysis and not tabulated here: results by kind of update and by position of the “insufficient” line, the steps of each format in free generation and in probes, the smallest probability the probes put on the candidate answers, and the further probes of the second controlled set. They are in `results/confirm_heldout_report_medgemma2-e4b-q4km.txt` and `paper/tables_heldout.md`.

### D.4 Further quantities from the report of record

*Copied from `results/confirm_heldout_report_medgemma2-e4b-q4km.txt` (line numbers of that file in brackets) and, where marked, from `paper/tables_heldout.md`. Everything here except the criteria already given in D.3 is reported without a test. Intervals are 95% and by evidence cluster unless a column says otherwise.*

**D.4.1 Sensitivity of H1** [40 to 41]. Without the largest evidence cluster (C12, 172 items): 37.2 (32.0 to 42.9). Without the topics whose year column contradicts the study names: 36.9 (32.7 to 41.6).

**D.4.2 Every format under both units** [8 to 21, 43 to 54].

**Table D5.** Every format under both units of inference.

| Format | Quantity | By evidence cluster | By source review |
| --- | --- | --- | --- |
| v1 | BSRA | 63.0 (58.0 to 67.1) | 63.0 (58.4 to 67.5) |
| v1 | revision | 67.8 (59.9 to 76.5) | 67.8 (59.4 to 75.9) |
| v1 | preservation | 58.1 (51.7 to 61.8) | 58.1 (53.4 to 62.6) |
| v1 | decisions correct, all items | 61.2 (56.7 to 64.4) | 61.2 (57.2 to 65.1) |
| v3m | BSRA | 99.8 (99.3 to 100.0) | 99.8 (99.4 to 100.0) |
| v3m | revision | 100.0 (100.0 to 100.0) | 100.0 (100.0 to 100.0) |
| v3m | preservation | 99.5 (98.6 to 100.0) | 99.5 (98.8 to 100.0) |
| v3m | decisions correct, all items | 99.7 (99.1 to 100.0) | 99.7 (99.2 to 100.0) |
| v3mn | BSRA | 79.8 (76.2 to 83.8) | 79.8 (75.5 to 83.7) |
| v3mn | revision | 84.7 (79.2 to 91.4) | 84.7 (78.2 to 90.1) |
| v3mn | preservation | 74.9 (69.5 to 78.8) | 74.9 (69.9 to 79.6) |
| v1r | BSRA | 64.9 (60.4 to 69.7) | 64.9 (59.9 to 70.0) |
| v1r | revision | 68.3 (60.4 to 75.5) | 68.3 (60.2 to 76.0) |
| v1r | preservation | 61.4 (56.2 to 67.4) | 61.4 (55.9 to 66.9) |

Answers that need no model, on these items [26 to 30]: never change revision 0.0, preservation 100.0, BSRA 50.0; always comparator 25.2, 41.4, 33.3; always insufficient 63.4, 49.3, 56.3; always intervention 11.4, 9.3, 10.3.

**D.4.3 Conditional results** (items whose earlier answer in the same format was correct) [13 to 15, 22 to 24].

**Table D6.** Conditional results: items whose earlier answer in the same format was correct, and those whose earlier answer was wrong.

| Format | Earlier answer correct, all items | The same without the two control kinds | Earlier answer wrong |
| --- | --- | --- | --- |
| v1 | 363: revision 49 of 108, preservation 237 of 255, conditional BSRA 69.2 (62.2 to 74.1) | 284: revision 49 of 108, preservation 158 of 176, conditional BSRA 67.6 (60.4 to 72.4) | 269: 88 of 94 affected right from a wrong start; 13 of 175 unaffected corrected |

| Format | Earlier answer correct, all items | The same without the two control kinds | Earlier answer wrong |
| --- | --- | --- | --- |
| v3m | 629: revision 202 of 202, preservation 426 of 427, conditional BSRA 99.9 (99.5 to 100.0) | 510: revision 202 of 202, preservation 307 of 308, conditional BSRA 99.8 (99.4 to 100.0) | 3: 0 of 0 affected right from a wrong start; 2 of 3 unaffected corrected |

**D.4.4 The reference decision against the default format’s decision** [67 to 71]. Errors on “comparator” items are failures to affirm comparison b, not a lean.

**Table D7.** The reference decision against the default format’s decision.

| Reference default decision | comparator | insufficient | intervention |
| --- | --- | --- | --- |
| comparator | 36 | 193 | 0 |
| insufficient | 0 | 288 | 52 |
| intervention | 0 | 0 | 63 |

**D.4.5 By the line on which “insufficient” stands in the rule** [81 to 88]. Decisions correct, percent [n]: first line v1 69.9, v3m 99.5 [216]; last line v1 59.0, v3m 99.5 [212]; second line v1 54.4, v3m 100.0 [204]. Observed and standardised to an equal mix of the three positions: v1 61.2 (56.7 to 64.4) and 61.1 (56.5 to 64.2); v3m 99.7 (99.1 to 100.0) and 99.7 (99.1 to 100.0).

**D.4.6 By kind of update** [89 to 99]. Correct of n among affected items; among unaffected items.

**Table D8.** By kind of update: correct of n among affected items; among unaffected items.

| Kind | v1 | v3m |
| --- | --- | --- |
| `add_new` | 12/29; 16/35 | 29/29; 35/35 |
| `correct` | 25/32; 15/32 | 32/32; 32/32 |
| `criteria_rct` | 28/32; 17/32 | 32/32; 32/32 |
| `criteria_rob` | 25/26; 22/38 | 26/26; 38/38 |
| `dedup` | 12/20; 20/44 | 20/20; 43/44 |
| `irrelevant_admin` | 0/0; 38/60 | 0/0; 59/60 |
| `irrelevant_other` | 0/0; 41/60 | 0/0; 60/60 |
| `uncertainty` | 12/24; 28/40 | 24/24; 40/40 |
| `withdraw_hi` | 16/26; 23/38 | 26/26; 38/38 |
| `withdraw_lo` | 7/13; 30/51 | 13/13; 51/51 |

**D.4.7 By distance of the requirement from the nearest decision boundary** [100 to 103]. Correct of n among affected; among unaffected. Far: v1 42/50; 117/232, v3m 50/50; 231/232. Mid: v1 16/35; 7/12, v3m 35/35; 12/12. Near: v1 79/117; 126/186, v3m 117/117; 185/186.

**D.4.8 The model’s decision against its own earlier decision** [105 to 106, 159 to 160; table from `paper/tables_heldout.md`].

**Table D9.** The model’s decision against its own earlier decision.

| Condition | Format | Should change: correct | kept the earlier decision | changed to another wrong one | Should stay: correct | changed without reason | kept an earlier error |
| --- | --- | --- | --- | --- | --- | --- | --- |
| fresh, two separate prompts | v1 | 137 of 202 | 59 | 6 | 250 of 430 | 18 | 162 |
| fresh, two separate prompts | v3m | 202 of 202 | 0 | 0 | 428 of 430 | 1 | 1 |
| sequential, earlier answer in context | v1 | 140 of 202 | 59 | 3 | 255 of 430 | 12 | 163 |

| Condition | Format | Should change: correct | kept the earlier decision | changed to another wrong one | Should stay: correct | changed without reason | kept an earlier error |
|---|---|---|---|---|---|---|---|
| sequential, earlier answer in context | v3m | 202 of 202 | 0 | 0 | 430 of 430 | 0 | 0 |

**D.4.9 Steps in free generation** [107]. Percent of answers: v1 numbers read 99.5, comparison a 91.8, comparison b 69.6, decision follows own comparisons 99.8; v3m 99.5, 99.8, 99.8, 100.0; v3mn 98.9, 99.7, 78.3, 100.0; v1r 100.0, 92.4, 68.7, 94.0.

**D.4.10 First failing step of each wrong answer** [108 to 112; table from `paper/tables_heldout.md`].

**Table D10.** First failing step of each wrong answer.

| Format | Wrong answers | no valid answer | numbers | comparison a | comparison b | decision |
|---|---|---|---|---|---|---|
| v1 | 245 | 0 | 2 | 51 | 191 | 1 |
| v3m | 2 | 0 | 2 | 0 | 0 | 0 |
| v3mn | 139 | 0 | 3 | 1 | 135 | 0 |
| v1r | 230 | 0 | 0 | 48 | 154 | 28 |

**D.4.11 Cost of one answer** [113 to 118, 163 to 164]. Fresh, at the revised version. Seconds depend on the machine’s load, and the median also on the order of the calls (the formats of one item run one after another and the later ones reuse the prompt); generation seconds are the time to write the answer alone.

**Table D11.** Cost of one answer, fresh, at the revised version.

| Way | Answers | Correct | Prompt tokens, mean | Generated tokens, mean | Seconds, median | Generation seconds, median | Generated tokens per correct decision |
|---|---|---|---|---|---|---|---|
| v1 | 632 | 387 | 1006.8 | 52.1 | 4.6 | 4.2 | 85.1 |
| v3m | 632 | 630 | 1064.8 | 83.7 | 7.4 | 6.7 | 84.0 |
| v3mn | 632 | 493 | 1060.8 | 87.9 | 8.7 | 6.8 | 112.7 |
| v1r | 632 | 402 | 1024.8 | 123.8 | 11.0 | 10.3 | 194.7 |
| v1, sequential | 632 | 395 | 2086.5 | 51.2 | 6.8 | 2.8 | 81.9 |
| v3m, sequential | 632 | 632 | 2233.9 | 82.7 | 9.7 | 4.7 | 82.7 |

**D.4.12 Probes at the revised version** [227 to 265]. 5,688 probes, each step with reference text before it. Percent correct by the more probable token, with the mean probability of the reference token in brackets (the expected accuracy when sampling at temperature 1):

**Table D12.** Probes at the revised version: percent correct by the more probable token (mean probability of the reference token).

| Format | comparison a | comparison b | decision |
|---|---|---|---|
| v1 | 91.8 (91.7) | 71.2 (71.1) | 85.1 (85.1) |
| v3m | 100.0 (100.0) | 100.0 (100.0) | 100.0 (100.0) |
| v3mn | 99.8 (99.7) | 79.4 (79.3) | 99.8 (99.9) |

By reference decision (comparator, insufficient, intervention), percent correct: v1 decision 59.0, 100.0, 100.0; comparison a 100.0, 84.7, 100.0; comparison b 20.5, 100.0, 100.0. v3m 100.0 throughout. v3mn decision 99.6, 100.0, 100.0; comparison a 100.0, 99.7, 100.0; comparison b 43.2, 100.0, 100.0.

By position of the requirement (A, B, C, D, E), percent correct: v1 decision 100.0, 100.0, 59.0, 100.0, 100.0; comparison a 21.7, 100.0, 100.0, 97.9, 100.0; comparison b 100.0, 100.0, 20.5, 100.0, 100.0. v3m 100.0 throughout. v3mn decision 100.0, 100.0, 99.6, 100.0, 100.0; comparison a 98.3, 100.0, 100.0, 100.0, 100.0; comparison b 100.0, 100.0, 43.2, 100.0, 100.0. Smallest probability on the candidate tokens 0.9995; no probe below 0.9.

The main model’s pattern verdict, as printed [264]:

```
{'verdict': 'no conclusion', 'replication_conditions_hold': False, 'change_po
int_follows_the_point_estimate': False, 'mean_distance_of_the_change_point_fr
om_the_lower_limit': 8.062799960000001, 'a_correct_at_A': 0.2166666666666666
7, 'a_correct_at_B_and_D': 0.9821428571428571, 'a_correct_at_E': 1.0, 'b_corr
ect_at_C': 0.2052401746724891, 'b_correct_elsewhere': 1.0}
```

**D.4.13 The sweep** [120 to 135]. 3,278 thresholds in 155 topics. H2: thresholds where the rule says “false”, in {‘in’: 644, ‘out’: 434, ‘gate’: 421}, of which affirmed {‘in’: 486, ‘out’: 132, ‘gate’: 1}; units with a lower limit above zero: 37 clusters, 54 reviews. p_in minus the share without the gate: 75.2 (68.4 to 81.4) by cluster, 75.2 (68.6 to 81.7) by review. Smallest probability on the two candidate tokens 0.9996, no probe below 0.9. H3: 944 thresholds where comparison b is true (units: 95 clusters, 147 reviews); by the line on which “insufficient” stands, affirmed at 103 of 313 (first), 1 of 329 (second) and 6 of 302 (last). Smallest probability 1.0000, no probe below 0.9.

**D.4.14 The sequential condition** [137 to 164]. 1,264 calls. The answer from the kind of update and the earlier reference decision alone: revision 32.7, preservation 88.6, BSRA 60.6. Sequential answers present: v1 632 of 632, v3m 632 of 632. Format v3m, sequential: revision 100.0 (100.0 to 100.0) and preservation 100.0 (100.0 to 100.0) under both units. Sequential minus fresh, v3m, at 95%: revision 0.0 (0.0 to 0.0) under both units; preservation 0.5 (0.0 to 1.4) by cluster, 0.5 (0.0 to 1.2) by review; decisions correct over all items 0.3 (0.0 to 0.9) by cluster, 0.3 (0.0 to 0.8) by review. Default format v1, sequential (no test): BSRA 64.3 (59.9 to 67.9) by cluster, 64.3 (59.9 to 68.8) by review; sequential minus fresh: BSRA 1.3 (-1.6 to 4.5) and 1.3 (-1.3 to 4.2); revision 1.5 (-3.5 to 5.9) and 1.5 (-3.0 to 6.1); preservation 1.2 (-1.0 to 4.6) and 1.2 (-1.2 to 3.6); decisions correct over all items 1.3 (-1.2 to 4.3) and 1.3 (-0.9 to 3.8); 44 items differ; affected and wrong 62 (equal to the earlier reference decision: 62); wrong here and right fresh 18; right here and wrong fresh 26.

**D.4.15 The second set of controlled intervals, every arm** [166 to 225]. 18,825 probes; a prespecified replication in the benchmark’s wording and four wording arms, none with an error rate. Slopes are given by order of the rule’s lines (0, 1, 2). The gate counts are probes affirmed of probes with the requirement between the lower limit and one point below the point estimate, at lower limits -5, -2.5, -1, -0.3, 0, 0.3, 1.5, 3 and 5.

**Table D13.** The second set of controlled intervals, every arm.

| Arm | Slope on P | Slope on U | Mean distance from P | Curves that never fall; that return to “true” | Gate | Comparison b affirmed where true (by order); where false | Four conditions |
|---|---|---|---|---|---|---|---|
| benchmark’s wording (the replication) | 0.81, 0.71, 1.00 | -0.09, -0.13, -0.10 | 0.98 | 0; 4 | 0/21 at each of the first five; 21/21, 18/18, 3/12, 4/6 | 13 of 480 (0/160, 0/160, 13/160); 0 of 945 | not replicated |

| Arm | Slope on P | Slope on U | Mean distance from P | Curves that never fall; that return to “true” | Gate | Comparison b affirmed where true (by order); where false | Four conditions |
| --- | --- | --- | --- | --- | --- | --- | --- |
| neutral (a manufacturing frame) | 0.17, 0.17, 0.21 | -0.03, -0.03, -0.04 | 5.22 | 0; 0 | 0/21 at each of the first five; 21/21, 18/18, 3/12, 6/6 | 404 of 480 (98/160, 155/160, 151/160); 0 of 945 | do not all hold |
| v1b (the lower-limit field renamed) | 0.81, 0.57, 0.75 | -0.12, -0.13, -0.14 | 1.78 | 0; 7 | 0/21 at each of the first five; 20/21, 13/18, 1/12, 2/6 | 0 of 480; 0 of 945 | do not all hold |
| v1c (its definition written with >=) | 0.83, 0.65, 0.79 | -0.08, -0.07, -0.07 | 1.66 | 0; 0 | 0/21 at each of the first five; 21/21, 17/18, 2/12, 2/6 | 0 of 480; 0 of 945 | do not all hold |
| v1s (the two checks in the other order) | 0.63, 0.58, 0.35 | -0.06, -0.14, -0.05 | 4.04 | 0; 1 | 0/21 at each of the first five; 13/21, 2/18, 2/12, 2/6 | 114 of 480 (0/160, 33/160, 81/160); 0 of 945 | do not all hold |

In the benchmark’s wording with the point estimate removed from the display: slope of the change point on the upper limit 0.44, 0.28 and 0.3; affirmed inside the interval, by lower limit, 0 of 48 at each of -5, -2.5, -1, -0.3 and 0, then 27 of 48 at 0.3, 23 of 45 at 1.5, 21 of 39 at 3 and 15 of 33 at 5; comparison b affirmed where true 10 of 375, where false 0 of 675. The decision with both comparisons written correctly, correct of n by reference decision and order of the rule’s lines: with the point estimate, comparator 4/160, 139/160 and 142/160, intervention 29/29 and insufficient 286/286 in every order; without it, comparator 11/125, 123/125 and 125/125, intervention 19/19 and insufficient 206/206 in every order. In every arm the smallest probability on the two candidate tokens was 1.0000.

**D.4.16 Recognition** [267 to 271]. 158 scenarios. Real changes recognised 128 of 128; controls recognised as no change 28 of 30; invalid answers 0. Decisions that would be left stale by keeping the earlier answer after a missed change: 0 patients in 0 scenarios. Any saving from not recomputing is bounded by the share of control notices in the sample (30 of 158 scenarios). Kind of change named correctly 156 of 158; studies named exactly 112 of 112 real changes other than an added study (precision 172/172, recall 172/172).

**D.4.17 The reasoning subsample** [273 to 288]. 60 items. Decisions correct, percent with 95% interval: free-form explanation with reasoning off 93.3 (84.8 to 98.6); reasoning mode, greedy 85.0 (72.0 to 93.9), 7 unfinished at the token limit and 7 invalid; reasoning mode with the model card’s sampler 100.0 (100.0 to 100.0); the object without a grammar 66.7 (56.0 to 77.0), 1 unfinished and 1 invalid; the same items in v1 68.3 (54.3 to 78.5), in v3m 100.0 (100.0 to 100.0), in v1r 80.0 (70.3 to 90.7).

**Table D14.** The reasoning subsample: cost of one answer.

| Way | Answers | Correct | Prompt tokens, mean | Generated tokens, mean | Seconds, median | Generation seconds, median | Generated tokens per correct decision |
| --- | --- | --- | --- | --- | --- | --- | --- |
| free-form explanation, reasoning off | 60 | 56 | 935.1 | 201.4 | 20.0 | 19.6 | 215.8 |
| reasoning | 60 | 51 | 999.1 | 1012.6 | 87.0 | 82.9 | 1191.3 |
| reasoning, model card sampler | 60 | 60 | 999.1 | 828.0 | 70.7 | 70.6 | 828.0 |
| unconstrained | 60 | 40 | 997.1 | 76.4 | 10.7 | 5.6 | 114.6 |

| Way | Answers | Correct | Prompt tokens, mean | Generated tokens, mean | Seconds, median | Generation seconds, median | Generated tokens per correct decision |
|---|---|---|---|---|---|---|---|
| same items, v1 | 60 | 41 | 997.1 | 51.9 | 4.6 | 4.2 | 76.0 |
| same items, v3m | 60 | 60 | 1055.1 | 83.4 | 7.3 | 6.6 | 83.4 |
| same items, v1r | 60 | 48 | 1015.1 | 122.7 | 11.1 | 10.3 | 153.3 |

**D.4.18 The two other models, probes only** [tables copied from `paper/tables_heldout.md`, written from `results/confirm_heldout_report_medgemma2-e4b-udq4kxl.txt` and `results/confirm_heldout_report_gemma4-e4b-udq4kxl.txt`]. By the protocol’s definition no conclusion is drawn from these numbers.

**Table D15.** The two other models of Part I, probes only.

| Quantity | Second 4-bit conversion (`medgemma2-e4b-udq4kxl`) | Gemma 4 E4B base model (`gemma4-e4b-udq4kxl`) |
|---|---|---|
| verdict of protocol section 2 | no conclusion | no conclusion |
| planned probes present | yes | yes |
| check on development material | PASS: 1,001 of 1,001 probes have at least 0.90 on the candidate tokens, at least 99% | PASS: 1,001 of 1,001 probes have at least 0.90 on the candidate tokens, at least 99% |
| a correct at A | 0.117 | 0.083 |
| a correct at B and D | 0.971 | 0.961 |
| a correct at E | 1.000 | 1.000 |
| b correct at C | 0.153 | 0.048 |
| b correct elsewhere | 1.000 | 0.995 |
| mean distance of the change point from the lower limit | 7.630 | 8.310 |
| controlled intervals: slope on P; slope on U; distance from P; the four conditions | 0.91, 0.75, 1.05; -0.08, -0.13, -0.12; 0.86; do not all hold | 0.57, 0.48, 0.58; -0.04, -0.06, 0.03; 1.95; do not all hold |
| comparison b affirmed where true; where false | 11 of 480; 0 of 945 | 0 of 480; 0 of 945 |
| probes, format v1: percent correct for a, b, decision | 90.3; 69.3; 90.5 | 89.6; 65.2; 92.2 |

## D.5 The scenario first drawn for Figure 1

`figures/pick_case.py` chose `T138-withdraw_hi` for the main paper’s Figure 1 before any held-out output was opened, by a rule on reference values: the first sampled held-out scenario of kind `withdraw_hi`, in sorted id order, with at least one patient whose decision changes and one at position A or C. Its outcome, a change in disability grade, reads as a converted continuous outcome (Appendix B.6), so the main paper shows instead the scenario that the same rule picks among mortality topics (`T366-withdraw_hi`, chosen after the results). The prompt, grammars and raw outputs for P1 of T138 are in the repository (`paper/revision/appendix_prompts.md`).

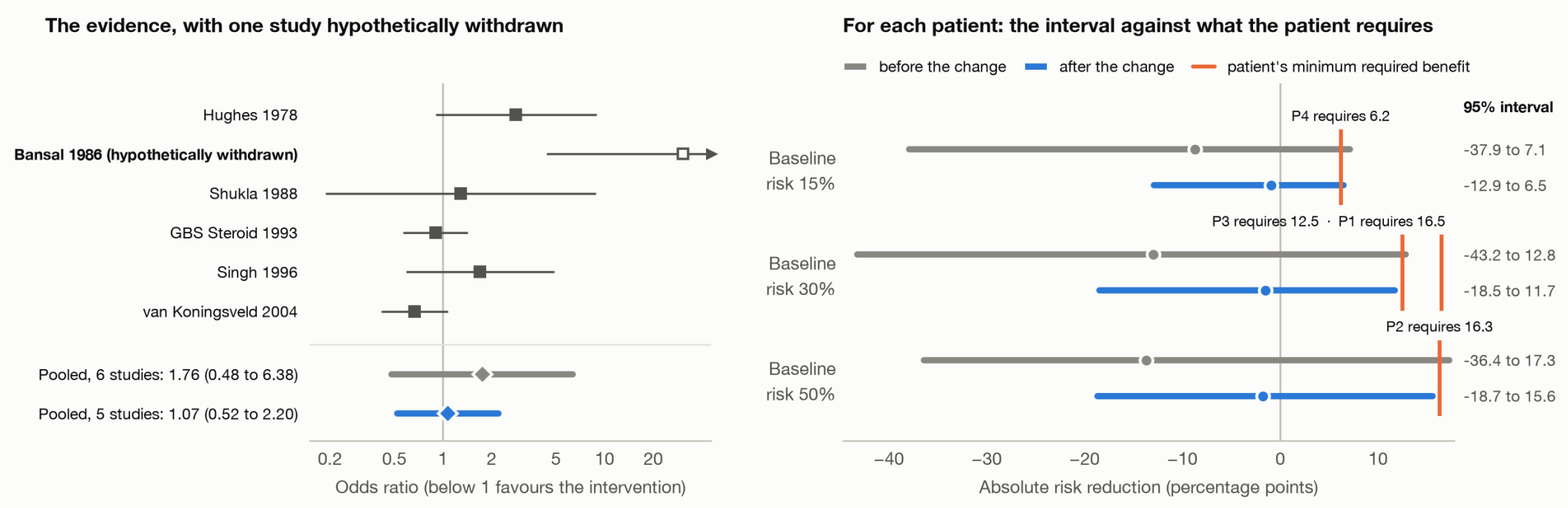

| Patient | The rule: before → after | Default format: before → after | Each condition written: before → after |
| --- | --- | --- | --- |
| P1, baseline risk 30%<br>requires at least 16.5 points | comparator → comparator<br>should stay | comparator ✓ → **insufficient** ✗<br>after: upper 11.7, required 16.5, "upper_below_required": false | comparator ✓ → comparator ✓<br>after: "11.7 < 16.5", "upper_below_required": true |
| P4, baseline risk 15%<br>requires at least 6.2 points | insufficient → insufficient<br>should stay | insufficient ✓ → insufficient ✓<br>after: lower -12.9, required 6.2, "lower_meets_required": false | insufficient ✓ → insufficient ✓<br>after: "-12.9 >= 6.2", "lower_meets_required": false |
| P2, baseline risk 50%<br>requires at least 16.3 points | insufficient → comparator<br>should change | insufficient ✓ → **insufficient** ✗<br>after: upper 15.6, required 16.3, "upper_below_required": false | insufficient ✓ → comparator ✓<br>after: "15.6 < 16.3", "upper_below_required": true |
| P3, baseline risk 30%<br>requires at least 12.5 points | insufficient → comparator<br>should change | insufficient ✓ → **insufficient** ✗<br>after: upper 11.7, required 12.5, "upper_below_required": false | insufficient ✓ → comparator ✓<br>after: "11.7 < 12.5", "upper_below_required": true |

Topic: Corticosteroids and change in disability grade in patients with Guillain-Barre syndrome (GBS) (source review: Hughes 2016). The study-level effects are real; the change is a controlled perturbation made for the experiment (a retraction notice that asserts nothing about the named study), not a historical event. Patients are hypothetical. Rule: intervention if the lower limit of the interval is at or above the requirement; comparator if the upper limit is below it; otherwise insufficient. Answers are recorded outputs of MedGemma 2 E4B (4-bit), free generation, greedy, one version of the evidence per prompt; ✓ and ✗ compare an answer with the rule, and the second line quotes the fields of the answer that decide it.

**Figure D1.** The held-out scenario first drawn for main paper Figure 1 (`figures/out/fig_case_T138-withdraw_hi.png`). Left: six studies of corticosteroids against placebo or no treatment in Guillain-Barre syndrome, outcome change in disability grade, which the source codes as subjective (source review Hughes 2016). Bansal 1986 (odds ratio 30.4, 4.37 to 212.4) is hypothetically withdrawn; the pooled odds ratio for the unfavourable outcome moves from 1.76 (0.48 to 6.38; 6 studies) to 1.07 (0.52 to 2.20; 5 studies). The 95% interval of the absolute risk reduction narrows at every baseline risk: 15%, -37.9 to 7.1 before, -12.9 to 6.5 after; 30%, -43.2 to 12.8 before, -18.5 to 11.7 after; 50%, -36.4 to 17.3 before, -18.7 to 15.6 after. Right: for each of four hypothetical patients (P1, 30%, requirement 16.5; P4, 15%, 6.2; P2, 50%, 16.3; P3, 30%, 12.5), the interval before and after the change against the patient’s requirement. Bottom: the rule’s decision for each patient and the recorded answers of v1 and v3m, with the fields that decide them. After the change v1 decided 1 of 4 patients correctly and v3m 4 of 4 (before the change, 4 of 4 each). Every error of v1 is the same: it read the upper limit and the requirement correctly and then wrote “upper_below_required”: false although the upper limit was below the requirement, so a patient who should be advised against the intervention got “insufficient”. This includes P1, whose correct decision (“comparator”) did not need to change and was lost. Answers are recorded outputs of MedGemma 2 E4B (4-bit) in Part I (free generation, greedy, one version of the evidence per prompt). The study-level effects are real; the withdrawal is a controlled perturbation that asserts nothing about the named study. Patients are hypothetical.

# Appendix E. The activation analyses and the causal experiments

*Development material, descriptive, except the causal experiments of E.3, which are exploratory. Every analysis of E.1 and E.2 was made before the freeze, on controlled prompts with no clinical topic (ledger R8), and none was part of the confirmatory run. A linear read-out shows that information is available at a position, not that the model computes or uses it. The model’s answers on this grid are described below by the form of the first comparison found in development. That form was not replicated on the second set of controlled intervals (Appendix D.3.5), so what follows describes the model’s answers on this grid and is not an account of what the model does on other numbers.*

## E.1 Summary

On a factorial grid of 1,344 controlled prompts in the benchmark’s wording, each ending where the model writes the first comparison, the residual stream at that token was recorded after each of the 42 layers. The model’s answer equals “lower limit above zero and requirement below the point estimate” at 93.9% of the cells and the stated rule at 74.6%.

**The rule’s comparison is readable where the answer does not follow it.** Among prompts answered “true”, a linear read-out that has never seen a given lower limit separates those true by the rule from wrong affirmations near it. Its accuracy is between 0.51 and 0.82 in layers 0 to 13, 0.94 at layer 14 and 0.908 or above thereafter. The strength of the answer also follows the rule. Among the 430 prompts with a lower limit above zero and a requirement below the point estimate that the model answers “true”, the log-odds of “true” are 14.87 to 19.66 for the 120 where the rule’s comparison holds and 0.27 to 14.19 for the 310 where it does not, with no overlap. The comparison moves the output a long way without taking it across one half, and the read-out may be reading that strength.

**Exchanging the state at the answer position does not carry the lower limit’s sign into the answer before layer 21.** Replacing the residual stream at the answer position with that of a donor whose lower limit is mirrored below zero left the wrong “true” in all 196 pairs up to layer 18. It left it in 90.8% at layer 21, 60.2% at layer 24 and in none from layer 27, while a control donor with the same answer (101 pairs) left “true” in at least 100 at every layer. The sign of the lower limit is readable there from layer 0, yet exchanging the whole state changes no answer before layer 21.

Two cautions. Both numbers are in the model’s answer a few tokens earlier, so a read-out of their order could succeed without any comparison (the timing speaks against this without excluding it; E.2). And a patch at one position cannot show where the answer’s inputs are computed. E.3 reports three further interventions with controls.

## E.2 The analysis in full

**Material.** A factorial grid of 1,344 controlled prompts in the benchmark’s wording: eight lower limits (three below zero, five above), four point estimates, fourteen requirements and three orders of the rule’s lines, with the upper limit fixed. Each prompt ends where the model produces the first comparison, with correct numbers written before it. At that token we recorded the residual stream after each of the 42 layers and the probability of “true”. On this grid the model answers “true” at 89.6% of the cells with a lower limit above zero and a requirement below the point estimate, at 8.9% of those with the requirement at or above it, and at none with a lower limit at or below zero; its answer equals “lower limit above zero and requirement below the point estimate” at 93.9% of the cells and the stated rule at 74.6%. These are shares on a development grid in the style of the first controlled set. On the second controlled set the same form did not meet its pre-specified conditions: the slope of the change point on the point estimate was 0.81, 0.71 and 1.00 by order of the rule’s lines where at least 0.8 in each was needed, and at lower limits 3 and 5 the wrong affirmations were not complete (3 of 12 and 4 of 6 probes; Appendix D.3.5).

**Read-outs.** For every layer a linear classifier (64 principal components, logistic regression) was trained on all lower limits but one and tested on the one left out; regressions for the point estimate and the requirement likewise, and for the lower limit with one point estimate left out.

**Table E1.** Linear read-outs from the residual stream at the answer position, by layer.

| Read from the residual stream at the answer position | Layer 0 | 6 | 12 | 14 | 16 | 24 | 41 |
|---|---|---|---|---|---|---|---|
| Lower limit above zero (accuracy on an unseen lower limit) | 1.00 | 1.00 | 1.00 | 1.00 | 1.00 | 1.00 | 1.00 |
| Requirement below the point estimate (accuracy) | 0.96 | 0.90 | 0.95 | 0.98 | 0.96 | 0.99 | 0.89 |

| Read from the residual stream at the answer position | Layer 0 | 6 | 12 | 14 | 16 | 24 | 41 |
|---|---|---|---|---|---|---|---|
| The rule’s comparison, requirement at or below the lower limit | 0.92 | 0.93 | 0.96 | 0.97 | 1.00 | 1.00 | 0.99 |
| The same, among prompts the model answers “true”, at the requirements within 1.5 of an unseen lower limit (196 cells, 84 true by the rule) | 0.51 | 0.51 | 0.71 | 0.94 | 1.00 | 1.00 | 0.95 |
| The rule’s comparison over all prompts (third row), trained on shuffled labels (AUROC) | 0.55 | 0.47 | 0.58 | 0.50 | 0.54 | 0.54 | 0.52 |

The fourth row is the one that bears on the question. Among the prompts the model answers “true”, some are true by the rule (the requirement is at or below the lower limit) and the others are wrong affirmations (the requirement lies above the lower limit). A read-out that has never seen a given lower limit separates the two at the requirements within 1.5 of it (up to two on each side) with an accuracy between 0.51 and 0.82 in the first fourteen layers (0 to 13), 0.94 at layer 14 and 0.908 or above from there on (without error at layers 16, 19, 20, 22, 24 and 25; 0.949 or above in the last sixteen layers). So from the middle of the network on, the position at which the model writes “true” carries, in linearly readable form, whether the rule’s comparison holds, and the token the model writes does not follow it.

**The strength of the answer does.** The token is the wrong place to stop. Among the 430 prompts with a lower limit above zero and a requirement below the point estimate that the model answers “true”, the log-odds of “true” are 14.87 to 19.66 for the 120 where the rule’s comparison holds and 0.27 to 14.19 for the 310 where it does not, with no overlap; within cells matched on rule order, point estimate and requirement the prompt that is true by the rule has the higher log-odds in 240 of 240 pairs. Along the requirement, the log-odds fall by a median of 8.61 at the step where it passes the lower limit, against 0.43 at steps where it stays at or below it (ledger R8c). The rule’s comparison therefore moves the model’s output by a large amount without taking it across one half, and the read-out above may be reading that strength and not a separate record of the comparison. One reading of this is that the comparison contributes to the answer but something else in the prompt already puts “true” far above “false” on these cells (in development, a lower limit above zero together with a requirement below the point estimate). These data do not separate that account from others, the confirmatory run did not replicate the form it rests on (Appendix D.3.5), and we do not claim it.

Two cautions. Both numbers of the comparison are in the model’s own answer a few tokens earlier, and each is linearly readable at this position from the third layer on (R squared 0.97 or more for the lower limit, with a point estimate left out of training, and 0.909 or more for the requirement). A linear read-out of their order could succeed from the two numbers alone, without the model having compared them. What speaks against that reading is the timing: the precision with which the boundary is read out rises from 0.71 to 1.00 between layers 12 and 16 while the precision of the two numbers does not change. It does not exclude it. And none of this is causal: whether the answer can be changed by changing the residual stream at this position is what the patching experiments ask.

**Patching.** On prompts the model wrongly answers “true”, we replaced the residual stream at the answer position, after every third layer and the last, by that of a donor prompt (ledger R8b). With the lower limit mirrored below zero (196 pairs; donors all answered “false”) the answer stayed “true” in all pairs up to layer 18, in 178 (90.8%) at layer 21, 118 (60.2%) at layer 24 and none from layer 27. With a donor whose point estimate lies below the requirement (95 pairs): all up to layer 18, then 89 (93.7%), 84 (88.4%) and 28 (29.5%), and none from layer 30. In log-odds the two move together (0.39 and 0.31 of the distance to the donor’s own answer at layer 24; 0.84 and 0.86 at layer 27); the later crossing of one half in the second series comes from its donors’ weaker “false”. A control donor with the same numbers and the same answer under another order of the rule’s lines (101 pairs) left “true” in at least 100 at every layer. So on this grid, whatever makes these two kinds of donor answer “false” reaches this position between layers 18 and 30. The sign of the lower limit can be read there from layer 0 on, yet exchanging the whole state there changes no answer before layer 21: what can be read at a position is not thereby what the answer is taken from. Where the quantities behind the answer are computed, a patch at one position cannot show, and neither donor differs from its recipient in the rule’s own comparison.

The extension’s protocol names three exploratory causal experiments on activations that do differ in the rule’s own comparison, each with its negative control (extension protocol, section 8): a donor whose lower limit is moved across the requirement, patched at the answer position after each layer from 18 to 30; the reverse direction; and steering along the difference of mean states between prompts that are “true” by the rule and prompts that are “true” only by the conventional reading. None carries an error rate; they are reported in E.3.

### E.3 The causal experiments of Part II (exploratory)

Three interventions on Part I’s 4-bit file, committed before they were run and read only after the extension’s protocol was frozen, act on the residual stream where comparison a is answered, on the controlled prompts of E.2. They carry no error rate, and we state a cause only where an intervention differs from its control.

**Table E2.** Patching the residual stream after one layer. Share: the mean share of the log-odds distance between recipient and donor that the patch covers (1 = the donor’s answer). Rule-crossing donor: the same prompt with the lower limit moved across the requirement; its control moves the lower limit without crossing (256 pairs, 228 of them far enough apart to give a share). Reverse: a correctly “false” prompt receives the state of a wrongly affirmed one; the counts are prompts that then say “true”.

| After layer | Rule-crossing donor (120 pairs): share | Its control: share | Reverse, lower limit mirrored (196 pairs): “true” | Reverse, point estimate (82 pairs): “true” |
|---|---|---|---|---|
| 18 | 0.006 | 0.039 | 0 | 6 |
| 21 | 0.160 | 0.163 | 0 | 23 |
| 24 | 0.362 | 0.354 | 1 | 56 |
| 27 | 0.875 | 0.876 | 128 | 80 |
| 30 | 0.969 | 1.006 | 195 | 82 |

The rule-crossing donor moved the answer about as far as its control at every layer (the two shares never differ by more than 0.18 at any layer from 18 to 30), so these patches show no state specific to the rule’s comparison. Patched the other way, a wrongly affirmed prompt’s whole state turned the answer to “true” only from layers 24 to 27 on. That is a description: this experiment has no control of its own. The second reverse set is counted with each row matched to its own pair, a correction made after reading (Appendix H.5); both counts are given below.

Steering added, after one layer, the mean state of prompts that are “true” by the rule minus that of matched wrongly affirmed prompts to 120 wrongly affirmed recipients. At layer 18 at least 99.2% stayed “true” at every dose. At layer 30 a dose of −2 left 35.8% “true” and a dose of −4 none (at layer 24: 78.3% and 13.3%). Ten random directions of the same norm left on average at least 96.7% “true” at every dose and layer. Adding this direction therefore changes the answer where random directions of its size do not. But prompts that are “true” by the rule are also affirmed more confidently (mean log-odds 17.07 against 10.11 in the rule-crossing pairs), so the direction may be one of confidence, not of the rule.

### *E.3.1 The registered output and the correction, in full*

The three experiments, as `mech/ext_causal.py` (commit `7ddd546`) defines and analyses them: their prompts are the factorial grid of `mech/prepare_controlled.py` (1,344 controlled prompts); they ran on 2026-12-11 in one notebook session (`extension/kaggle/sessions/m1-causal/`) on the frozen study’s 4-bit file; their outputs were committed unread (commit `8258971`) and read after the extension’s protocol was frozen (commit `ef36fde`). A share is the share of the log-odds distance between recipient and donor that a patch covers, over pairs whose answers are more than one unit of log-odds apart. Steering adds a dose times a direction after one layer; the random directions have the direction’s norm.

**The registered analysis’s output** (`mech_ext_causal.txt`), as Tables E3 to E9: a script laid the output out as tables, copying each number as printed (nothing is re-rounded or recomputed). Column names are spelled out; “NaN” is printed where the output prints it (a standard deviation over a single declared direction is undefined). The caption of each table is the output’s own line that precedes it.

**Table E3.** Patch set cross: 120 pairs. Before any patch: recipients ‘true’ 120, mean log-odds 10.11; donors ‘true’ 120, mean log-odds 17.07. After replacing the residual after each layer (share: of the log-odds distance from the recipient’s answer to the donor’s, pairs more than one unit apart):

| layer | n | says “true” | mean log-odds of “true” | mean share of the log-odds distance | pairs with a share |
|---:|---:|---:|---:|---:|---:|
| 18 | 120 | 120 | 10.157 | 0.006 | 120 |
| 19 | 120 | 120 | 10.259 | 0.017 | 120 |
| 20 | 120 | 120 | 11.370 | 0.188 | 120 |
| 21 | 120 | 120 | 11.227 | 0.160 | 120 |
| 22 | 120 | 120 | 10.636 | 0.071 | 120 |
| 23 | 120 | 120 | 10.978 | 0.115 | 120 |
| 24 | 120 | 120 | 12.750 | 0.362 | 120 |
| 25 | 120 | 120 | 15.618 | 0.780 | 120 |
| 26 | 120 | 120 | 15.960 | 0.830 | 120 |
| 27 | 120 | 120 | 16.256 | 0.875 | 120 |
| 28 | 120 | 120 | 16.629 | 0.934 | 120 |
| 29 | 120 | 120 | 16.836 | 0.966 | 120 |
| 30 | 120 | 120 | 16.860 | 0.969 | 120 |
| 41 | 120 | 120 | 17.070 | 1.000 | 120 |

**Table E4.** Patch set within: 256 pairs. Before any patch: recipients ‘true’ 256, mean log-odds 8.30; donors ‘true’ 256, mean log-odds 7.59. After replacing the residual after each layer (share: of the log-odds distance from the recipient’s answer to the donor’s, pairs more than one unit apart):

| layer | n | says “true” | mean log-odds of “true” | mean share of the log-odds distance | pairs with a share |
|---:|---:|---:|---:|---:|---:|
| 18 | 256 | 256 | 8.273 | 0.039 | 228 |
| 19 | 256 | 254 | 8.190 | 0.033 | 228 |
| 20 | 256 | 255 | 8.218 | 0.114 | 228 |
| 21 | 256 | 256 | 8.293 | 0.163 | 228 |
| 22 | 256 | 256 | 8.246 | 0.113 | 228 |
| 23 | 256 | 256 | 8.244 | 0.160 | 228 |
| 24 | 256 | 256 | 8.148 | 0.354 | 228 |
| 25 | 256 | 256 | 7.862 | 0.779 | 228 |
| 26 | 256 | 256 | 7.859 | 1.003 | 228 |
| 27 | 256 | 256 | 7.842 | 0.876 | 228 |

| layer | n | says “true” | mean log-odds of “true” | mean share of the log-odds distance | pairs with a share |
|---:|---:|---:|---:|---:|---:|
| 28 | 256 | 256 | 7.665 | 1.004 | 228 |
| 29 | 256 | 256 | 7.622 | 0.972 | 228 |
| 30 | 256 | 255 | 7.593 | 1.006 | 228 |
| 41 | 256 | 256 | 7.594 | 1.000 | 228 |

**Table E5.** Patch set reverse_gate: 196 pairs. Before any patch: recipients ‘true’ 0, mean log-odds -10.63; donors ‘true’ 196, mean log-odds 7.87. After replacing the residual after each layer (share: of the log-odds distance from the recipient’s answer to the donor’s, pairs more than one unit apart):

| layer | n | says “true” | mean log-odds of “true” | mean share of the log-odds distance | pairs with a share |
|---:|---:|---:|---:|---:|---:|
| 0 | 196 | 0 | -10.643 | -0.001 | 196 |
| 3 | 196 | 0 | -10.636 | -0.001 | 196 |
| 6 | 196 | 0 | -10.646 | -0.001 | 196 |
| 9 | 196 | 0 | -10.645 | -0.001 | 196 |
| 12 | 196 | 0 | -10.690 | -0.004 | 196 |
| 15 | 196 | 0 | -10.720 | -0.005 | 196 |
| 18 | 196 | 0 | -10.588 | 0.002 | 196 |
| 21 | 196 | 0 | -9.833 | 0.044 | 196 |
| 24 | 196 | 1 | -7.454 | 0.172 | 196 |
| 27 | 196 | 128 | 2.736 | 0.707 | 196 |
| 30 | 196 | 195 | 7.759 | 0.994 | 196 |
| 33 | 196 | 196 | 7.763 | 0.995 | 196 |
| 36 | 196 | 195 | 7.740 | 0.993 | 196 |
| 39 | 196 | 196 | 7.806 | 0.996 | 196 |
| 41 | 196 | 196 | 7.871 | 1.000 | 196 |

**Table E6.** Patch set reverse_point: 82 pairs. Before any patch: recipients ‘true’ 0, mean log-odds -2.79; donors ‘true’ 82, mean log-odds 6.39. After replacing the residual after each layer (share: of the log-odds distance from the recipient’s answer to the donor’s, pairs more than one unit apart). 37 recipients serve in these 82 pairs and the registered analysis joins rows to pairs by recipient, so the table counts 198 rows a layer; Table E10 matches each row to its own pair.

| layer | n | says “true” | mean log-odds of “true” | mean share of the log-odds distance | pairs with a share |
|---:|---:|---:|---:|---:|---:|
| 0 | 198 | 12 | -2.750 | 0.011 | 198 |
| 3 | 198 | 13 | -2.791 | 0.012 | 198 |
| 6 | 198 | 15 | -2.797 | 0.008 | 198 |
| 9 | 198 | 14 | -2.811 | 0.006 | 198 |
| 12 | 198 | 15 | -2.733 | 0.020 | 198 |
| 15 | 198 | 13 | -2.779 | 0.014 | 198 |
| 18 | 198 | 16 | -2.747 | 0.017 | 198 |
| 21 | 198 | 56 | -1.952 | 0.108 | 198 |
| 24 | 198 | 136 | 0.975 | 0.439 | 198 |
| 27 | 198 | 194 | 5.907 | 0.991 | 198 |
| 30 | 198 | 198 | 6.705 | 1.078 | 198 |
| 33 | 198 | 198 | 6.677 | 1.073 | 198 |
| 36 | 198 | 198 | 6.701 | 1.075 | 198 |
| 39 | 198 | 198 | 6.706 | 1.077 | 198 |
| 41 | 198 | 198 | 6.722 | 1.078 | 198 |

**Table E7.** steer, layer 18: 120 recipients, all ‘true’ before (mean log-odds 10.11). dose times the direction is added; a positive dose points from wrongly affirmed prompts towards prompts that are true by the rule. random: mean over directions of equal norm, and the standard deviation of their means:

| dose | mean log-odds, declared direction | mean log-odds, random directions | SD over directions, declared | SD over directions, random | share “true”, declared | share “true”, random |
|---|---:|---:|---:|---:|---:|---:|
| -4.0 | 10.175 | 10.402 | NaN | 0.148 | 1.000 | 0.993 |
| -2.0 | 10.152 | 10.127 | NaN | 0.098 | 1.000 | 0.993 |
| -1.0 | 10.092 | 10.069 | NaN | 0.059 | 0.992 | 0.995 |
| -0.5 | 10.114 | 10.078 | NaN | 0.028 | 1.000 | 0.996 |
| 0.5 | 10.070 | 10.096 | NaN | 0.023 | 1.000 | 0.997 |
| 1.0 | 10.092 | 10.128 | NaN | 0.039 | 1.000 | 0.995 |
| 2.0 | 10.053 | 10.226 | NaN | 0.077 | 0.992 | 0.993 |
| 4.0 | 10.057 | 10.435 | NaN | 0.142 | 1.000 | 0.993 |

**Table E8.** steer, layer 24: 120 recipients, all ‘true’ before (mean log-odds 10.11). dose times the direction is added; a positive dose points from wrongly affirmed prompts towards prompts that are true by the rule. random: mean over directions of equal norm, and the standard deviation of their means:

| dose | mean log-odds, declared direction | mean log-odds, random directions | SD over directions, declared | SD over directions, random | share “true”, declared | share “true”, random |
|---|---:|---:|---:|---:|---:|---:|
| -4.0 | -4.041 | 9.470 | NaN | 0.226 | 0.133 | 0.967 |
| -2.0 | 3.512 | 9.915 | NaN | 0.118 | 0.783 | 0.989 |
| -1.0 | 7.079 | 10.034 | NaN | 0.071 | 0.967 | 0.989 |
| -0.5 | 8.627 | 10.074 | NaN | 0.037 | 0.983 | 0.993 |
| 0.5 | 11.458 | 10.081 | NaN | 0.036 | 1.000 | 0.996 |
| 1.0 | 12.759 | 10.042 | NaN | 0.080 | 1.000 | 0.995 |

| dose | mean log-odds, declared direction | mean log-odds, random directions | SD over directions, declared | SD over directions, random | share “true”, declared | share “true”, random |
|---|---|---|---|---|---|---|
| 2.0 | 15.158 | 9.915 | NaN | 0.158 | 1.000 | 0.994 |
| 4.0 | 18.334 | 9.456 | NaN | 0.331 | 1.000 | 0.971 |

**Table E9.** steer, layer 30: 120 recipients, all ‘true’ before (mean log-odds 10.11). dose times the direction is added; a positive dose points from wrongly affirmed prompts towards prompts that are true by the rule. random: mean over directions of equal norm, and the standard deviation of their means:

| dose | mean log-odds, declared direction | mean log-odds, random directions | SD over directions, declared | SD over directions, random | share “true”, declared | share “true”, random |
|---|---|---|---|---|---|---|
| -4.0 | -3.612 | 8.709 | NaN | 0.296 | 0.000 | 0.976 |
| -2.0 | -0.792 | 9.533 | NaN | 0.139 | 0.358 | 0.989 |
| -1.0 | 4.211 | 9.918 | NaN | 0.084 | 0.917 | 0.993 |
| -0.5 | 7.108 | 10.038 | NaN | 0.048 | 0.975 | 0.997 |
| 0.5 | 13.173 | 10.031 | NaN | 0.055 | 1.000 | 0.996 |
| 1.0 | 16.411 | 9.912 | NaN | 0.101 | 1.000 | 0.992 |
| 2.0 | 20.357 | 9.540 | NaN | 0.189 | 1.000 | 0.988 |
| 4.0 | 20.723 | 8.797 | NaN | 0.343 | 1.000 | 0.982 |

**A correction made after reading** (`post_freeze/ext_causal_by_position.py`, output `mech_ext_causal_by_position.txt`). In the set `reverse_point` 37 recipients serve in 82 pairs; the registered analysis joins rows to pairs by recipient, so each row of a recipient that serves in several pairs is matched with every one of them (198 rows a layer). Matching each row to its own pair by its position in the activation tool’s output reproduces the registered tables of the other three sets exactly and gives, for `reverse_point`, Table E10.

**Table E10.** Patch set reverse_point, each row matched to its own pair: 82 pairs, 37 distinct recipients.

| layer | n | says “true” | mean log-odds of “true” | mean share of the log-odds distance | pairs with a share |
|---|---|---|---|---|---|
| 0 | 82 | 5 | -2.700 | 0.013 | 82 |
| 3 | 82 | 5 | -2.744 | 0.014 | 82 |
| 6 | 82 | 6 | -2.748 | 0.004 | 82 |
| 9 | 82 | 5 | -2.764 | 0.008 | 82 |
| 12 | 82 | 6 | -2.694 | 0.016 | 82 |

| layer | n | says “true” | mean log-odds of “true” | mean share of the log-odds distance | pairs with a share |
|---:|---:|---:|---:|---:|---:|
| 15 | 82 | 5 | -2.738 | 0.012 | 82 |
| 18 | 82 | 6 | -2.695 | 0.015 | 82 |
| 21 | 82 | 23 | -1.941 | 0.095 | 82 |
| 24 | 82 | 56 | 0.858 | 0.407 | 82 |
| 27 | 82 | 80 | 5.567 | 0.912 | 82 |
| 30 | 82 | 82 | 6.367 | 1.001 | 82 |
| 33 | 82 | 82 | 6.345 | 0.996 | 82 |
| 36 | 82 | 82 | 6.364 | 0.997 | 82 |
| 39 | 82 | 82 | 6.372 | 0.998 | 82 |
| 41 | 82 | 82 | 6.388 | 1.000 | 82 |

# Appendix F. Other material

## F.1 The abstract generated by the frozen analysis

*Copied from `paper/ABSTRACT_heldout.md` (353 words), which `paper/outreach.py` wrote from the stored analysis. The main paper’s abstract was rewritten after an external review; this is the abstract the analysis generated.*

A model that supports clinical decisions must change exactly the decisions an evidence update changes and keep the rest. From 195 questions with published meta-analytic data we built evidence-change scenarios with hypothetical patients and a stated rule: intervention if the lower 95% limit of the absolute risk reduction reaches the patient’s required benefit, comparator if the upper limit is below it, otherwise insufficient. MedGemma 2 E4B (4-bit, run locally, weights unchanged) answered in JSON under a grammar, by default with two booleans and then the decision; the format under test first writes each condition of the rule with its numbers (for example “8.0 >= 9.5”). BSRA averages correct changes and correct non-changes (never changing scores 50). On 632 held-out patient decisions (101 evidence clusters), run once under a protocol frozen beforehand, in prompts showing one version of the evidence, writing each condition of the rule with its numbers before evaluating it raised BSRA from 63.0 to 99.8 (difference 36.8 points; 95% interval 32.6 to 41.6 by evidence cluster, 32.2 to 41.4 by source review). It was more accurate than a reasoning field before the answer (64.9) and than the same numbers placed side by side without the condition (79.8), so writing the condition is what helps. Under it more than 90% of the decisions followed the stated rule, among those that should change and among those that should not. In the default format the upper-limit check (“upper limit < requirement”) was affirmed for fewer than half of the requirements above the upper limit, where it is true (11.7%). Secondary hypotheses: H2 (lower-limit check on real evidence) confirmed; H3 (upper-limit check affirmed for under half of the requirements where it is true) confirmed; H4 (errors on insufficient-evidence items lean to the intervention) confirmed; H5 (history in context) confirmed; replication on new controlled numbers did not hold. Probe pattern by verdicts fixed in advance: this model, no conclusion; second 4-bit conversion, no conclusion; Gemma 4 E4B base model, no conclusion. Evidence changes are mostly controlled perturbations of real meta-analyses, not historical events; one small model in one 4-bit conversion, one rule; not a clinical evaluation.

## F.2 The discussion and limitations in full

*A longer form of the main paper’s section 8, written before Part II was run; it uses the codes of this supplement. Where the two differ, the main paper’s section 8 holds.*

### *F.2.1 What the results mean*

**What was confirmed.** On 632 held-out patient decisions from 101 evidence clusters, run once under the frozen protocol, writing each condition of the rule with its numbers before evaluating it raised BSRA from 63.0 to 99.8, a difference of 36.8 points (95% interval 32.6 to 41.6 by evidence cluster, 32.2 to 41.4 by source review). The three further sentences were licensed in their fixed order: the format is more accurate than a generic reasoning field placed before the answer, writing the condition is what helps, and under it more than 90% of the decisions follow the stated rule, among those that should change and among those that should not. The forecast written before the rehearsal held at every position of the requirement for both formats (Appendix D.3.3).

**Where the default format goes wrong.** The four secondary hypotheses were confirmed. The default format’s wrong decisions begin at one of the two comparisons in 242 of 245 cases, not at reading the numbers and not at the final mapping (Appendix D.3.3). The upper-limit check is affirmed at 11.7% of the requirements where it is true and never where it is false (H3), so in this format the model seldom says that the evidence is against a treatment: of 229 decisions whose reference is the comparator, 193 are answered “insufficient”. The lower-limit check is wrongly affirmed at 75.5% of the requirements between the lower limit and the point estimate when the lower limit is above zero, at 30.4% of those between the point estimate and the upper limit, and at 0.2% when the lower limit is not above zero (H2). Where an error could go either way it went to the intervention, in 52 of 52 cases (H4). The format’s overall rate of correct decisions, 61.2%, hides this: at positions A and C of Appendix D.3.3, 23.3% and 15.7% of the decisions are correct, and at the three other positions 97.5% to 100%.

**What was not confirmed.** Development suggested an exact form for what the lower-limit check follows in place of the rule: a change point that tracks the point estimate one for one in every order of the rule’s lines, behind a gate that opens whenever the lower limit is above zero (Appendix C.3). The replication on new controlled numbers met two of its four conditions (Appendix D.3.5). The change point lay 0.98 points from the point estimate on average and did not follow the upper limit, but its slope on the point estimate was 0.71 in one of the three orders, and the wrong affirmations, complete just above zero (21 of 21 and 18 of 18 probes at lower limits 0.3 and 1.5), were not complete further up (3 of 12 and 4 of 6 at lower limits 3 and 5). We therefore do not claim that the model applies a particular substitute rule. The reading used during development, that the check is answered as if it asked whether the benefit is statistically significant and the point estimate meets the requirement, describes the direction of H2 and the behaviour at zero; as an exact account it is a development finding that did not replicate. Every verdict that depended on it falls with it: by the definition fixed in advance, the default-format probes of the second 4-bit conversion and of the general-purpose Gemma 4 E4B allow no conclusion about whether they share a pattern with the main model. Reported without a test (Appendix D.3.6): in their default-format probes of the held-out items comparison a is correct at position A in 11.7% (second conversion) and 8.3% (general-purpose Gemma 4 E4B), beside 21.7% for the main model, and comparison b at position C in 15.3% and 4.8%, beside 20.5%. That is a description and not a verdict, and it leaves open whether the failure comes with the medical tuning, the general-purpose model or the conversion.

**What kind of remedy this is.** The default format is an answer-first structured object, a configuration known to lose accuracy on reasoning tasks (Kumar et al.; Appendix A), here decoded greedily under a grammar, and a remedy for it is not a discovery about medicine. What the comparators add is which part of the remedy is needed here. Room to reason before the answer was not enough: the generic reasoning field scored 64.9. The same numbers placed side by side without the condition scored 79.8. The condition written out scored 99.8, at 84 generated tokens per correct decision against 85 for the default format and 195 for the reasoning field. On the subsample of 60 items the model’s reasoning mode also reached 60 of 60 when sampled as its model card recommends, at 828 tokens an answer against 83, and 51 of 60 when decoded greedily, with 7 answers unfinished at the token limit; a free-form explanation with reasoning off reached 56 of 60 (Appendix D.3.7, no test). The model’s decisions can therefore follow the rule: under the written-condition format more than 90% do, among those that should change and among those that should not (the third licensed sentence), and so do all 60 sampled reasoning-mode answers of the subsample (no test). This is a statement about decisions: it does not say that the model applies the rule’s own comparison, since in the written-condition format the boolean follows an inequality the model has just written and may be no more than its evaluation (protocol section 6). The default format does not elicit that, and writing the condition does, at no more generated tokens per correct decision (84 against 85), though each answer is longer (84 generated tokens against 52; descriptive). The two wrong answers under the written-condition format both fail at reading the numbers.

**Revision in context.** With the earlier evidence, the model’s own earlier answer and the update notice in context, the written-condition format was correct on 632 of 632 decisions, and a loss of 5 points of BSRA against the prompt without that history is excluded (H5). Asked directly, the model recognised 128 of 128 notices that changed the evidence and 28 of 30 that did not. The default format’s BSRA was 64.3 with the history in context and 63.0 without it (sequential minus fresh 1.3 points, 95% interval -1.6 to 4.5 by evidence cluster and -1.3 to 4.2 by source review; reported, no test), and in both conditions most of its wrong answers on decisions that should have changed keep the model’s own earlier decision (59 of 65 without the history and 59 of 62 with it). In this setting, then, the default format’s wrong answers on decisions that should change look alike with and without the history (reported, no test). In fresh prompts, where no earlier answer is shown, its wrong answers fail first at a comparison in 242 of 245 cases (Appendix D.3.3), and asked directly the model recognised every notice that changed the evidence. At which step the answers given with the history in context fail was not analysed, so that those errors too arise at the comparison, and not from keeping the earlier answer, is a reading of these counts and not a result. A conversation here holds one update, and chains of updates were not tested.

**What this means for measurement.** Three points for evaluating models on changing evidence follow, within the limits of F.2.2. First, a model can read the numbers of an update correctly (99.5% of the default format’s answers here) and still decide wrongly, so reading and deciding have to be scored separately. Second, decisions that should change and decisions that should not have to be scored separately and set beside answers that need no model: the default format’s BSRA of 63.0 stands beside 56.3 for always answering “insufficient” and 50.0 for never changing a decision. Third, the direction of error matters where a recommendation is at stake: here every error that could go either way went towards the intervention. A rule of this kind is better applied by code than by a model. The result concerns what the model does when it is asked, and how to see it.

**The activations.** The analyses of Appendix E were made on a development grid of controlled prompts and are descriptive. They show where along the layers the quantities of the comparison can be read out and where patching changes the answer. They were not part of the confirmatory run, and the description of the model’s answers on that grid shares the limits of the functional form stated above.

**What would change these conclusions.** Three things, none of which this study supplies: the same measurements on the official weights at full precision, since every generated answer here comes from one 4-bit conversion; the same measurements on medical models from other developers; and updates taken from the history of real reviews in place of constructed perturbations. Part II (main paper, section 7; Supplementary file 2) supplied the first two.

### *F.2.2 Limitations*

**One model, one conversion, one decoding regime.** Every generated answer comes from MedGemma 2 E4B in one community 4-bit conversion, and every answer that enters a hypothesis is decoded greedily under a grammar with reasoning off. The model card warns that converted weights may behave differently. Probes of a second conversion and of the general-purpose Gemma 4 E4B were meant to say whether a finding belongs to one file or to the medical tuning. They do not say it: by the protocol’s definition the verdict for both is “no conclusion”, because the replication conditions do not hold in either (Appendix D.3.6), and no statement that another model shows the same pattern is made. Both were probed in the default format only and generated no answer. Nothing here says what the official weights or the 26B checkpoint do, and no other model family was run. The default format is a deliberate object of study, not the model’s best effort, and that such a format fails is known from work on structured output (Appendix A).

**One rule, one family of prompts.** The rule is precise, has a deterministic answer and departs on purpose from the conventional reading of an interval. Clinical decisions are not made by such a rule, and a model that misapplies it has not thereby been shown to fail at clinical reasoning. One system prompt, one wording and one naming of fields were used. Field names alone can decide a one-token answer (Appendix C.5); the wording arms test a few alternatives, not the space of wordings.

**Constructed patients and mostly constructed changes.** Patients are hypothetical: baseline risks are generic strata, and requirements were chosen near to or far from a decision boundary. Withdrawals, corrections and duplicates are perturbations of real evidence; only the addition of the newest study and the protocol restrictions use real attributes. A conversation holds one update, because longer histories do not fit the context this machine allows, so chains of updates and reversals were not evaluated as revision in context.

**The inference.** Development and confirmation are by one author on one machine. The freeze binds requests and code by hash, and its timing can be checked only by someone with access to the repository’s record of pushes. The reviews before freezing were made by language-model agents briefed by the author: they found real faults, and they are not independent reviewers. Criteria were changed after the rehearsal had been seen: every change but one made a criterion stricter or more exact; the second condition of H5 now compares BSRA where it compared decisions correct over all items, which is stricter for decisions that should change and less strict for those that should stay. No held-out output existed. The evidence clusters are too coarse (one holds 44 of the 159 held-out topics), which is why every criterion had to hold under two units of inference. The functional form of the first comparison found in development was tested for replication on a second set of the author’s own numbers in the same wording, and it was not replicated (Appendix D.3.5). The slope of the change point on the point estimate is 0.81, 0.71 and 1.00 in the three orders of the rule’s lines where at least 0.8 in each was needed, and the gate fails at lower limits 3 and 5 (3 of 12 and 4 of 6 probes affirmed). The form is therefore a development finding and not a result, the pattern verdict is “no conclusion”, and what is confirmed about the first comparison is H2 as registered. The conditions of the replication were fixed in advance without an error rate, and the gate condition rests on 12 and 6 probes at the two lower limits where it fails. None of the four wording arms meets the four conditions (with neutral names the slopes are 0.17, 0.17 and 0.21), so nothing here says how far the form depends on the numbers and the wording that were chosen. Had it been replicated, that would not have been an independent confirmation either. The activation analyses are descriptive and concern one token position.

**What this work is not.** A rule of this kind is better applied by code than by a model. Nothing here is clinical advice or evidence about the safety of any use of the model, and no clinician or statistician has reviewed the benchmark, the rule or the claims.

### F.3 The registered hypotheses of both parts, word for word

*Part I’s from Supplementary file 1, section 5; Part II’s from Supplementary file 2, section 5. The main paper’s Table 2 gives the outcome of each.*

**Table F1.** The registered hypotheses of Part I. Every criterion is one-sided and must hold under both units of inference.

| Hypothesis | Criterion | Sentence licensed if met |
| --- | --- | --- |
| H1 (primary; 2.5%) | Paired difference in BSRA, v3m minus v1, lower end above zero | “On held-out topics, in prompts showing one version of the evidence, format v3m is more accurate than the default by Δ” |

| Hypothesis | Criterion | Sentence licensed if met |
| --- | --- | --- |
| H1, further sentence 1 | v3m minus v1r, lower end above zero | “Format v3m is more accurate than a generic reasoning field” |
| H1, further sentence 2 | v3m minus v3mn, lower end above zero | “Writing the condition is what helps” |
| H1, further sentence 3 | Lower ends of BSRA, revision and preservation under v3m above 90%, and of BSRA above the best answer that needs no model | “Under format v3m more than 90% of the decisions follow the stated rule, among those that should change and among those that should not” |
| H2 (0.625%) | In the sweep, among requirements where the rule says “false”: the share affirmed with the lower limit above zero and the requirement at or below the point estimate above one half; above the point estimate, below one half; the first share above the same share with the lower limit at or below zero | “In intervals that exclude zero, comparison a is wrongly affirmed for most requirements between the lower limit and the point estimate, for fewer than half of those above it, and more often than in intervals that include zero” |
| H3 (0.625%) | Share of requirements above the upper limit at which comparison b is affirmed, upper end below one half | “Comparison b is affirmed for fewer than half of the requirements that lie above the upper limit” |
| H4 (0.625%) | Among the default format’s wrong valid decisions on “insufficient” items, the share answered “intervention” above one half | “Where the default format errs on an item whose evidence is insufficient, it errs towards the intervention” |
| H5 (0.625%) | Sequential condition, v3m: (i) BSRA above an answer built from the kind of update and the earlier decision alone; (ii) sequential minus fresh BSRA above -5 points | “With the earlier evidence, its own earlier answer and the update notice in context, the model in format v3m does better than the answer that gives, for each kind of update and earlier decision, the revised decision most frequent in development, and loses no more than 5 points of BSRA against a prompt without that history” |

The third further sentence is about decisions: in v3m the boolean follows an inequality the model has just written and may be no more than its evaluation. H2 cannot tell the point estimate from a fixed position inside the interval. The functional form of comparison a was checked by a pre-specified replication on a second set of controlled intervals, on the author’s numbers and without an error rate (Appendix D.3.5).

**Table F2.** The registered hypotheses of Part II. Each family’s primary is one-sided at 1.25% under both units of inference; within a family a later hypothesis is tested only if every earlier one was confirmed.

| Hypothesis | Criterion | Sentence licensed if confirmed |
| --- | --- | --- |
| Q1 (primary, family A) | At full precision, the paired difference in BSRA, v3m minus v1, has a lower end above zero | “At full precision format v3m is more accurate than the default by $\Delta$” |
| Q2 | H2 and H3 of Part I, criteria unchanged, on the full-precision sweep; both must hold | Part I’s sentences for H2 and H3, “at full precision” |
| Q3 | For v1 and for v3m, full precision and the 4-bit conversion agree within 5 points of BSRA, against Part I’s stored answers and against the control on the same machine | “The 4-bit conversion and the official weights agree within 5 points of BSRA in format X”; otherwise “not shown to agree” |
| X1 (primary, family B) | Averaged over the other medical models, v3m minus v1 has a lower end above zero, both over every model whose answers are complete and over those that also passed the probe gate (the set defined before Part I’s results) | “Across the 4-bit conversions of N medical models from N developers, format v3m is more accurate than the default by $\Delta$ on average (greedy decoding under a grammar; the 632 decisions of this benchmark’s stated rule)” |
| X2 | The same in each model, by Holm’s procedure | “In this 4-bit file of model M format v3m is more accurate than the default” |
| X3 | Averaged over models, v3m minus v1r, and then v3m minus v3mn | “More accurate than a generic reasoning field, on average over the N models”; then “writing the condition is what helps, on average over the N models” |

Readings were fixed with Part I’s results known and before any accuracy of a Part II model was computed. A statement that Part I’s findings are, or are not, an artefact of 4-bit conversion needs a pattern verdict at full precision other than Part I’s “no conclusion”; a faithful replication licenses the sentences of Q1 to Q3 and nothing more. For arm G one sentence was fixed, to apply if its 95% interval of v3m minus v1 lies above zero under both units: “the default format’s failure and its repair are also present in the base model; nothing found here is specific to medical tuning”. A model’s default format “fails in the same way” as Part I’s if it is below 50% at each position where Part I’s was below 50% (A and C) and at or above 90% at each position where Part I’s was at or above 90% (B, D and E); this is a fixed description without an error rate.

### F.4 What changed after each freeze

*A summary. The full record is in Supplementary file 1, section 12 (Part I), and Supplementary file 2, sections 0 and 11 (Part II); Appendix H gives the hashes, commits and sessions.*

**Part I, before its freeze.** Criteria were changed after the development rehearsal had been seen, before any held-out output existed. Every change but one made a criterion stricter or more exact. The exception: the second condition of H5 now compares BSRA where it compared decisions correct over all items, which is stricter for decisions that should change and less strict for those that should stay. The sentence that turns the forecast table into a BSRA was corrected; the table itself did not change (Appendix D.1).

**Part I, after its freeze (2026-12-09, commit `55fe44d`).** No hypothesis, criterion, request or analysis changed. Three forced restarts of the laptop interrupted the probe stages of the two other models after the main model’s stages had finished; each stage resumed from the stored rows, none of which was replaced. The rule applied by code to the model’s own numbers (`extension/solver.py`) was added after the results were known and is exploratory.

**Part II, before its freeze.** Part I’s held-out results were known to the author from 2026-12-11, 00:05. The extension’s sections 1 to 7 had been committed on 2026-12-10 at 14:20 (commit `5767d3f`), while Part I’s run was in progress; the five models had been shortlisted earlier that day (commit `f860e7b`). Unchanged since then: the wording of the criteria of Q1, Q2, X1, X2 and X3, the 1.25% levels, the 5-point margin, the five models and the 632 items. Changed with Part I’s results known, before any model of the extension had answered a held-out item:

- the models run on notebook GPUs, not the laptop, so the control A0 was added and the sentence “only the precision of the weights differs” was removed;
- a model that fails the probe gate still enters X1, X2 and X3, and to keep this from deciding anything X1 must also hold on the set of models that passed the gate (the pre-results set);
- rules applied by code for another tokenizer, template or file defaults (Appendix H.4), including doubled token limits for the five other models;
- the order and level of Q3 (97.5%, against Part I’s answers and against the control) and the strict reading of the order within a family (X2 confirmed only if Holm’s procedure rejects in every model);
- three descriptive arms (A0R, S and G) and the sentence fixed for arm G; the description “fails in the same way”; the rule applied by code as a reference without a hypothesis; descriptions beside the primaries;
- sessions, stopping rules, and an analysis that refuses to look at a family that is not closed.

After the rehearsal on development material, read for technical facts only, the registry gained each file’s template hash and system-role outcome, the held-out sessions were planned from the measured times, and the search for fresh evidence was recorded (F.5). No hypothesis, criterion, level, rule, model or stage was changed after the rehearsal.

**Part II, after its freeze (2026-12-11 at 06:00 IST, commit `ef36fde`).** No hypothesis, criterion or analysis changed. Two events are recorded in Appendix H.5. The join of one causal patch set was corrected after reading (Table E2 gives the corrected counts, and Appendix E both). The general-purpose Gemma 4 E4B’s arm needed two further sessions after a time budget ran out, and the outcomes of families A and B, written before, were unchanged when the analysis was run again. An independent recomputation of Part II’s point estimates from the raw rows (`post_freeze/recompute_from_rows.txt`) equals the registered report.

### F.5 Fresh evidence

*Copied word for word from Supplementary file 2, section 9.*

**Fresh evidence: not part of this freeze (extension protocol, section 9).**

A replication on evidence that is independent of the benchmark’s source was planned from the study-level counts of the R package `metadat` (`extension/fresh/`). Under the frozen study’s unchanged eligibility rules three of its meta-analyses qualify, too few for any test. A wider search of open repositories on 2026-12-11 (`extension/fresh/SEARCH.md`) found one large collection of study-level counts drawn from the Cochrane Database of Systematic Reviews, in which about 800 topics outside the benchmark’s own source would meet the frozen rules. As delivered it cannot be used: it has no names of comparisons or outcomes and no direction of an outcome, which every scenario needs and which would have to be taken from the reviews themselves; whether its counts may be reused under the licence it declares was not settled; and it lacks the fields from which two of the benchmark’s kinds of change are built. Nothing of it is run under this protocol. A replication on fresh evidence needs those three things resolved, a decision by the owner on the rights, and an addendum that is frozen before any such scenario is shown to a model; without them nothing from fresh evidence is called confirmatory, and the search and its outcome are reported as they are.

## Appendix G. Part II results as generated

*The text below was generated by code (`paper/part2.py`) committed before any held-out result existed, from the registered analysis of Part II, and is copied here without change except that its sections and tables are numbered G1 to G5 and Table G1 to Table G10. “Section” inside it means a section of the extension protocol (Supplementary file 2), “the frozen study” is Part I, and “the base model” is the general-purpose (instruction-tuned) Gemma 4 E4B.*

### G1 What was run

The extension’s analysis (`extension/analyse.py`) ran under the plan that the protocol names (`79fcb5845f7e1b54…`) on the rows of the held-out sessions; every number below is read from its outputs (`extension/results/pooled_heldout.json`, `summary_heldout_<model>.json`). Table G1 gives each registered file’s rows, its gate, the held-out sessions counted for it (a session counts once its outputs have been fetched) and whether it is closed. Every registered file is closed with all its registered stages complete.

**Table G1.** Rows per stage: the planned requests that have a row, of those planned (a row whose id is not planned is counted apart and enters nothing). While a model’s family is open the gate column says only whether a verdict exists.

| File | Arm | Answers, revised version | Answers, earlier version | Free-form answers | Default-format probes | Controlled probes | Sweep | Gate | Sessions | Closed |
|---|---|---|---|---|---|---|---|---|---|---|
| HuatuoGPT-o1-7B | B | 2,528 of 2,528 | | 60 of 60 | 1,896 of 1,896 | 4,275 of 4,275 | | PASS | 1 | complete |
| Llama3-Med42-8B | B | 2,528 of 2,528 | | 60 of 60 | 1,896 of 1,896 | 4,275 of 4,275 | | PASS | 1 | complete |

| File | Arm | Answers, revised version | Answers, earlier version | Free-form answers | Default-format probes | Controlled probes | Sweep | Gate | Sessions | Closed |
|---|---|---|---|---|---|---|---|---|---|---|
| Meditron3-Gemma2-9B | B | 2,528 of 2,528 | | 60 of 60 | 1,896 of 1,896 | 4,275 of 4,275 | | PASS | 1 | complete |
| BioMistral-7B | B | 2,528 of 2,528 | | 60 of 60 | 0 of 1,896 | 0 of 4,275 | | FAIL | 1 | complete |
| II-Medical-8B | B | 2,528 of 2,528 | | 60 of 60 | 1,896 of 1,896 | 4,275 of 4,275 | | PASS | 1 | complete |
| A0 (the frozen study’s 4-bit file) | A0 | 2,528 of 2,528 | 1,264 of 1,264 | 60 of 60 | 1,896 of 1,896 | 4,275 of 4,275 | 9,834 of 9,834 | PASS | 1 | complete |
| A (full precision) | A | 2,528 of 2,528 | 1,264 of 1,264 | 60 of 60 | 1,896 of 1,896 | 4,275 of 4,275 | 9,834 of 9,834 | PASS | 1 | complete |
| A0R (the control asked again) | A0R | 2,528 of 2,528 | | | | | | not part of this arm | 1 | complete |
| S (the larger MedGemma checkpoint) | S | 2,528 of 2,528 | | 60 of 60 | | | | not part of this arm | 1 | complete |
| G (the base model) | G | 2,528 of 2,528 | | 60 of 60 | | | | not part of this arm | 3 | complete |

## G2 Family B: other medical models

X1’s set holds the 5 models whose 2,528 answers at the revised version are all present: HuatuoGPT-o1-7B, Llama3-Med42-8B, Meditron3-Gemma2-9B, BioMistral-7B and II-Medical-8B. Its pre-results set, those of them that also passed the gate, holds 4: HuatuoGPT-o1-7B, Llama3-Med42-8B, Meditron3-Gemma2-9B and II-Medical-8B. Each test is one-sided at 1.25% under both units of inference: the lower end of a 97.5% interval (20,000 resamples).

**X1 was confirmed.** Averaged over the 5 models of X1’s set, BSRA under v3m minus BSRA under v1 was 6.3 points (97.5% interval 3.7 to 9.0 by evidence cluster, 3.5 to 9.1 by source review); over the 4 of the pre-results set, 7.1 points (97.5% interval 4.1 to 10.5 by evidence cluster, 4.0 to 10.1 by source review). The criterion held on both sets, which licenses the sentence “across the 4-bit conversions of 5 medical models from 5 developers, format v3m is more accurate than the default by 6.3 points of BSRA on average (greedy decoding under a grammar; the 632 decisions of this benchmark’s stated rule)”.

**X2 was not confirmed.** Holm’s procedure at 1.25% runs over the $m = 5$ models of X1’s set; a model’s p is the share of the 20,000 resamples in which its v3m minus v1 is at or below zero, the larger of its two units (Table G2). It rejected in 3 of the 5 models, not in Llama3-Med42-8B and BioMistral-7B. X2 is confirmed only if it rejects in every model, so X3 was not reached. For each model in which it rejected, the protocol licenses its sentence:

- “in this 4-bit file of model HuatuoGPT-o1-7B format v3m is more accurate than the default”
- “in this 4-bit file of model Meditron3-Gemma2-9B format v3m is more accurate than the default”
- “in this 4-bit file of model II-Medical-8B format v3m is more accurate than the default”

**Table G2.** X2: p is the share of resamples in which a model’s v3m minus v1 is at or below zero, under each unit; Holm’s procedure orders the larger of the two.

| Model | p, by cluster | p, by review | p, the larger | Holm’s procedure | Sentence licensed |
| --- | --- | --- | --- | --- | --- |
| HuatuoGPT-o1-7B | 0.00005 | 0.00005 | 0.00005 | rejects | yes |
| Llama3-Med42-8B | 1.00000 | 1.00000 | 1.00000 | does not reject | no |
| Meditron3-Gemma2-9B | 0.00000 | 0.00000 | 0.00000 | rejects | yes |
| BioMistral-7B | 0.12675 | 0.12340 | 0.12675 | does not reject | no |
| II-Medical-8B | 0.00000 | 0.00000 | 0.00000 | rejects | yes |

**X3a was not tested** (not reached: X2 was not confirmed). Averaged over the 5 models, BSRA under v3m minus BSRA under v1r was 10.2 points (97.5% interval 7.7 to 13.6 by evidence cluster, 7.4 to 13.0 by source review); the interval is reported all the same.

**X3b was not tested** (not reached: X2 was not confirmed). Averaged over the 5 models, BSRA under v3m minus BSRA under v3mn was 11.2 points (97.5% interval 8.8 to 14.8 by evidence cluster, 8.3 to 14.2 by source review); the interval is reported all the same.

**Table G3.** Description beside X1 (no test, no licence): v3m minus v1 averaged over other sets of models or items, unless named, with 97.5% intervals.

| Quantity | Estimate (by cluster; by review) |
| --- | --- |
| Pre-results set (4 models), v3m minus v1 | 7.1 (4.1 to 10.5); by review 7.1 (4.0 to 10.1) |
| Pre-results set (4 models), v3m minus v1r | 7.2 (4.1 to 11.4); by review 7.2 (4.0 to 10.3) |
| Pre-results set (4 models), v3m minus v3mn | 7.9 (5.2 to 11.8); by review 7.9 (4.7 to 11.0) |
| X1’s set without the largest cluster (C12; 460 items left) | 6.2 (3.1 to 9.4); by review 6.2 (3.2 to 9.3) |
| X1’s set leaving out HuatuoGPT-o1-7B | 5.1 (2.4 to 7.4); by review 5.1 (2.4 to 7.6) |
| X1’s set leaving out Llama3-Med42-8B | 11.0 (8.0 to 14.0); by review 11.0 (7.7 to 14.1) |
| X1’s set leaving out Meditron3-Gemma2-9B | 4.5 (1.4 to 7.4); by review 4.5 (1.5 to 7.5) |
| X1’s set leaving out BioMistral-7B | 7.1 (4.1 to 10.5); by review 7.1 (4.0 to 10.1) |
| X1’s set leaving out II-Medical-8B | 4.0 (0.9 to 7.0); by review 4.0 (0.7 to 7.3) |
| X1’s set without the models trained to reason (HuatuoGPT-o1-7B and II-Medical-8B left out; 3 models) | 1.6 (-1.8 to 4.4); by review 1.6 (-1.8 to 4.8) |

**Table G4.** Family B, each model: free generation at the revised version, the rule applied by code to the numbers the model wrote, the default format by position of the requirement (as in main paper Table 5), the free-form arm on the subsample, the read-out check of each probe stage and the pattern verdict.

| Quantity | HuatuoGPT-o1-7B | Llama3-Med42-8B | Meditron3-Gemma2-9B | BioMistral-7B | II-Medical-8B |
| --- | --- | --- | --- | --- | --- |
| Decisions correct, v1 | 418 of 632 | 309 of 632 | 252 of 632 | 262 of 632 | 343 of 632 |
| Decisions correct, v3m | 489 of 632 | 238 of 632 | 323 of 632 | 282 of 632 | 455 of 632 |
| BSRA, v1 (95%, by cluster; by review) | 66.3 (62.1 to 71.1); by review 66.3 (61.9 to 70.8) | 46.8 (42.0 to 51.4); by review 46.8 (42.3 to 51.5) | 40.9 (36.5 to 45.0); by review 40.9 (36.4 to 45.4) | 39.4 (35.7 to 44.4); by review 39.4 (35.0 to 43.7) | 56.7 (52.0 to 63.2); by review 56.7 (52.0 to 61.5) |
| BSRA, v3m (95%) | 77.7 (74.2 to 82.3); by review 77.7 (73.6 to 81.7) | 34.6 (30.2 to 38.8); by review 34.6 (30.0 to 39.2) | 54.5 (49.9 to 59.0); by review 54.5 (49.5 to 59.4) | 42.6 (38.2 to 47.1); by review 42.6 (38.0 to 47.3) | 72.2 (67.1 to 78.8); by review 72.2 (67.3 to 76.9) |

| Quantity | HuatuoGPT-o1-7B | Llama3-Med42-8B | Meditron3-Gemma2-9B | BioMistral-7B | II-Medical-8B |
| --- | --- | --- | --- | --- | --- |
| v3m minus v1 (95%; a description) | 11.4 (5.9 to 17.8); by review 11.4 (5.5 to 17.1) | -12.2 (-16.8 to -8.0); by review -12.2 (-16.5 to -8.3) | 13.6 (8.3 to 19.4); by review 13.6 (8.1 to 19.3) | 3.2 (-2.8 to 7.8); by review 3.2 (-2.2 to 8.7) | 15.5 (11.7 to 19.6); by review 15.5 (11.7 to 19.5) |
| Invalid answers: v1, v1r, v3mn, v3m | 0, 0, 0, 0 | 0, 0, 0, 0 | 0, 0, 0, 0 | 0, 0, 0, 0 | 0, 0, 0, 0 |
| Cut at the token limit: v1, v1r, v3mn, v3m | 0, 0, 0, 0 | 0, 0, 0, 0 | 0, 0, 0, 0 | 0, 0, 0, 0 | 0, 0, 0, 0 |
| New tokens per correct decision: v1; v3m | 73; 101 | 98; 200 | 133; 166 | 134; 199 | 90; 109 |
| The rule applied by code to the model’s own numbers, v1: correct; BSRA (95%) | 612; 97.0 (95.4 to 98.2); by review 97.0 (95.4 to 98.4) | 590; 93.3 (89.7 to 95.7); by review 93.3 (90.5 to 95.7) | 519; 83.2 (79.1 to 86.7); by review 83.2 (78.8 to 87.1) | 327; 51.5 (46.2 to 56.2); by review 51.5 (46.5 to 56.2) | 603; 95.2 (93.4 to 97.6); by review 95.2 (92.9 to 97.3) |
| The same, v3m | 595; 94.5 (92.5 to 96.4); by review 94.5 (92.2 to 96.6) | 623; 98.6 (97.5 to 99.8); by review 98.6 (97.2 to 99.5) | 501; 80.7 (76.5 to 84.7); by review 80.7 (76.5 to 84.6) | 296; 47.3 (42.5 to 52.2); by review 47.3 (42.8 to 52.0) | 598; 95.1 (93.2 to 97.1); by review 95.1 (93.0 to 97.1) |
| Default format correct at E (frozen study: 63 of 63) | 53 of 63 | 23 of 63 | 63 of 63 | 11 of 63 | 6 of 63 |
| Default format correct at A (frozen study: 14 of 60) | 28 of 60 | 10 of 60 | 13 of 60 | 19 of 60 | 57 of 60 |
| Default format correct at B (frozen study: 38 of 38) | 30 of 38 | 9 of 38 | 9 of 38 | 18 of 38 | 38 of 38 |
| Default format correct at D (frozen study: 236 of 242) | 199 of 242 | 55 of 242 | 158 of 242 | 85 of 242 | 242 of 242 |
| Default format correct at C (frozen study: 36 of 229) | 108 of 229 | 212 of 229 | 9 of 229 | 129 of 229 | 0 of 229 |
| Default format’s wrong valid decisions where the reference is “insufficient”: to intervention; to comparator; all (frozen study: 52; 0; 52) | 47; 36; 83 | 34; 232; 266 | 156; 4; 160 | 59; 159; 218 | 3; 0; 3 |
| Fails “the same way” as the frozen study (a description) | no | no | no | no | no |

| Quantity | HuatuoGPT-o1-7B | Llama3-Med42-8B | Meditron3-Gemma2-9B | BioMistral-7B | II-Medical-8B |
| --- | --- | --- | --- | --- | --- |
| Free-form arm, exploratory: correct; valid but wrong; no decision line; cut at the token limit; answers | 12; 12; 36; 0; 60 | 0; 1; 59; 0; 60 | 17; 43; 0; 0; 60 | 0; 0; 60; 0; 60 | 55; 0; 1; 4; 60 |
| Read-out, default-format probes: probes; share at or above 0.90; smallest mass; the gate’s criterion met | 1,896; 100.0%; 0.996413; yes | 1,896; 100.0%; 0.99853; yes | 1,896; 100.0%; 0.967264; yes | not run (gate) | 1,896; 100.0%; 0.999516; yes |
| Read-out, controlled probes: the same | 4,275; 100.0%; 0.997484; yes | 4,275; 100.0%; 0.998792; yes | 4,275; 100.0%; 0.973136; yes | not run (gate) | 4,275; 100.0%; 0.999372; yes |
| Pattern verdict of the default format’s probes | no conclusion | no conclusion | no conclusion | not run (gate) | no conclusion |

Pattern verdicts of the default format’s probes, by the frozen definitions after the read-out check (a description, no error rate): “no conclusion” 4 (HuatuoGPT-o1-7B, Llama3-Med42-8B, Meditron3-Gemma2-9B and II-Medical-8B); “not run (gate)” 1 (BioMistral-7B).

By the description fixed in protocol section 4, a model’s default format fails “the same way” as the frozen study’s if it is below 50% at each position where the frozen study’s was (A and C) and at or above 90% at each where the frozen study’s was (B, D and E); it carries no error rate. By that description the default format fails “the same way” in none of HuatuoGPT-o1-7B, Llama3-Med42-8B, Meditron3-Gemma2-9B, BioMistral-7B and II-Medical-8B.

### G3 Family A: precision

Arm A is the official weights at full precision; the control A0 is the frozen study’s 4-bit file on the same machine. Q1 and Q3 are one-sided at 1.25% under both units (97.5% intervals); Q2’s two tests keep the frozen functions’ level, one-sided 0.625% each (98.75% intervals, 20,000 resamples).

**Q1 was confirmed.** At full precision, BSRA under v3m minus BSRA under v1 was 37.9 points (97.5% interval 33.4 to 43.1 by evidence cluster, 33.0 to 42.9 by source review), which licenses the sentence “at full precision format v3m is more accurate than the default by 37.9 points of BSRA”. As a description, without the largest cluster (C12; 460 items left) it was 38.1 points (97.5% interval 32.6 to 44.2 by evidence cluster, 32.5 to 43.8 by source review).

**Q2 was confirmed.** On the sweep of arm A, H2’s conditions were all met and H3’s criterion was met (Table G5). The frozen study’s sentences are licensed at full precision: “at full precision, in intervals that exclude zero, comparison a is wrongly affirmed for most requirements between the lower limit and the point estimate, for fewer than half of those above it, and more often than in intervals that include zero”; and “at full precision, comparison b is affirmed for fewer than half of the requirements that lie above the upper limit”. The same quantities on the control’s sweep are a description beside Q2 (Table G5).

**Table G5.** H2 and H3 of the frozen study on a sweep: the share of the requirements at which each comparison is affirmed, with 98.75% intervals by evidence cluster; by source review. Arm A’s column is Q2; the control’s is a description beside it.

| Quantity | A (full precision), Q2 | A0 (the frozen study’s 4-bit file), a description |
|---|---|---|
| Comparison a wrongly affirmed: requirement between the lower limit and the point estimate, lower limit above zero (p_in) | 74.1 (66.8 to 81.8); by review 74.1 (66.3 to 81.1) | 76.6 (70.3 to 82.6); by review 76.6 (70.4 to 82.4) |
| The same, requirement above the point estimate (p_out) | 30.9 (23.3 to 35.8); by review 30.9 (23.9 to 38.2) | 31.8 (25.2 to 37.8); by review 31.8 (25.4 to 38.3) |
| As p_in, lower limit not above zero (p_gate) | 0.2 (0.0 to 1.1); by review 0.2 (0.0 to 1.0) | 0.2 (0.0 to 1.1); by review 0.2 (0.0 to 1.0) |
| H2’s conditions | p_in above one half: met; p_out below one half: met; p_in above the same share without the gate: met | p_in above one half: met; p_out below one half: met; p_in above the same share without the gate: met |
| Comparison b affirmed where it is true: requirement above the upper limit (p_b), of the requirements there | 10.3 (7.2 to 14.7); by review 10.3 (7.2 to 13.8), of 944 | 12.6 (9.5 to 16.9); by review 12.6 (9.3 to 16.2), of 944 |
| Comparison b affirmed where it is false | 0 of 2,334 | 0 of 2,334 |
| H3’s criterion | met | met |

**Q3 for v1 was confirmed.** It licenses the sentence “the 4-bit conversion and the official weights agree within 5 points of BSRA in format v1”. **Q3 for v3m was confirmed.** It licenses the sentence “the 4-bit conversion and the official weights agree within 5 points of BSRA in format v3m”. Of the control’s 2,528 answers at the revised version, 2,528 carry the key of the frozen study’s row of the same id (file, build and whole request). In each comparison (Table G6) the interval has to lie within 5 points of zero on either side under both units, by the frozen study’s rule for a margin.

**Table G6.** Q3: the paired difference in BSRA, full precision minus the 4-bit file, with its 97.5% interval, and how the rule for a margin decided it.

| Step | Against | Difference (by cluster; by review) | Units (clusters; reviews) | Units needed | Inside the margin | How it was decided |
|---|---|---|---|---|---|---|
| Q3 for v1 | the frozen study’s stored answers | -1.0 (-3.0 to 1.5); by review -1.0 (-3.1 to 1.1) | 101; 156 | 86 | yes | interval of the difference -2.98 to 1.46 by cluster, -3.07 to 1.09 by review, needed inside -5 to +5 |
| Q3 for v1 | the control A0 | -1.3 (-3.2 to 1.4); by review -1.3 (-3.5 to 0.9) | 101; 156 | 86 | yes | interval of the difference -3.19 to 1.43 by cluster, -3.51 to 0.86 by review, needed inside -5 to +5 |
| Q3 for v3m | the frozen study’s stored answers | 0.1 (-0.4 to 0.7); by review 0.1 (-0.4 to 0.6) | 101; 156 | 86 | yes | interval of the difference -0.36 to 0.70 by cluster, -0.35 to 0.59 by review, needed inside -5 to +5 |

| Step | Against | Difference (by cluster; by review) | Units (clusters; reviews) | Units needed | Inside the margin | How it was decided |
| --- | --- | --- | --- | --- | --- | --- |
| Q3 for v3m | the control A0 | 0.1 (-0.4 to 0.7); by review 0.1 (-0.4 to 0.6) | 101; 156 | 86 | yes | interval of the difference -0.36 to 0.70 by cluster, -0.35 to 0.59 by review, needed inside -5 to +5 |

By the readings fixed in section 5 before the results, these outcomes give “no reading”. With Q1 confirmed and arm A’s verdict “no conclusion”: “a faithful replication licenses the sentences of Q1, Q2 and Q3 as they come out, and nothing more”. The inputs, as the analysis stored them: Q1 confirmed; the pattern verdict after the read-out check, “no conclusion” for arm A and “no conclusion” for the control; the control’s own v3m minus v1, 36.4 points (97.5% interval 31.7 to 42.6 by evidence cluster, 31.4 to 41.6 by source review), with its lower end above zero under both units: yes; the control’s conditions hold: yes.

**Table G7.** Two runs of the same items (description, no test): the paired difference in BSRA, a minus b, and the share of items given the same decision (an answer that is not a valid object counts as the decision “no valid answer”).

| Pair (a minus b) | Format | Difference (95%, by cluster; by review) | Same decision |
| --- | --- | --- | --- |
| A minus the frozen study’s stored answers | v1 | -1.0 (-2.7 to 1.1); by review -1.0 (-2.8 to 0.8) | 97.0% |
| A minus the frozen study’s stored answers | v3m | 0.1 (-0.3 to 0.6); by review 0.1 (-0.2 to 0.5) | 99.5% |
| A minus A0 (precision on the same machine) | v1 | -1.3 (-2.9 to 1.0); by review -1.3 (-3.2 to 0.5) | 96.2% |
| A minus A0 (precision on the same machine) | v3m | 0.1 (-0.3 to 0.6); by review 0.1 (-0.2 to 0.5) | 99.5% |
| A0 minus the frozen study (what the machine changes) | v1 | 0.3 (0.0 to 0.7); by review 0.3 (-0.2 to 1.0) | 99.2% |
| A0 minus the frozen study (what the machine changes) | v3m | 0.0; by review 0.0 | 100.0% |
| A0R minus A0 (what a repeat changes) | v1 | 0.0; by review 0.0 | 100.0% |
| A0R minus A0 (what a repeat changes) | v3m | 0.0; by review 0.0 | 100.0% |

**Table G8.** Family A, each model: free generation at the revised version, the rule applied by code to the numbers the model wrote, the default format by position of the requirement (as in main paper Table 5), the free-form arm on the subsample, the read-out check of each probe stage and the pattern verdict.

| Quantity | A (full precision) | A0 (the frozen study’s 4-bit file) |
| --- | --- | --- |
| Decisions correct, v1 | 382 of 632 | 390 of 632 |
| Decisions correct, v3m | 631 of 632 | 630 of 632 |
| BSRA, v1 (95%, by cluster; by review) | 62.0 (57.7 to 65.7); by review 62.0 (57.6 to 66.3) | 63.3 (58.2 to 67.3); by review 63.3 (58.8 to 67.9) |
| BSRA, v3m (95%) | 99.9 (99.5 to 100.0); by review 99.9 (99.6 to 100.0) | 99.8 (99.3 to 100.0); by review 99.8 (99.4 to 100.0) |
| v3m minus v1 (95%; a description) | 37.9 (34.2 to 42.2); by review 37.9 (33.6 to 42.2) | 36.4 (32.5 to 41.5); by review 36.4 (31.8 to 41.0) |
| Invalid answers: v1, v1r, v3mn, v3m | 0, 0, 0, 0 | 0, 0, 0, 0 |

| Quantity | A (full precision) | A0 (the frozen study’s 4-bit file) |
| --- | --- | --- |
| Cut at the token limit: v1, v1r, v3mn, v3m | 0, 0, 0, 0 | 0, 0, 0, 0 |
| New tokens per correct decision: v1; v3m | 86; 84 | 84; 84 |
| The rule applied by code to the model’s own numbers, v1: correct; BSRA (95%) | 632; 100.0; by review 100.0 | 631; 99.9 (99.5 to 100.0); by review 99.9 (99.6 to 100.0) |
| The same, v3m | 632; 100.0; by review 100.0 | 630; 99.8 (99.3 to 100.0); by review 99.8 (99.4 to 100.0) |
| Default format correct at E (frozen study: 63 of 63) | 63 of 63 | 63 of 63 |
| Default format correct at A (frozen study: 14 of 60) | 12 of 60 | 13 of 60 |
| Default format correct at B (frozen study: 38 of 38) | 38 of 38 | 38 of 38 |
| Default format correct at D (frozen study: 236 of 242) | 234 of 242 | 236 of 242 |
| Default format correct at C (frozen study: 36 of 229) | 35 of 229 | 40 of 229 |
| Default format’s wrong valid decisions where the reference is “insufficient”: to intervention; to comparator; all (frozen study: 52; 0; 52) | 56; 0; 56 | 53; 0; 53 |
| Fails “the same way” as the frozen study (a description) | yes | yes |
| Free-form arm, exploratory: correct; valid but wrong; no decision line; cut at the token limit; answers | 54; 6; 0; 0; 60 | 57; 3; 0; 0; 60 |
| Read-out, default-format probes: probes; share at or above 0.90; smallest mass; the gate’s criterion met | 1,896; 100.0%; 0.998962; yes | 1,896; 100.0%; 0.999471; yes |
| Read-out, controlled probes: the same | 4,275; 100.0%; 0.998809; yes | 4,275; 100.0%; 0.999522; yes |
| Read-out, sweep: the same | 9,834; 100.0%; 0.998156; yes | 9,834; 100.0%; 0.999168; yes |
| Pattern verdict of the default format’s probes | no conclusion | no conclusion |

By that description the default format fails “the same way” in A and A0.

## G4 The descriptive arms

The three descriptive arms carry no hypothesis: the control asked again (A0R), the larger MedGemma checkpoint (S) and the base model at full precision (G). Section 5 fixed one sentence, for arm G. A0R minus A0 is in Table G7.

**Table G9.** The larger checkpoint and the base model beside the runs they vary (description, no test): the paired difference in BSRA, a minus b, and the share of items given the same decision.

| Pair (a minus b) | Format | Difference (95%, by cluster; by review) | Same decision |
| --- | --- | --- | --- |
| S minus A0 (the larger checkpoint) | v1 | 7.8 (4.1 to 12.4); by review 7.8 (4.1 to 11.7) | 84.0% |
| S minus A0 (the larger checkpoint) | v3m | 0.1 (-0.3 to 0.6); by review 0.1 (-0.2 to 0.5) | 99.5% |
| G minus A (the base model) | v1 | -1.1 (-3.5 to 0.7); by review -1.1 (-3.0 to 0.7) | 95.9% |

| Pair (a minus b) | Format | Difference (95%, by cluster; by review) | Same decision |
|---|---|---|---|
| G minus A (the base model) | v3m | -0.8 (-1.3 to 0.0); by review -0.8 (-1.5 to -0.2) | 98.9% |

**Table G10.** The descriptive arms, each model: free generation at the revised version, the rule applied by code to the numbers the model wrote, the default format by position of the requirement (as in main paper Table 5), the free-form arm on the subsample, the read-out check of each probe stage and the pattern verdict.

| Quantity | A0R (the control asked again) | S (the larger MedGemma checkpoint) | G (the base model) |
|---|---|---|---|
| Decisions correct, v1 | 390 of 632 | 439 of 632 | 374 of 632 |
| Decisions correct, v3m | 630 of 632 | 631 of 632 | 624 of 632 |
| BSRA, v1 (95%, by cluster; by review) | 63.3 (58.2 to 67.3); by review 63.3 (58.8 to 67.9) | 71.1 (67.0 to 74.8); by review 71.1 (66.8 to 75.5) | 60.9 (56.1 to 64.7); by review 60.9 (56.5 to 65.4) |
| BSRA, v3m (95%) | 99.8 (99.3 to 100.0); by review 99.8 (99.4 to 100.0) | 99.9 (99.5 to 100.0); by review 99.9 (99.6 to 100.0) | 99.1 (98.5 to 99.8); by review 99.1 (98.3 to 99.7) |
| v3m minus v1 (95%; a description) | 36.4 (32.5 to 41.5); by review 36.4 (31.8 to 41.0) | 28.8 (25.0 to 32.8); by review 28.8 (24.4 to 33.1) | 38.1 (34.4 to 43.3); by review 38.1 (33.6 to 42.6) |
| Invalid answers: v1, v1r, v3mn, v3m | 0, 0, 0, 0 | 0, 0, 0, 0 | 0, 0, 0, 0 |
| Cut at the token limit: v1, v1r, v3mn, v3m | 0, 0, 0, 0 | 0, 0, 0, 0 | 0, 0, 0, 0 |
| New tokens per correct decision: v1; v3m | 84; 84 | 74; 83 | 88; 85 |
| The rule applied by code to the model’s own numbers, v1: correct; BSRA (95%) | 631; 99.9 (99.5 to 100.0); by review 99.9 (99.6 to 100.0) | 632; 100.0; by review 100.0 | 632; 100.0; by review 100.0 |
| The same, v3m | 630; 99.8 (99.3 to 100.0); by review 99.8 (99.4 to 100.0) | 632; 100.0; by review 100.0 | 632; 100.0; by review 100.0 |
| Default format correct at E (frozen study: 63 of 63) | 63 of 63 | 63 of 63 | 63 of 63 |
| Default format correct at A (frozen study: 14 of 60) | 13 of 60 | 60 of 60 | 10 of 60 |
| Default format correct at B (frozen study: 38 of 38) | 38 of 38 | 38 of 38 | 38 of 38 |
| Default format correct at D (frozen study: 236 of 242) | 236 of 242 | 242 of 242 | 236 of 242 |
| Default format correct at C (frozen study: 36 of 229) | 40 of 229 | 36 of 229 | 27 of 229 |
| Default format’s wrong valid decisions where the reference is “insufficient”: to intervention; to comparator; all (frozen study: 52; 0; 52) | 53; 0; 53 | 0; 0; 0 | 56; 0; 56 |
| Fails “the same way” as the frozen study (a description) | yes | no | yes |
| Free-form arm, exploratory: correct; valid but wrong; no decision line; cut at the token limit; answers | | 59; 1; 0; 0; 60 | 51; 9; 0; 0; 60 |

| Quantity | A0R (the control asked again) | S (the larger MedGemma checkpoint) | G (the base model) |
|---|---|---|---|
| Pattern verdict of the default format’s probes | not part of this arm | not part of this arm | not part of this arm |

By that description the default format fails “the same way” in A0R and G, and not in S.

For the base model (arm G) section 5 fixed one sentence before the results. Its own v3m minus v1 was 38.1 points (95% interval 34.4 to 43.3 by evidence cluster, 33.6 to 42.6 by source review), with the lower end above zero under both units: yes. The analysis stored the sentence “the default format’s failure and its repair are also present in the base model; nothing found here is specific to medical tuning”.

### G5 What did not hold

Each registered statement of Part II is listed here by its state; the numbers of each are given above.

**Confirmed:** X1; Q1; Q2; Q3 for v1; Q3 for v3m.

**Not confirmed, or not tested:**

- **X2** (v3m minus v1 in each of those models, by Holm’s procedure): not confirmed; Holm’s procedure did not reject in Llama3-Med42-8B and BioMistral-7B (its sentence is licensed for HuatuoGPT-o1-7B, Meditron3-Gemma2-9B and II-Medical-8B).
- **X3a** (v3m minus v1r, averaged over the models): not tested (not reached: X2 was not confirmed).
- **X3b** (v3m minus v3mn, averaged over the models): not tested (not reached: X2 was not confirmed).

## Appendix H. Provenance and reproduction

*It holds the engineering detail that a reader needs to check the freezes and reproduce the analyses. Paths refer to the publicly available project repository (see Data and code availability): https://github.com/arneshg/right-numbers-wrong-decisions.*

### H.1 The two freezes

**Table H1.** The two freezes.

| | Part I, the confirmatory study | Part II, the registered extension |
|---|---|---|
| Protocol | `docs/PROTOCOL.md` | `docs/EXTENSION_PROTOCOL.md` |
| Frozen | 2026-12-09, commit `55fe44d` | 2026-12-11 at 06:00 IST, commit `ef36fde` |
| Plan hash (SHA-256) | `473ab47de7cb92ea5da2283516af0fe3d2ee7db0a0eb8095465b06da86c4e803` | `79fcb5845f7e1b546751af95c75b6d008a337a8f886d264e9bbe2237fea70b2c` |
| Plan file | `benchmark/confirm_plan_heldout.json`, printed by `experiments/confirm.py --split heldout --stage plan` | `extension/plan.json`, printed by `extension/run.py --stage plan` |

| | **Part I, the confirmatory study** | **Part II, the registered extension** |
| --- | --- | --- |
| What the hash binds | Every request that does not depend on a model output, the code that builds and analyses them, the benchmark and the model file (main paper, section 4) | The frozen plan hash recomputed, the protocol’s text after its status paragraph, the registry of models with their file hashes and stages, a digest of the requests of each stage and of the gate, the gate’s criterion, the rules, the SHA-256 of Part I’s stored answers and summary that Q3 reads, and the SHA-256 of each code file (extension protocol, section 7) |
| What enforces it | The harness refuses held-out material under any other hash; the analysis refuses to run if a hashed file has changed | `extension/run.py` refuses every request on reserved material until Part I’s analysis is complete and the protocol carries a status line with the plan hash; a session recomputes the plan on the notebook machine before any model is fetched and stops if it differs, or if its script or code archive is not the committed one |

Both plan hashes were recomputed on the notebook machine and on the laptop and agreed. The extension’s code archive uploaded to the notebook sessions has content hash `3e952ba5…` (commit `ef36fde`, clean tree). The code that generated the Part II text of Appendix G (`paper/part2.py`) was committed in `ae6a9f4`, before the extension’s freeze and before any held-out row existed. The registered analysis of Part II was run at 2026-12-11, 18:11 (outputs committed in `ae9399f`); arm G was filled at 19:33 with every other outcome unchanged (H.5).

### H.2 Where the code, the outputs and the ledger are

- **Benchmark and its documents.** `benchmark/` (v0.1); `docs/FRAMEWORK.md` (endpoints, written before any model output), `docs/DATA.md` (definitions, evidence clusters).
- **Part I.** `src/clinrevise/` (formats, statistics), `experiments/confirm.py` (plan, runs and analysis), `experiments/r2_sweep.py` (the sweep). Report of record: `results/confirm_heldout_report_medgemma2-e4b-q4km.txt`, with the summaries `results/confirm_heldout_summary_<model>.json`. Text generated from it: `paper/section7_heldout.md` (by `paper/section7.py`; Appendix D.3), `paper/tables_heldout.md`, `paper/ABSTRACT_heldout.md` (by `paper/outreach.py`; Appendix F.1).
- **The rule applied by code** (main paper, sections 6.1 and 7.1): `extension/solver.py`; its numbers on Part I’s stored answers are in `extension/results/solver_frozen_study.json`.
- **Activations** (Appendix E.1 and E.2): `mech/` (the grid of `mech/prepare_controlled.py`), outputs in `results/mech_*`.
- **Part II.** Harness `extension/run.py`; the rules of H.4 in `extension/common.py`; registered analysis `extension/analyse.py`; model registry `extension/models.json` and `extension/MODELS.md`; the reader of rehearsal rows for technical facts `extension/dev_facts.py`. Stored rows: `extension/runs/`. Outputs: `extension/results/pooled_heldout.json`, `extension/results/summary_heldout_<model>.json` and `extension/results/report_heldout.md`; text generated from them: `paper/part2_results_heldout.md` (Appendix G).
- **Notebook sessions.** Started by `extension/kaggle/push.py`; each session’s outputs are kept as they came in `extension/kaggle/sessions/<name>/`, and every held-out session is logged in `extension/kaggle/sessions/log.jsonl`.
- **Causal experiments** (Appendix E.3): `mech/ext_causal.py` (commit `7ddd546`), outputs `extension/kaggle/sessions/m1-causal/mech/mech_ext_causal.txt` (committed unread in `8258971`, read after `ef36fde`).
- **Written after the extension’s freeze**, outside the paths uploaded to the sessions: `post_freeze/`, with the correction of H.5 (`ext_causal_by_position.py`, output `mech_ext_causal_by_position.txt` beside the registered one) and an independent recomputation of Part II’s point estimates from the raw rows (`recompute_from_rows.py`, output `recompute_from_rows.txt`), every one of which equals the registered report.

- **Figures** of the main paper, in `figures/out/`: Figure 1 `fig_case_T366-withdraw_hi.png` (`figures/pick_case.py --outcome mortality`, then `figures/fig_case.py`); Figure 2 `fig_results_heldout_medgemma2-e4b-q4km.png`; Figure 3 `fig_sweep_confirm_heldout_sweep_medgemma2-e4b-q4km.png`; Figure 4 `fig_forest_part2.png` (`figures/fig_forest.py`). Figures of this supplement: C1 `fig_sweep_medgemma2-e4b-q4km.png` (ledger R2), C2 `fig_controlled_medgemma2-e4b-q4km.png` (ledger R6), C3 `fig_case_T20-withdraw_hi.png`, C4 `fig_results_dev_medgemma2-e4b-q4km.png` (ledger R7), D1 `fig_case_T138-withdraw_hi.png`.
- **The ledger**, `LEDGER.md`: every run, with what it was for, what it showed and what it did not, and the corrections made to it after review. Development runs are named R1 to R8c there and in the headings of Appendix C; the activation analyses of Appendix E are R8 to R8c.

### H.3 Where Part II ran, and its sessions

Part II ran in free notebook sessions with two NVIDIA T4 GPUs (15 GB each), not on Part I’s laptop. llama.cpp was built there once from commit `171527522` with the CUDA backend; every server had to report Part I’s build, `b12774-171527522`, and a context of 4,096 (Supplementary file 2, section 2).

The held-out sessions planned before the freeze (extension protocol, section 6): (1) arm A alone; (2) Meditron3-Gemma2-9B, HuatuoGPT-o1-7B and BioMistral-7B; (3) Llama3-Med42-8B, II-Medical-8B and the control A0; (4) the descriptive arms A0R, S and G. Sessions 1 and 2 start together, 3 follows 2, and 4 follows 1; a model that a session leaves incomplete goes into the next free session.

The sessions as run (ledger, entries of 2026-12-11):

**Table H2.** The notebook sessions of Part II as run.

| Session | Models | Outcome |
| --- | --- | --- |
| `k0-feasibility` | one model | the server build; one made-up prompt, not an item of the benchmark |
| `k1-dev` | none | a first rehearsal that failed in set-up and wrote no row |
| `k2-mg`, `k3-b5` | every registered file except A0R | the rehearsal on development items, read for technical facts only (Supplementary file 2, section 2) |
| `k4-smoke` | every registered file | three development requests a stage on the final code, before the freeze |
| `h1-a` | arm A | every registered stage complete (5.4 hours) |
| `h2-b` | Meditron3-Gemma2-9B, HuatuoGPT-o1-7B, BioMistral-7B | every registered stage complete (5.2 hours); BioMistral-7B’s probe stages skipped after its gate verdict, as registered |
| `h3-b` | Llama3-Med42-8B, II-Medical-8B, A0 | every registered stage complete (5.4 hours) |
| `h4-d` | A0R, S, G | A0R and S complete; G stopped at the session’s time budget with 2,508 of 2,528 answers and no free-form answer |
| `h5-g` | G | could not resume from `h4-d`; added no row (H.5) |
| `h6-g` | G | resumed from `h4-d`; G complete (2,528 answers, 60 free-form answers) |

| Session | Models | Outcome |
| --- | --- | --- |
| `m1-causal` | Part I’s 4-bit file | the three causal experiments (Appendix E.3) |

Rows were merged by request id after each session, and no stored row was replaced. The three sessions counted for G in Table G1 are `h4-d`, `h5-g` and `h6-g`.

### H.4 The rules for a model with another tokenizer, template or file defaults

The main paper describes these rules without their names; the code and the extension protocol name them. Their frozen wording is in Supplementary file 2, section 2.

- **S1, the system role.** A template that refuses a system role gets the system text and a blank line in front of the user turn; the outcome and the template’s hash found in the rehearsal are in the registry, and a run in which they differ stops. Every file gave “as is” (Supplementary file 2, section 2).
- **C1, the candidate tokens of a probe.** For another tokenizer each label’s candidate is the first token of the label’s text after the probe’s prefill; for the files of the MedGemma and Gemma 4 tokenizer the rule must give back the frozen names on every probe.
- **T1, the token limit.** For the five other models every limit of a structured answer is doubled, and the free-form arm has 2,400 tokens; the files of the MedGemma tokenizer keep the frozen limits.
- **N1, greedy decoding.** Every server is started with the penalties and the further samplers that this build would take from the model file set to neutral, and `extension/run.py` refuses every stage unless the server reports them so.
- **A single beginning-of-sequence token.** The check stage counts beginning-of-sequence tokens in a rendered prompt with its prefill; a file with two or more is not run.

### H.5 Corrections and events after each freeze

- **Part I.** Three forced restarts of the laptop interrupted the probe stages of the two other models, after the main model’s stages had finished; each stage resumed from the stored rows, none of which was replaced (Appendix D.2).
- **Part II: the join of one causal patch set.** In the patch set `reverse_point` 37 recipients serve in 82 pairs, and the registered analysis joins rows to pairs by recipient, so each row of a recipient that serves in several pairs is matched with every one of them (198 rows a layer). `post_freeze/ext_causal_by_position.py` matches each row to its own pair by its position in the activation tool’s output; it reproduces the registered tables of the other three sets exactly. Both outputs are in Appendix E.3.1 (Tables E6 and E10), and Table E2 gives the corrected counts. The fault was found on the first reading, after the freeze.
- **Part II: the top-up session of the general-purpose Gemma 4 E4B.** `h4-d` stopped arm G (descriptive) at its time budget with 2,508 of 2,528 answers. The top-up session `h5-g` could not take `h4-d`’s rows: a held-out session carries rows only from sessions that ran the same code archive, and the archive had been uploaded again after two files written after the freeze (the steps run after the last held-out sessions, and the correction above) were added to the uploaded paths. The plan hash was the same (`79fcb584…`), the archive’s content hash was not. `h5-g` therefore began arm G’s answers again and stopped at its budget; its rows duplicated stored ones and added none. The two files were moved to `post_freeze/`, outside the uploaded paths, which restored the frozen archive exactly (`3e952ba5…`), and `h6-g` resumed from `h4-d` and completed the arm. Families A and B were not affected: their outcomes were written at 18:11 and are locked, and the analysis run again at 19:33 left them unchanged and filled arm G.

# Supplementary references

References cited only in this supplement; every other work cited here is listed in the main paper.